\documentclass[10pt,twocolumn,letterpaper]{article}

\usepackage[pagenumbers]{cvpr}
\usepackage{arydshln}
\usepackage{booktabs}
\usepackage{multirow}
\usepackage{pifont}
\usepackage{graphicx}
\usepackage{float}
\usepackage{algorithm}
\usepackage{cuted}
\usepackage{capt-of} %
\usepackage{amsmath}
\newif\ifpdftexbuild
\ifdefined\pdfoutput
  \ifnum\pdfoutput=1 \pdftexbuildtrue \fi
\fi

\ifpdftexbuild
\newcommand{\ScaledAlgorithm}[2]{%
    \begingroup
    \floatstyle{plain}%
    \restylefloat{algorithm}%
    \begin{algorithm*}[t]
        \centering
        \resizebox{#1\textwidth}{!}{%
            \begin{minipage}{\textwidth}
                \floatstyle{ruled}%
                \restylefloat{algorithm}%
                \begin{algorithm}[H]
                    #2
                \end{algorithm}
            \end{minipage}%
        }
    \end{algorithm*}
    \endgroup
}
\else
\newcommand{\ScaledAlgorithm}[2]{%
    \begin{algorithm}[t]
        \floatstyle{ruled}%
        \restylefloat{algorithm}%
        #2
    \end{algorithm}
}
\fi

\usepackage{algpseudocode}
\usepackage{algorithm}
\usepackage{float}
\usepackage{caption}
\usepackage[most]{tcolorbox}

\usepackage{tikz}
\usetikzlibrary{positioning,fit}

\floatstyle{boxed}
\usepackage{graphicx} %
\usepackage{amsmath} %

\usepackage{soul}

\definecolor{cvprblue}{rgb}{0.21,0.49,0.74}

\usepackage[pagebackref,breaklinks,colorlinks,allcolors=cvprblue]{hyperref}
\usepackage{caption}
\renewcommand{\footnoterule}{%
  \kern-3pt
  \hrule width\columnwidth height0.4pt
  \kern2.6pt
}

\def\paperID{4993} %
\def\confName{CVPR}
\def\confYear{2027}

\title{Genius-Holo: Unified Robot Learning with Semantic World Prediction}

\ifpdftexbuild
\author{Jianyu Wang$^{*}$, Qian Ye$^{*,\dagger}$, Xinlin Wang, Siran Xianyu, Zhen Wang, Lu Chen\\
Jingshuo.ai\\[2pt]
{\small $^{*}$Equal contribution. \quad $^{\dagger}$Corresponding author.}}
\else
\author{Jianyu Wang$^{*}$ \and Qian Ye$^{*}$$^{\dagger}$ \and Xinlin Wang \and Siran Xianyu \and Zhen Wang \and Lu Chen}
\date{Jingshuo.ai. $^{*}$Equal contribution. \quad $^{\dagger}$Corresponding author: qian.ye@weride.ai}
\renewcommand{\maketitlesupplementary}{%
  \clearpage
  \begin{center}
  {\Large\bfseries Genius-Holo: Unified Robot Learning with Semantic World Prediction}\\[0.5em]
  {\large Supplementary Material}
  \end{center}
}
\fi
 
\begin{document}
 
\ifpdftexbuild
\twocolumn[{%
  \renewcommand\twocolumn[1][]{#1}%
  \maketitle
  \vspace{-15pt}
  \centering
  \includegraphics[width=\textwidth]{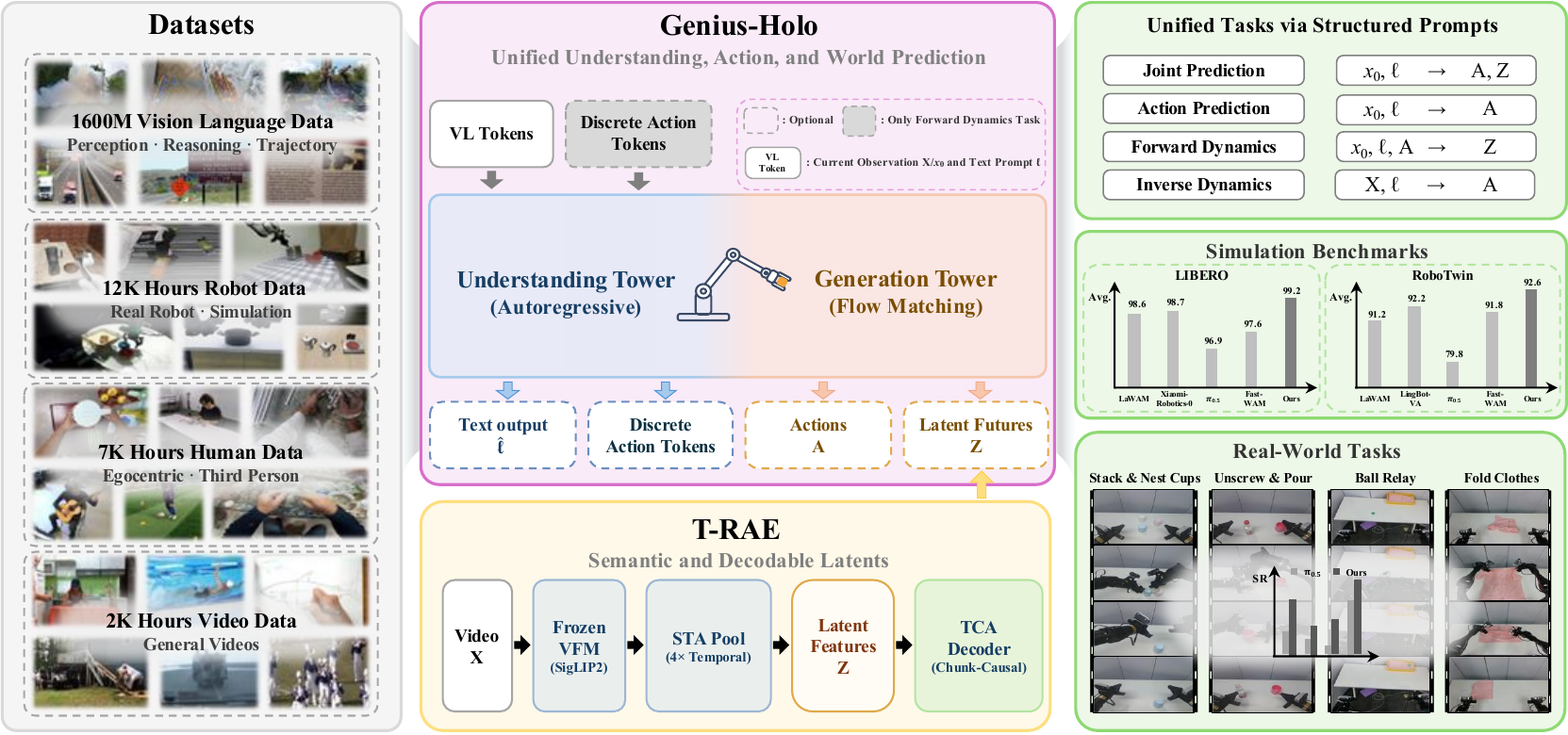}
  \vspace{-6mm}
  \captionsetup{hypcap=false}%
  \captionof{figure}{Overview of Genius-Holo. Left: heterogeneous training data. Center: the dual-tower model and T-RAE. Right: unified tasks and evaluations.}
  \label{fig:genius_holo}
  \vspace{3pt}
}]

\makeatletter
\begingroup
  \renewcommand{\@makefntext}[1]{\noindent#1}
  \footnotetext[0]{%
    \begin{minipage}[t]{\columnwidth}
      \normalfont\footnotesize\raggedright
      $^{\dagger}$Correspondence to: qian.ye@weride.ai
    \end{minipage}%
  }
\endgroup
\makeatother
\else
\maketitle
\begin{figure*}[t]
  \centering
  \includegraphics[width=\textwidth]{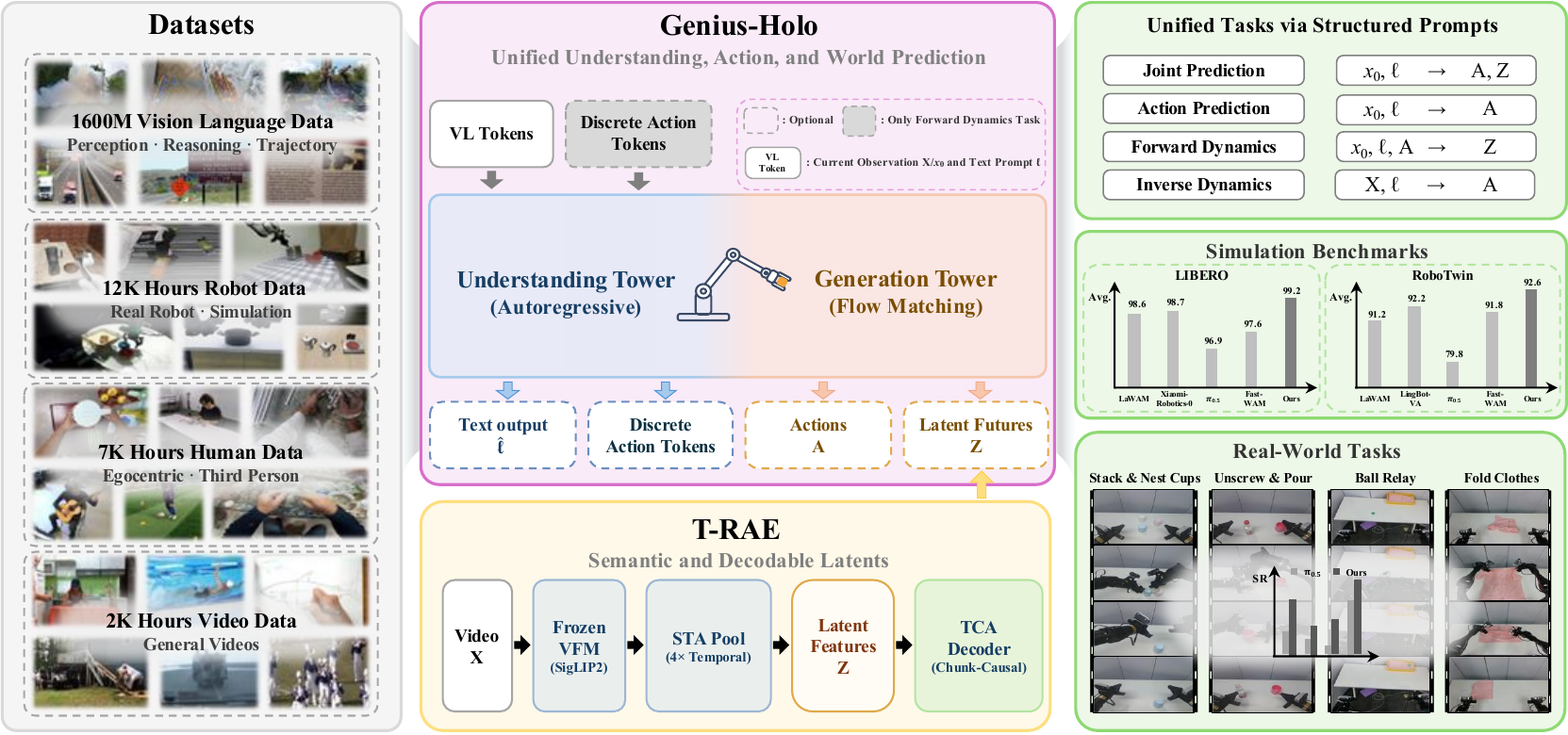}
  \caption{Overview of Genius-Holo. Left: heterogeneous training data. Center: the dual-tower model and T-RAE. Right: unified tasks and evaluations.}
  \label{fig:genius_holo}
\end{figure*}
\fi

\begin{abstract}

\vspace{-3mm}
World-action models (WAMs) enhance dynamics modeling in robotic policies by predicting physical world changes. However, their visual prediction representations struggle to balance physical fidelity with action relevance. Moreover, existing WAMs encode task semantics and given actions through separate conditioning pathways. Their understanding module remains isolated from prediction and control objectives, which decouples task semantics from action-induced state changes. We propose Genius-Holo, a Mixture-of-Transformers (MoT) model that jointly learns vision-language understanding, world prediction, and action generation. First, we introduce the Temporally Consistent Representation Autoencoder (T-RAE), which combines pretrained visual semantic features with temporally consistent reconstruction to construct a semantically rich, decodable video latent space. This space maintains video generation fidelity while providing more effective visual prediction supervision for action learning.
Second, Genius-Holo encodes all task conditions in a single understanding tower, jointly optimized for vision-language understanding, world prediction, and action generation. This representation integrates task semantics with action-induced state changes and conditions a separately parameterized generation tower. Following joint pretraining on multiple data sources and post-training on target tasks, the model supports independent or joint generation of actions and future videos. Genius-Holo achieves state-of-the-art performance on the LIBERO and RoboTwin 2.0 simulation benchmarks and four real-world robotic manipulation tasks.
\end{abstract}
    
\vspace{-4mm}
\section{Introduction}
\label{sec:intro}
\vspace{-1mm}

    \begin{figure*}[t]
        \centering
        \includegraphics[width=0.78\textwidth]{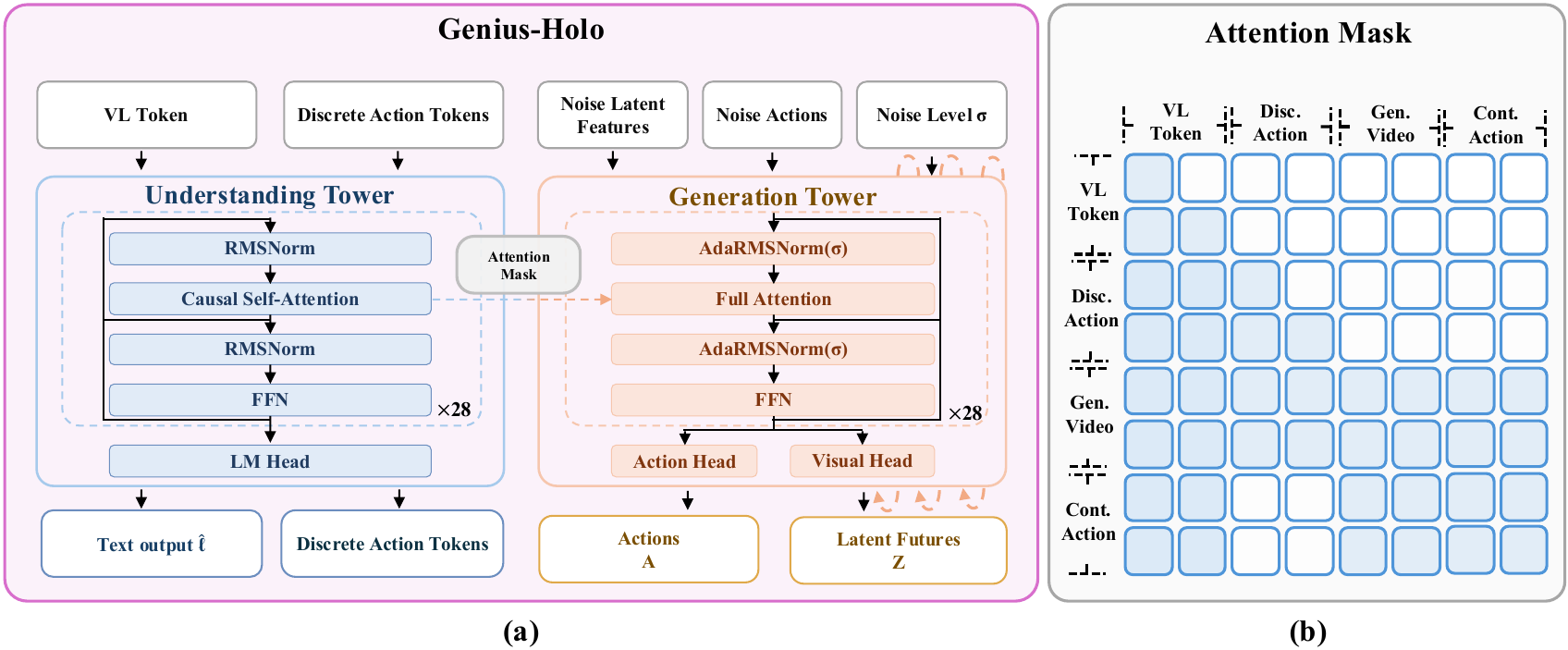}
        \vspace{-3mm}
        \caption{Architecture of Genius-Holo. (a) the understanding and generation towers; (b) the attention mask across token types.}
        \vspace{-4mm}
        \label{fig:genius_overview}
    \end{figure*}

Vision-Language-Action models (VLAs) transfer pretrained vision-language knowledge to instruction-conditioned robotic
control~\cite{black2024pi_0,intelligence2025pi_,bjorck2025gr00t,bu2025univla,wu2026pragmatic,cai2026xiaomi,community2026starvla}. However, they struggle to model action-induced state changes, including object motion and contact, limiting their adaptability to dynamic scenes~\cite{cai2026internvla,yuan2026fast,chen2026lawam}. World-Action Models (WAMs) address this limitation by jointly predicting actions and future visual states, incorporating physical dynamics supervision into policy learning~\cite{guo2024prediction,wang2026unified,cai2026internvla,ni2026gigaworld,yuan2026fast,zhou2026tau_0,li2026causal,kim2026cosmos,ye2026world}.

Despite combining action learning with scene dynamics modeling, existing WAMs face two limitations. 
First, WAMs predict physical world changes to provide additional supervision for action learning~\cite{zhu2025unified,zhang2026dreamvla,ni2026gigaworld,cai2026internvla}. Such supervision requires a video latent target space that captures physical changes while preserving action-relevant semantics~\cite{jha2026reconstruction,jiang2026rethinking,qiu2026making}. However, existing WAMs adopt reconstruction-oriented video latents, which lack semantic information and provide weaker supervision for action learning than semantic latents~\cite{yan2026robust,jiang2026rethinking,qiu2026making,jha2026reconstruction}. By contrast, feature prediction in semantic spaces~\cite{zheng2026diffusion,tschannen2025siglip,oquab2023dinov2,mur2026v} weakens physical world perception~\cite{jha2026reconstruction,chen2026lawam}. Reconciling physical fidelity with action relevance therefore remains a challenge for world prediction supervision. 
Second, existing WAMs inject task semantics and given actions through distinct conditioning
mechanisms~\cite{ni2026gigaworld,yuan2026fast,zhou2026tau_0,kim2026cosmos}, and insulate the understanding module from the world prediction and action generation objectives~\cite{agarwal2026cosmos,chen2026lawam,driess2026knowledge}. The resulting semantic representations specify what a task requires, but not how the scene evolves under actions~\cite{cai2026internvla,chen2026lawam}, leaving a gap between semantic understanding and physical dynamics in the representations that guide generation.

In this work, we propose Genius-Holo (\cref{fig:genius_holo}), a unified Mixture-of-Transformers (MoT) model~\cite{liang2024mixture} for vision-language understanding, world prediction, and action generation.
Building on representation autoencoders~\cite{zheng2026diffusion,singh2026improved,xie2026videorae,guo2026v}, we introduce the Temporally Consistent Representation Autoencoder (T-RAE). It combines full spatiotemporal aggregation of frozen visual features with chunk-causal decoding to construct semantically rich, temporally structured, and decodable video latents. These latents serve as targets for future visual prediction, maintaining video generation fidelity while strengthening supervision for action learning.
Genius-Holo employs understanding and generation towers with separate parameters. The VLM-initialized understanding tower uniformly encodes all known task conditions, including visual inputs, language instructions, proprioceptive states, and given actions for forward dynamics. Joint supervision from vision-language understanding, world prediction, and action generation enables this tower to model task semantics together with action-induced state changes. Conditioned on these representations, the generation tower denoises task-specific action and future visual latent targets.
The model is jointly pretrained on vision-language data, videos, robot demonstrations, and egocentric human data, and then post-trained on target robot data.

Our main contributions are summarized as follows:
\begin{itemize}
    \item We propose Genius-Holo, a MoT-based WAM that jointly learns vision-language understanding, world prediction, and action generation with unified task conditioning. Its understanding tower integrates all task conditions under joint understanding, prediction, and control supervision to model task semantics and action-induced state changes within a shared representation.
    \item We introduce T-RAE, a representation autoencoder that constructs semantically rich, temporally structured, and decodable video latents, maintaining video generation fidelity while making future visual prediction more effective as supervision for action learning.
    \item Genius-Holo achieves state-of-the-art performance on LIBERO~\cite{liu2023libero} and RoboTwin 2.0~\cite{chen2025robotwin} simulation benchmarks and four real-world robotic manipulation tasks.
\end{itemize}

\vspace{-2mm}
\section{Related Work}
\label{sec: related work}
    \begin{figure*}[t]
        \centering
        \includegraphics[width=0.78\textwidth]{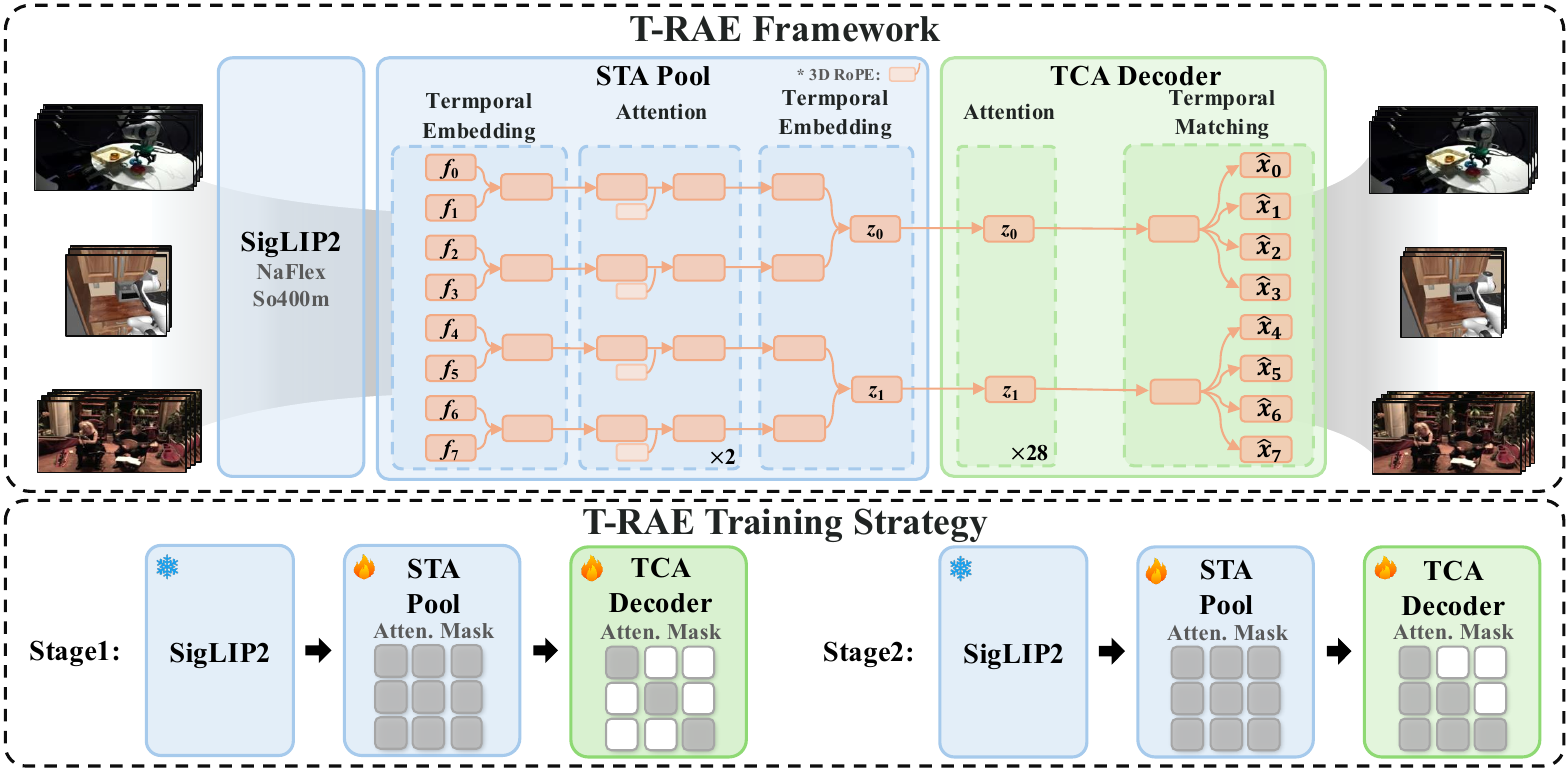}
        \vspace{-3mm}
        \caption{Architecture and training strategy of T-RAE.}
        \vspace{-4mm}
    \label{fig:trae}
    \end{figure*}
\subsection{Semantic Representations for World Modeling}
\label{sec:rw_representations}
Latent diffusion performs visual generation in reconstruction-trained
autoencoder spaces~\cite{rombach2022high,wan2025wan}, while pretrained
visual encoders provide semantic
representations~\cite{oquab2023dinov2,tschannen2025siglip,mur2026v}.
RAE~\cite{zheng2026diffusion} constructs decodable semantic latents,
with related work exploring representation
alignment~\cite{yu2024representation}, large-scale image
generation~\cite{singh2026improved,tong2026scaling}, and video
modeling~\cite{guo2026v,xie2026videorae}.
For robotic world models, reconstruction fidelity alone does not
determine a representation's utility for action
learning~\cite{jha2026reconstruction,qiu2026making,jiang2026rethinking}.
Recent methods either introduce semantic alignment into video-based
policies while retaining the generative
pathway~\cite{qiu2026making,yan2026robust}, or change the prediction
space by modeling future states in pretrained
features~\cite{jiang2026rethinking,chen2026lawam,zhang2026learning,sun2026vla}.
These advances strengthen the connection between visual prediction
and control, but improved action performance does not establish
video generation fidelity~\cite{jha2026reconstruction}. Supporting both within a single
prediction space remains a challenge.
\vspace{-1mm}
\subsection{World Action Models for Robots}
\label{sec:rw_wam}
VLAs transfer pretrained vision-language knowledge to robotic control~\cite{black2024pi_0,intelligence2025pi_,bjorck2025gr00t,bu2025univla,wu2026pragmatic,cai2026xiaomi},
while WAMs learn the visual consequences of actions to supervise policy learning~\cite{yang2026mantis,guo2024prediction,zhu2025unified,zhang2026dreamvla,chen2026lawam}. Video-based policies connect generative pretraining with action generation~\cite{ni2026gigaworld,yuan2026fast,zhou2026tau_0,kim2026cosmos,ye2026world}, and unified models further integrate visual understanding, generation, and action learning~\cite{wang2026unified,cai2026internvla,agarwal2026cosmos}. MoT-based designs organize distinct processing modules within a unified architecture~\cite{liang2024mixture,agarwal2026cosmos}. Task semantics and given actions typically enter these models through separate pathways, such as cross-attention for instructions~\cite{ni2026gigaworld,yuan2026fast} and adaptive normalization or conditioning tokens for actions~\cite{zhou2026tau_0,kim2026cosmos}, while the understanding module is isolated from the prediction and control objectives through freezing, stop-gradient, or staged training~\cite{agarwal2026cosmos,chen2026lawam,driess2026knowledge}. Action-induced state changes consequently remain confined to the generation module, separate from task-semantic representations.

\vspace{-2mm}
\section{Methods}
\label{sec: 3}
\vspace{-1mm}
\subsection{Overview}
\label{sec:overview}

Genius-Holo jointly models vision-language understanding, world prediction, and action generation~(\cref{fig:genius_overview}). Let $L_a$ and $L_v$ denote the action chunk length and the future video clip length, respectively. Let $\mathbf{x}_0$ and $\mathbf{a}_0$ denote the current visual observation and action, $\mathbf{X}$ a video clip, and $\mathbf{A}=(\mathbf{a}_0,\dots,\mathbf{a}_{L_a-1})$ a continuous action sequence. For forward dynamics and joint prediction, $\mathbf{X}$ is the future clip $(\mathbf{x}_1,\dots,\mathbf{x}_{L_v})$ following $\mathbf{x}_0$; for inverse dynamics, $\mathbf{X}$ is the complete clip $(\mathbf{x}_0,\dots,\mathbf{x}_{L_v})$. Let $\ell$ denote a text prompt that specifies the task conditions, including the language instruction and the current proprioceptive state. We represent the video as $\mathbf{Z}=F_e(\mathbf{X})$ in a semantic latent space constructed by T-RAE (\cref{sec:trae}), and model the joint distribution of actions and future visual states as in~\cref{eq:problem}:
    \begin{equation}
        (\mathbf{A},\mathbf{Z})\sim p_\theta(\cdot\mid\mathbf{x}_0,\ell).
    \label{eq:problem}
    \end{equation}

To model task semantics and action-induced state changes within a single representation, we adopt an MoT architecture~\cite{liang2024mixture} (\cref{fig:genius_overview}), in which two towers with separate parameters handle understanding and generation. The understanding tower encodes all known task conditions, including observations, text prompts, and given actions, and is optimized jointly by the understanding, visual prediction, and action generation objectives. Conditioned on its layer-wise features, the generation tower denoises the actions and future visual latents specified by each task, and generates actions, future videos, or both at deployment.

\subsection{Temporally Consistent Representation Autoencoder}
\label{sec:trae}

T-RAE extends the RAE~\cite{zheng2026diffusion} approach of reconstructing images from pretrained semantic representations to video. It constructs a video latent space that is semantically rich and decodable: the former provides effective prediction supervision for action learning, and the latter preserves generation fidelity. As shown in~\cref{fig:trae}, a frozen vision foundation model (VFM, $\mathit{VFM}$) extracts per-frame features. Spatiotemporal Attention Pooling (STA Pool, $\mathit{STA}$) performs joint spatiotemporal feature aggregation and temporal compression. Together, they form the video encoder $F_e$. A Temporal Context-Aware Decoder (TCA Decoder) $F_d$ reconstructs the video from the latents. Given an arbitrary video clip $\mathbf{X}\in\mathbb{R}^{T\times3\times H\times W}$ with $T$ frames, encoding and decoding proceed as in~\cref{eq:trae}:
    \begin{equation}
        \mathbf{Z}=F_e(\mathbf{X})=\mathit{STA}\big(\mathit{VFM}(\mathbf{X})\big),\quad \hat{\mathbf{X}}=F_d(\mathbf{Z}),
    \label{eq:trae}
    \end{equation}
where $\mathbf{Z}\in\mathbb{R}^{(T/4)\times C\times h\times w}$ with $C=1152$, $h=H/16$, and $w=W/16$, and $\hat{\mathbf{X}}$ denotes the reconstructed video. Following RAE v2~\cite{singh2026improved}, we fuse features from multiple $\mathit{VFM}$ layers, and we interpolate its positional embeddings to support variable-resolution inputs.

\paragraph{Spatiotemporal Attention Pooling.} Let $\mathbf{f}_{i,p}\in\mathbb{R}^C$ denote the feature token at frame $i$ and spatial position $p$, and $\mathbf{z}_{t,p}$ the corresponding latent token, where $i=0,\dots,T-1$, $t=0,\dots,T/4-1$, and $p=0,\dots,hw-1$. STA Pool compresses the temporal length by $4\times$ in two steps. Tokens of adjacent frames at the same spatial position are concatenated along the channel dimension and linearly merged.
The merged tokens over all time steps and spatial positions are flattened into a single sequence and processed by two Transformer blocks with full spatiotemporal attention, where 3D RoPE encodes the temporal and spatial coordinates, as shown in~\cref{eq:sta_merge1}:
\begin{equation}
\begin{gathered}
    \mathbf{g}_{j,p} = \mathbf{W}_1[\mathbf{f}_{2j,p},\,\mathbf{f}_{2j+1,p}],\\
    \mathbf{u}_{j,p} = \mathit{Attn}(\mathcal{G})_{j,p},
\end{gathered}
\label{eq:sta_merge1}
\end{equation}
where $\mathcal{G}$ denotes the sequence of all tokens $\mathbf{g}_{j,p}$.

Adjacent time steps are merged again and normalized by LayerNorm without affine parameters, yielding latent tokens with $4\times$ temporal compression, as shown in~\cref{eq:sta_merge2}:
    \begin{equation}
        \mathbf{z}_{t,p}=\mathit{Norm}\big(\mathbf{W}_2[\mathbf{u}_{2t,p},\,\mathbf{u}_{2t+1,p}]\big),
    \label{eq:sta_merge2}
    \end{equation}
where $[\cdot,\cdot]$ denotes channel-wise concatenation, and $\mathbf{W}_1$ and $\mathbf{W}_2$ are learnable weights.

    \begin{figure}[t]
        \centering
        \includegraphics[width=0.9\linewidth]{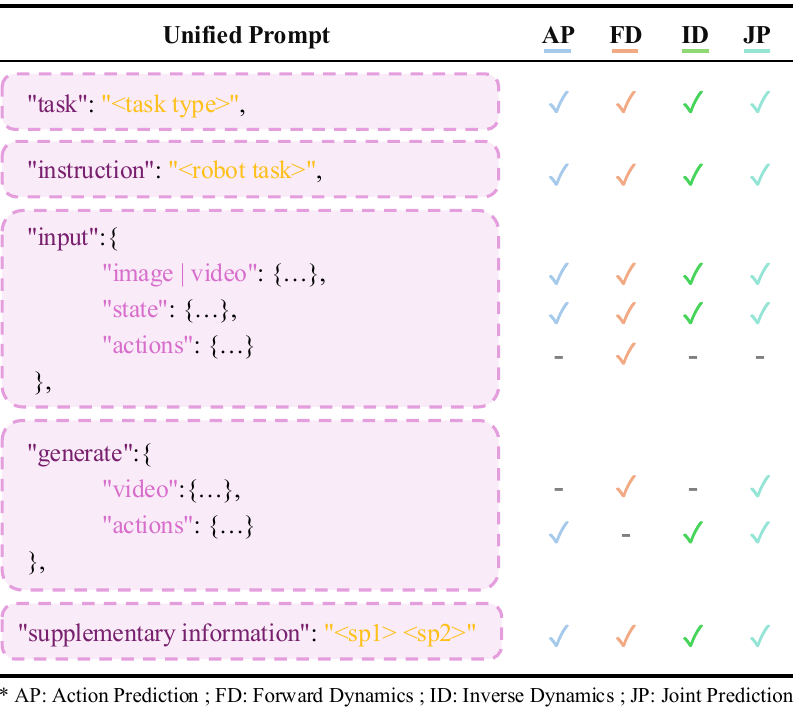}
        \vspace{-3mm}
        \caption{Unified structured prompt.}
        \vspace{-4mm}
        \label{fig:genius_prompts}
    \end{figure}

\paragraph{Temporal Context-Aware Decoder.}
The TCA Decoder retains the ViT-based reconstruction backbone of RAE~\cite{zheng2026diffusion} and uses a bounded temporal context window. Each latent time step reconstructs a four-frame chunk, attending to its own spatial tokens and those of up to $P-1$ preceding chunks. Attention is bidirectional within a chunk and causal across chunks, providing cross-chunk context for temporally consistent reconstruction. A final projection maps latent tokens to pixel patches with $4\times$ temporal upsampling, followed by depatchification.

\subsection{Genius-Holo}
\label{sec:genius_holo}

Genius-Holo instantiates the MoT design in~\cref{sec:overview} and extends~\cref{eq:problem} with text output $\hat{\ell}$ for vision-language understanding. The distribution factorizes into an understanding factor and a generation factor, modeled by the two towers respectively, as shown in~\cref{eq:genius_joint}:
    \begin{equation}
        p_\theta(\mathbf{A},\mathbf{Z},\hat{\ell}\mid\mathbf{x}_0,\ell)=
        \underbrace{p_\theta(\hat{\ell}\mid\mathbf{x}_0,\ell)}_{\text{understanding}}\,
        \underbrace{p_\theta(\mathbf{A},\mathbf{Z}\mid\mathbf{x}_0,\ell)}_{\text{generation}}.
    \label{eq:genius_joint}
    \end{equation}
\vspace{-3mm}

The understanding factor models text output autoregressively, and the generation factor models actions and future visual states via flow matching. By varying the conditioning and generation targets, the generation factor yields four tasks. The joint prediction task generates actions and future visual states, \ie, $p_\theta(\mathbf{A}, \mathbf{Z}\mid\mathbf{x}_0,\ell)$; action prediction generates actions alone, \ie, $p_\theta(\mathbf{A}\mid\mathbf{x}_0,\ell)$; forward dynamics predicts future visual states given actions, \ie, $p_\theta(\mathbf{Z}\mid\mathbf{x}_0,\ell,\mathbf{A})$; and inverse dynamics infers actions from the complete video, \ie, $p_\theta(\mathbf{A}\mid\mathbf{X},\ell)$. All tasks share the same framework; the task type, instruction, proprioceptive state, and input and output modalities are specified by structured text prompts, as illustrated in~\cref{fig:genius_prompts}.

\paragraph{Model Architecture.} The understanding tower $\mathit{U}$ encodes visual observations and text prompts using the pretrained VLM's native input representations. For forward dynamics, given actions are included in the prompt as FAST~\cite{pertsch2025fast} tokens. Text outputs are generated autoregressively within the same sequence, as shown in~\cref{eq:genius_text}:
    \begin{equation}
        p_\theta(\hat{\ell}\mid\mathbf{x}_0,\ell)
        =
        \prod_k
        p_\theta(\hat{\ell}_k\mid\hat{\ell}_{<k},\mathbf{x}_0,\ell),
    \label{eq:genius_text}
    \end{equation}
where $\hat{\ell}_k$ is the $k$-th output token. Actions and video share a generation tower $\mathit{G}$. Conditioned on the layer-wise features of $\mathit{U}$, it predicts the velocity fields of the noised actions $\mathbf{A}_\sigma$ and visual latents $\mathbf{Z}_\sigma$ at noise level $\sigma$, as shown in~\cref{eq:genius_velocity}:
    \begin{equation}
        \begin{aligned}
            (\hat{\mathbf{v}}_A,\hat{\mathbf{v}}_Z)
            &=
            \mathit{G}\big(
            \mathbf{A}_\sigma,\mathbf{Z}_\sigma,\sigma
            \mid\mathit{U}(\mathbf{x}_0,\ell)
            \big).
        \end{aligned}
    \label{eq:genius_velocity}
    \end{equation}

The noised actions $\mathbf{A}_\sigma$ and visual latents $\mathbf{Z}_\sigma$ are projected to the hidden dimension of the generation tower by an embodiment-specific linear layer and a linear layer, respectively. The two types of tokens are concatenated into the generation sequence, and separate action and visual heads predict their velocities. We use 3D RoPE to encode the spatiotemporal positions of visual tokens and the temporal positions of action tokens, while $\sigma$ modulates each layer through adaptive RMSNorm.

\paragraph{Joint Attention.} The towers interact through joint attention at each layer, as illustrated in~\cref{fig:genius_overview}(b). Understanding tokens use causal attention and cannot attend to generation tokens, so the forward computation of the understanding path is independent of generation, while gradients from the action and visual prediction objectives still update $\mathit{U}$ through joint attention. Generation tokens attend to all understanding tokens, except the FAST action tokens that $\mathit{U}$ generates, and interact bidirectionally among themselves, allowing actions and future visual states to constrain one another during denoising.

\begin{figure*}[t!]
    \centering
    \includegraphics[width=0.88\textwidth]{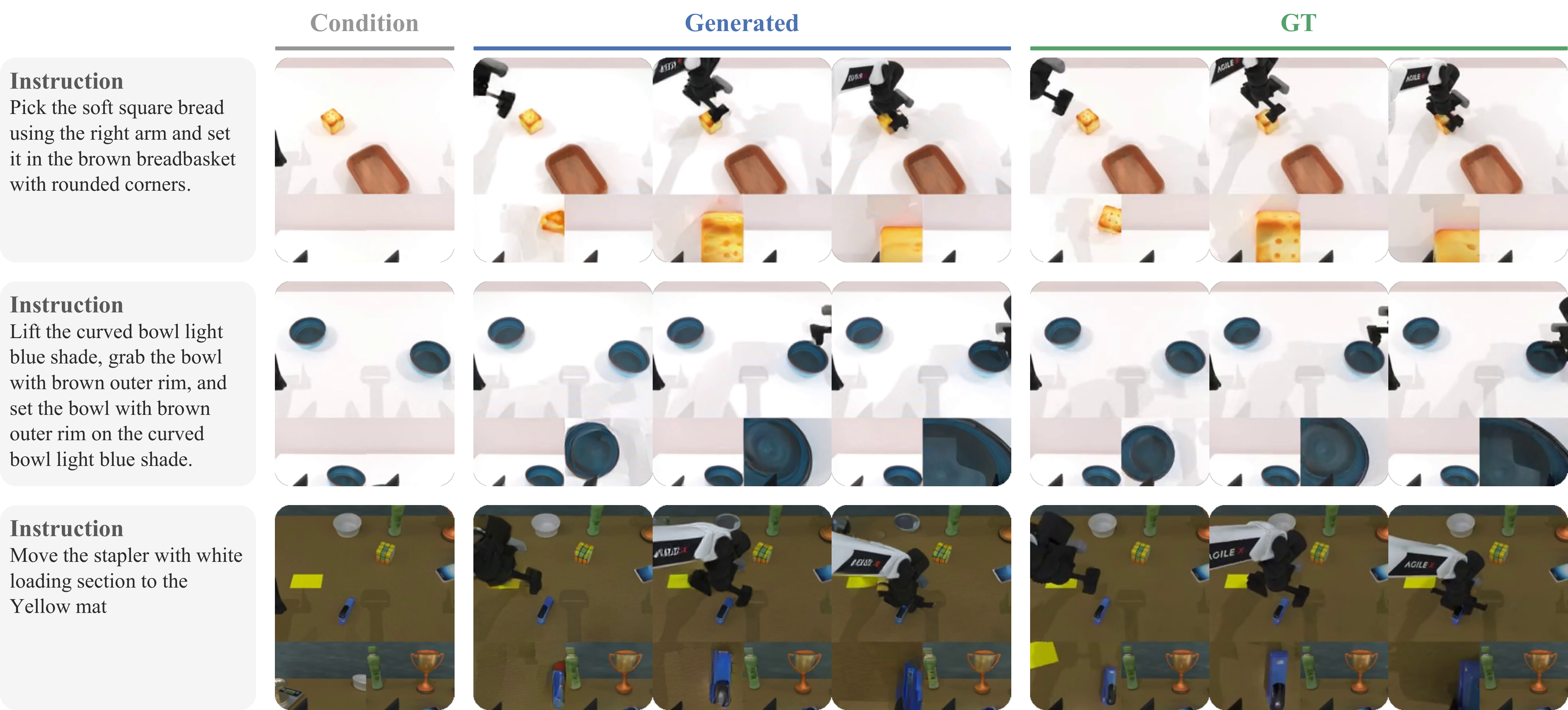}
    \vspace{-3mm}
    \caption{Qualitative results of action-conditioned world prediction on RoboTwin 2.0~\cite{chen2025robotwin}.}
    \vspace{-4mm}
    \label{fig:rollout}
\end{figure*}

\subsection{Training Recipe}
\label{sec:training_recipe}

We first train T-RAE for video reconstruction and keep it frozen while training Genius-Holo, which proceeds through multi-task joint pretraining and post-training on target robot data.

\paragraph{T-RAE Training.}
We keep VFM frozen and optimize the STA Pool and TCA Decoder
in two stages. Both stages use five aspect-ratio buckets shared with
Genius-Holo, with isotropic resizing, random cropping, and a single bucket
per micro-batch. Constrained cropping and resampling increase the nominal
9:16 bucket's share to 30\%, while retaining square and landscape inputs.
The decoder uses a chunk-causal attention mask: Stage~1 restricts attention
to the current chunk ($P=1$), while Stage~2 allows the current and up to
three preceding chunks ($P=4$). Stage~2 starts from Stage~1 EMA weights;
adversarial training is enabled during each stage's final two epochs.
Following V-RAE~\cite{guo2026v}, we use the reconstruction
objective shown in~\cref{eq:trae_loss}:
\begin{equation}
    \begin{aligned}
        \mathcal{L}_{\mathrm{rec}}={}&\mathcal{L}_{\mathrm{pix}}
        +\lambda_{\mathrm{LPIPS}}\mathcal{L}_{\mathrm{LPIPS}}\\
        &+\lambda_{\mathrm{Gram}}\mathcal{L}_{\mathrm{Gram}}
        +\lambda_{\mathrm{adv}}\mathcal{L}_{\mathrm{adv}},
    \end{aligned}
    \label{eq:trae_loss}
\end{equation}
where $\mathcal{L}_{\mathrm{pix}}$, $\mathcal{L}_{\mathrm{LPIPS}}$, and
$\mathcal{L}_{\mathrm{Gram}}$ denote L1 reconstruction, perceptual, and
Gram-matrix style losses, respectively. The adversarial loss uses a
discriminator with a frozen VideoMAE backbone and trainable prediction heads. We add Gaussian noise with randomly sampled strength to $\mathbf{Z}$
to encourage decoder robustness.
Training details and reconstruction comparisons are provided
in App.~\ref{app:ex_d}.
\paragraph{Multi-Task Joint Pretraining.} The understanding tower $\mathit{U}$ and generation tower $\mathit{G}$ are initialized from Qwen3-VL-2B~\cite{bai2025qwen3}, while the input projections and output heads for actions and vision are randomly initialized; T-RAE remains frozen, and all other parameters are optimized jointly. All tasks are trained jointly from the outset, without a separate VLM transfer or world-model adaptation stage. Robot trajectories and action-annotated egocentric human data provide the action and dynamics tasks in~\cref{sec:genius_holo}, action-free videos provide future visual supervision, and vision-language data provide continued understanding supervision. Data sources are sampled with weights proportional to their dataset sizes.

\paragraph{Post-Training on Target Robot Data.} Training continues on target robot data with the pretraining tasks and objectives to adapt the model to specific robots and manipulation tasks. This stage additionally includes FAST discrete action tokens~\cite{pertsch2025fast} in the text output $\hat{\ell}$, supervised by cross-entropy to provide direct action supervision to the understanding tower. This discrete action output objective is not used during pretraining.

\paragraph{Training Objective.} Continuous actions and visual latents are trained with flow matching. A generation target $\mathbf{Y}$ is linearly interpolated with standard Gaussian noise $\boldsymbol{\epsilon}_Y$ at noise level $\sigma\in[0,1]$, as shown in~\cref{eq:fm_interp}:
    \begin{equation}
        \mathbf{Y}_\sigma=(1-\sigma)\,\mathbf{Y}+\sigma\,\boldsymbol{\epsilon}_Y, \mathbf{Y}\in\{\mathbf{A},\mathbf{Z}\}.
    \label{eq:fm_interp}
    \end{equation}

Noise levels for visual latents use mode sampling with a resolution-dependent timestep shift~\cite{esser2024scaling}, while action noise levels follow $\mathrm{Beta}(1.5,1)$. $\mathit{G}$ regresses the target velocity $\boldsymbol{\epsilon}_Y-\mathbf{Y}$ with the loss shown in~\cref{eq:fm_loss}:
    \begin{equation}
        \mathcal{L}_{\mathrm{FM}}=\sum_{\mathbf{Y}\in\{\mathbf{A},\mathbf{Z}\}}\lambda_Y\,\mathbb{E}_{\sigma,\boldsymbol{\epsilon}_Y}\Big[\big\|\hat{\mathbf{v}}_Y-(\boldsymbol{\epsilon}_Y-\mathbf{Y})\big\|_2^2\Big],
    \label{eq:fm_loss}
    \end{equation}
where $\lambda_A$ and $\lambda_Z$ balance action and visual supervision; a modality's term is zero when the sample lacks its generation target. Text outputs are supervised by cross-entropy under~\cref{eq:genius_text}, yielding the overall objective shown in~\cref{eq:total_loss}:
    \begin{equation}
        \begin{aligned}
            \mathcal{L}=\mathcal{L}_{\mathrm{CE}}+\mathcal{L}_{\mathrm{FM}},
            \mathcal{L}_{\mathrm{CE}}=-\mathbb{E}\big[\log p_\theta(\hat{\ell}\mid\mathbf{x}_0,\ell)\big].
        \end{aligned}
    \label{eq:total_loss}
    \end{equation}

\paragraph{Action Inference.} For robotic control, the model generates only the future action sequence, conditioned on the current observation and text prompt. Actions are initialized from Gaussian noise, iteratively denoised with UniPC~\cite{zhao2023unipc}, and converted into joint commands of the target robot via inverse kinematics. Future video generation is not required during control inference.

\section{Experiments}
\subsection{Experimental Setup}

\begin{table}[ht]
    \centering
    \vspace{-1mm}
    \caption{Comparison with VLA and WAM baselines on LIBERO~\cite{liu2023libero}.
    The best results are highlighted in \textbf{bold}.}
    \vspace{-3mm}
    \resizebox{\columnwidth}{!}{%
        \begin{tabular}{cccccc}
        \toprule
        Methods & Spatial & Object & Goal & Long & Average \\
        \midrule
        $\pi_0$~\cite{black2024pi_0}
        & 98.0 & 96.8 & 94.4 & 88.4 & 94.4 \\
        $\pi_{0.5}$~\cite{intelligence2025pi_}
        & 98.8 & 98.2 & 98.0 & 92.4 & 96.9 \\
        GR00T-N1.6~\cite{bjorck2025gr00t}
        & 97.7 & 98.5 & 97.5 & 94.4 & 97.0 \\
        Xiaomi-Robotics-0~\cite{cai2026xiaomi}
        & 98.8 & \textbf{100.0} & 98.8 & 97.2 & 98.7 \\
        Fast-WAM~\cite{yuan2026fast}
        & 98.2 & \textbf{100.0} & 97.0 & 95.2 & 97.6 \\
        StarVLA~\cite{community2026starvla}
        & 97.8 & 98.6 & 96.2 & 93.8 & 96.6 \\
        LaWAM~\cite{chen2026lawam}
        & \textbf{99.4} & 99.6 & 98.4 & 97.0 & 98.6 \\
        LingBot-VA~\cite{li2026causal}
        & 98.5 & 99.6 & 97.2 & \textbf{98.5} & 98.5 \\
        Cosmos-Policy~\cite{kim2026cosmos}
        & 98.1 & \textbf{100.0} & 98.2 & 97.6 & 98.5 \\
        \midrule[0.3pt]
        Genius-Holo (Ours)
        & \textbf{99.4} & 99.8 & \textbf{99.4}
        & 98.4 & \textbf{99.2} \\
        \bottomrule
        \end{tabular}}
    \vspace{-4mm}
    \label{tab:libero_main}
\end{table}
\paragraph{Datasets and Metrics.}
We evaluate on LIBERO~\cite{liu2023libero}, RoboTwin
2.0~\cite{chen2025robotwin}, and four real-world manipulation tasks.
LIBERO~\cite{liu2023libero} comprises four suites covering spatial relations, object
categories, task goals, and long-horizon manipulation, each with
10 tasks evaluated over 50 initial states per task. RoboTwin 2.0~\cite{chen2025robotwin}
contains 50 dual-arm tasks evaluated under clean and randomized
conditions, with 100 episodes per task per condition. Real-world
evaluation uses 20 trials per task per method. We report Success
Rates (SR) for each LIBERO suite, each RoboTwin condition, and each
real-world task, together with their respective averages.
Action-conditioned video prediction is evaluated on held-out
robot trajectories using gFVD.
Detailed dataset descriptions, the pretraining data recipe,
and metric definitions are provided in App.~\ref{app:data_recipe} and~\ref{app:ex_d}.
\begin{table}[t]
    \centering
    \vspace{-1mm}
    \caption{Comparison on RoboTwin 2.0~\cite{chen2025robotwin}.
    The best results are highlighted in \textbf{bold}.}
    \vspace{-3mm}
    \resizebox{0.8\columnwidth}{!}{%
        \begin{tabular}{cccc}
        \toprule
        Methods & Clean & Randomized & Average \\
        \midrule
        $\pi_0$~\cite{black2024pi_0} & 65.9 & 58.4 & 62.2 \\
        $\pi_{0.5}$~\cite{intelligence2025pi_} & 82.7 & 76.8 & 79.8 \\
        Motus~\cite{bi2026motus} & 88.7 & 87.0 & 87.8 \\
        StarVLA~\cite{community2026starvla} & 88.7 & 87.8 & 88.3 \\
        Fast-WAM~\cite{yuan2026fast} & 91.9 & \textbf{91.8} & 91.8 \\
        InternVLA-A1~\cite{cai2026internvla} & 89.4 & 89.6 & 89.5 \\
        LaWAM~\cite{chen2026lawam} & 92.7 & 89.8 & 91.2 \\
        LingBot-VLA~\cite{wu2026pragmatic} & 88.6 & 86.7 & 87.6 \\
        LingBot-VA~\cite{li2026causal} & 92.9 & 91.5 & 92.2 \\
        \midrule[0.3pt]
        Genius-Holo (Ours) & \textbf{93.5} & 91.7 & \textbf{92.6} \\
        \bottomrule
        \end{tabular}}
    \vspace{-4mm}
    \label{tab:robotwin_main}
\end{table}
\paragraph{Implementation details.}
Genius-Holo uses bfloat16 and FSDP. Pretraining runs for 2 epochs
over the full dataset on 320 NVIDIA PRO5000 GPUs.
Post-training runs for 10 epochs on LIBERO~\cite{liu2023libero}
and RoboTwin 2.0~\cite{chen2025robotwin}, with global batch sizes
of 128 and 256, respectively. For RoboTwin 2.0~\cite{chen2025robotwin}, post-training
uses both clean and randomized demonstrations.
Both stages use FusedAdam ($\beta=(0.9,0.99)$, weight decay 0.05),
gradient-norm clipping at 1.0.
The learning rate reaches $2\times10^{-5}$ after 2,000 warmup
steps, then decays linearly to 10\% of its peak; action
input/output projections and action-modality embeddings use
$5\times$ this rate, and the visual module uses $0.1\times$.

T-RAE freezes its SigLIP2 So400m/16 NaFlex
encoder~\cite{tschannen2025siglip} and trains the STA Pool
and TCA Decoder on 16-frame clips using AdamW
(learning rate $3.5\times10^{-4}$, global batch size 768).
Its two stages last 6 and 7 epochs, each with adversarial
training during the final two epochs.

Real-world evaluation covers Stack \& Nest Cups, Unscrew \& Pour,
Ball Relay, and Fold Clothes. Data collection targets 25 hours/task.
Genius-Holo and $\pi_{0.5}$~\cite{intelligence2025pi_} share task-specific training data
and DAgger~\cite{ross2011reduction} post-training procedures;
each undergoes 20 physical trials per task, separate from DAgger
data collection. Genius-Holo inference uses 10
UniPC~\cite{zhao2023unipc} denoising steps. Task selection,
descriptions, and experimental configurations appear
in App.~\ref{app:ex_d}.

\subsection{Main Result}

\begin{figure*}[t]
    \centering
    \includegraphics[width=0.88\textwidth]{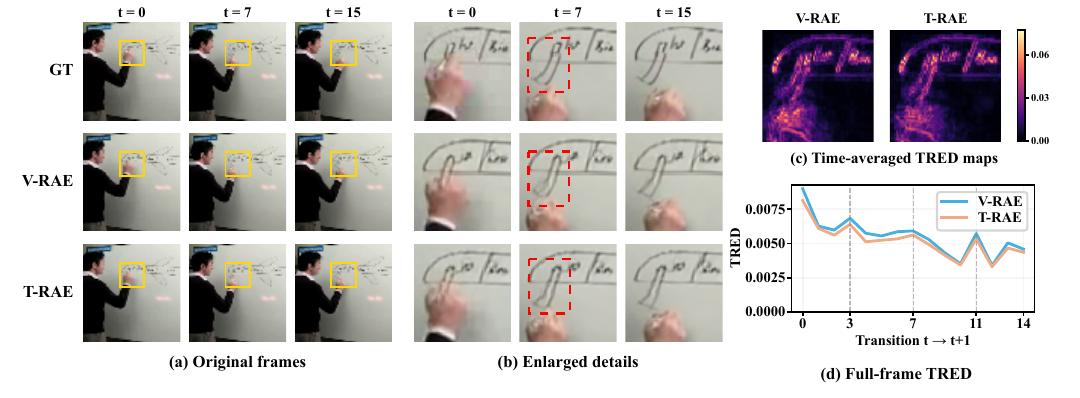}
    \vspace{-4mm}
    \caption{Reconstruction comparison on the UCF101~\cite{soomro2012ucf101} example:
    (a) original frames with the ROI marked in yellow;
    (b) enlarged details;
    (c) time-averaged TRED maps;
    (d) full-frame TRED, with dashed lines marking chunk boundaries.}
    \vspace{-4mm}
\label{fig:qualitative_reconstruction}
\end{figure*}

\paragraph{LIBERO.}
\cref{tab:libero_main} compares Genius-Holo with VLA and WAM
baselines on the four LIBERO~\cite{liu2023libero} suites.
Genius-Holo achieves the highest average success rate of 99.2\%,
outperforming the strongest VLA baseline
Xiaomi-Robotics-0~\cite{cai2026xiaomi} by 0.5 percentage points.
Among WAM baselines, LaWAM~\cite{chen2026lawam} also predicts
future states in a semantic feature space and attains the highest
average, yet Genius-Holo exceeds it by 0.6 percentage points.
Across individual suites, Genius-Holo obtains the best results on
Spatial and Goal (99.4\% each) and stays within 0.2 percentage
points of the best on Object and Long. These results demonstrate
that coupling task semantics with physical dynamics in a unified
model yields more effective language-conditioned manipulation than
VLA and WAM baselines.
\vspace{-4mm}
\paragraph{RoboTwin.}
As shown in~\cref{tab:robotwin_main}, Genius-Holo achieves the
highest average success rate of 92.6\%, outperforming the strongest
baseline LingBot-VA~\cite{li2026causal} by 0.4 percentage points.
It leads in the clean setting with a success rate of 93.5\%
and maintains a high success rate of 91.7\% under randomization.
These results support Genius-Holo's unified approach to semantic
understanding and dynamics modeling for complex dual-arm
manipulation and indicate robustness to environmental variation.
\vspace{-2mm}
\paragraph{Real-World Manipulation.}
\begin{table}[t]
    \centering
    \vspace{-1mm}
    \caption{Real-world manipulation results.
    We report success rates (\%) over 20 trials per task per method.
    The best results are highlighted in \textbf{bold}.}
    \vspace{-3mm}
    \resizebox{0.85\columnwidth}{!}{%
        \begin{tabular}{lcc}
        \toprule
        Task & $\pi_{0.5}$~\cite{intelligence2025pi_}
        & Genius-Holo (Ours) \\
        \midrule
        Stack \& Nest Cups & 60.0 & \textbf{85.0} \\
        Unscrew \& Pour    & 55.0 & \textbf{65.0} \\
        Ball Relay        & 50.0 & \textbf{70.0} \\
        Fold Clothes      & 85.0 & \textbf{100.0} \\
        \midrule
        Average & 62.5 & \textbf{80.0} \\
        \bottomrule
        \end{tabular}}
    \vspace{-4mm}
    \label{tab:real_robot}
\end{table}
We compare Genius-Holo with $\pi_{0.5}$~\cite{intelligence2025pi_}
on four real-world tasks using identical training data and
DAgger~\cite{ross2011reduction} post-training procedures.
Genius-Holo achieves an average success rate of 80.0\%,
outperforming $\pi_{0.5}$ by 17.5 percentage points, with gains
on all four tasks (\cref{tab:real_robot}). The largest improvements
occur on Stack \& Nest Cups and Ball Relay, at 25 and 20
percentage points, respectively, highlighting stronger performance
on sequential manipulation tasks. Genius-Holo demonstrates robust
transfer to real-world manipulation, completing tasks reliably
while maintaining precise spatial control.

\begin{table*}[t!]
    \caption{Reconstruction comparison on UCF101~\cite{soomro2012ucf101} test and K600~\cite{carreira2018short} validation. Metrics marked with $\dagger$ are multiplied by $10^3$. The best results are highlighted in \textbf{bold}.}
    \vspace{-3mm}
    \label{tab:cma_reconstruction}
    \centering
    {\footnotesize
    \setlength{\tabcolsep}{3pt}
    \begin{tabular}{@{}*{13}{c}@{}}
        \toprule
        \multirow{2}{*}[-0.5ex]{Method}
        & \multicolumn{6}{c}{UCF101~\cite{soomro2012ucf101} test}
        & \multicolumn{6}{c}{K600~\cite{carreira2018short} val} \\
        \cmidrule(lr){2-7} \cmidrule(lr){8-13}
        & LPIPS$\downarrow$ & PSNR$\uparrow$ & SSIM$\uparrow$ & rFVD$\downarrow$
        & TRED$^{\dagger}\downarrow$ & FDE$^{\dagger}\downarrow$
        & LPIPS$\downarrow$ & PSNR$\uparrow$ & SSIM$\uparrow$ & rFVD$\downarrow$
        & TRED$^{\dagger}\downarrow$ & FDE$^{\dagger}\downarrow$ \\
        \midrule
        V-RAE~\cite{guo2026v}
        & 0.142 & 26.39 & 0.815 & 9.96 & 17.01 & 26.35
        & 0.134 & 27.04 & 0.816 & 3.61 & 17.85 & 27.50 \\
        \textbf{T-RAE (ours)}
        & \textbf{0.133} & \textbf{26.96} & \textbf{0.826} & \textbf{8.93}
        & \textbf{16.03} & \textbf{25.14}
        & \textbf{0.125} & \textbf{27.68} & \textbf{0.828} & \textbf{2.95}
        & \textbf{16.68} & \textbf{26.01} \\
        \bottomrule
    \end{tabular}
    }
    \vspace{-4mm}
\end{table*}
\vspace{-3mm}
\paragraph{World Prediction Quality.}
We qualitatively evaluate action-conditioned video prediction on
held-out RoboTwin 2.0~\cite{chen2025robotwin} trajectories
(\cref{fig:rollout}). Across the three examples, the predictions
closely match the ground truth in scene appearance and arm motion,
while maintaining temporal consistency across the sampled timesteps.
The model also reproduces object responses to contact: in the
bowl-stacking task, the prediction accurately captures the bowl's
rightward displacement during gripper closure; in the stapler task,
prediction remains accurate in a randomized scene with tabletop
clutter. The qualitative results indicate that Genius-Holo captures
robot motion and contact-related object dynamics in the illustrated
settings. Additional qualitative results are provided in
App.~\ref{app:qualitative}.
\vspace{-3mm}
\paragraph{Reconstruction quality.}
To assess the decodability of T-RAE latents, we conduct an auxiliary
reconstruction comparison against V-RAE~\cite{guo2026v} on
UCF101~\cite{soomro2012ucf101} and
Kinetics-600~\cite{carreira2018short} (K-600).
Following V-RAE's training setup, we train standalone V-RAE and
T-RAE tokenizers with dedicated reconstruction decoders under
matched training and evaluation settings, independently of
Genius-Holo training. \cref{tab:cma_reconstruction} reports
our reproduced V-RAE baseline and T-RAE results.
T-RAE improves all six metrics, with PSNR gains of
$0.57$ and $0.64$\,dB on the two datasets, respectively,
alongside lower LPIPS and rFVD.
Lower TRED and FDE indicate more stable reconstruction errors
and closer agreement with ground-truth frame-to-frame changes.
\cref{fig:qualitative_reconstruction} provides a qualitative
comparison, with red dashed boxes highlighting local details
that T-RAE reconstructs more faithfully than V-RAE.
Compared with V-RAE, T-RAE improves both reconstruction fidelity
and temporal consistency, more accurately reproducing scene
details and frame-to-frame changes from semantic video latents.
Training and evaluation details are provided
in App.~\ref{app:ex_d}.

\subsection{Ablation}
All ablations are conducted on LIBERO~\cite{liu2023libero}. We hold out 10\% of the data for evaluating gFVD and inverse-dynamics MAE, excluding it from training; success rates use the standard LIBERO protocol. All variants are trained directly on LIBERO, without the pretraining
stage described in~\cref{sec:training_recipe}.
\begin{table}[t]
    \centering
    \vspace{-1mm}
    \caption{Ablation studies on LIBERO~\cite{liu2023libero}. ID MAE is reported in units of
    $10^{-2}$; gFVD is computed using S3D.
    The best results within each group are highlighted in \textbf{bold}.}
    \vspace{-3mm}
    \resizebox{\columnwidth}{!}{%
        \begin{tabular}{lcccc}
        \toprule
        Variant & SR $\uparrow$ & ID MAE $\downarrow$
        & FD gFVD $\downarrow$ & JP gFVD $\downarrow$ \\
        \midrule
        \multicolumn{5}{l}{\textbf{Training tasks}} \\
        Action prediction & 97.00 & -- & -- & -- \\
        Inverse dynamics & -- & \textbf{1.02} & -- & -- \\
        Joint prediction & 55.00 & -- & -- & 30.60 \\
        Forward dynamics & -- & -- & 25.20 & -- \\
        \midrule[0.3pt]
        Multi-task training & \textbf{97.60} & 1.06
        & \textbf{18.60} & \textbf{18.30} \\
        \midrule
        \multicolumn{5}{l}{\textbf{Conditioning strategy}} \\
        Split conditioning
        & 92.90 & 1.87 & 25.37 & 23.33 \\
        \midrule[0.3pt]
        Unified conditioning & \textbf{97.60} & \textbf{1.06}
        & \textbf{18.60} & \textbf{18.30} \\
        \midrule
        \multicolumn{5}{l}{\textbf{Visual representations}} \\
        Wan2.2 VAE~\cite{wan2025wan}
        & 96.70 & \textbf{0.97} & 19.30 & 19.50 \\
        RAE~\cite{zheng2026diffusion}
        & 96.25 & 1.08 & 95.51 & 92.59 \\
        \midrule[0.3pt]
        T-RAE & \textbf{97.60} & 1.06
        & \textbf{18.60} & \textbf{18.30} \\
        \bottomrule
        \end{tabular}}
    \vspace{-4mm}
    \label{tab:ablation_1}
\end{table}
\vspace{-2mm}
\paragraph{Effect of Multi-Task Training.}
We compare single-task and four-task training
in~\cref{tab:ablation_1} to assess the benefits of jointly learning
action and dynamics tasks. Joint training raises the manipulation
success rate from 97.00\% to 97.60\% relative to
action-prediction-only training. The gains are more pronounced
in world prediction: gFVD decreases from 25.20 to 18.60 for
forward dynamics and from 30.60 to 18.30 for joint prediction.
Inverse-dynamics MAE rises slightly from 1.02 to 1.06.
The overall results support four-task joint training as an effective
way to model actions and their visual consequences.
\paragraph{Effect of Unified Conditioning.}
To assess the benefit of a shared conditioning representation,
we compare split and unified conditioning in~\cref{tab:ablation_1}.
For generation tasks, split conditioning encodes text in the
understanding tower, but visual inputs and given actions in the
generation tower. Unified conditioning instead encodes all known
conditions in the understanding tower. Both variants preserve
the standard inputs for vision-language understanding tasks.
Unified conditioning raises the manipulation success rate from
92.90\% to 97.60\% and reduces inverse-dynamics MAE from 1.87
to 1.06. It also lowers gFVD from 25.37 to 18.60 for forward
dynamics and from 23.33 to 18.30 for joint prediction.
The consistent gains favor a shared understanding representation
that integrates task semantics, visual observations, and given actions.
\vspace{-3mm}
\paragraph{Effect of Visual Representations.}
To evaluate whether semantic video latents improve action learning
while preserving prediction fidelity, we compare T-RAE with the
reconstruction-oriented Wan2.2 VAE~\cite{wan2025wan} and
RAE~\cite{zheng2026diffusion} built on frozen SigLIP2 features.
As shown in~\cref{tab:ablation_1}, T-RAE improves manipulation
performance over the VAE while maintaining video prediction fidelity.
Compared with frame-wise RAE, it also substantially improves video
prediction quality, highlighting the role of temporal modeling in
semantic video representations. These results indicate that T-RAE's
semantic video latent space balances physical fidelity with action
relevance, enabling world prediction to provide more effective
supervision for action learning.

\section{Conclusion}
We presented Genius-Holo to connect task understanding with the physical consequences of robot actions. This goal shapes both the targets of visual prediction and the context that guides generation: T-RAE retains visual semantics in latents that decode into temporally coherent videos, while the dual-tower MoT architecture learns a common task context from understanding, prediction, and control supervision. Evaluations on LIBERO~\cite{liu2023libero}, RoboTwin 2.0~\cite{chen2025robotwin}, and four real-world manipulation tasks demonstrate the approach's effectiveness. The accompanying ablations support joint task learning and unified conditioning, and show that T-RAE improves manipulation performance while maintaining video prediction quality. Together, these results support integrating semantic grounding and physical foresight in policy learning.

\clearpage

{
    \small
    \bibliographystyle{ieeenat_fullname}
    \bibliography{main}

\begin{thebibliography}{93}
\providecommand{\natexlab}[1]{#1}
\providecommand{\url}[1]{\texttt{#1}}
\expandafter\ifx\csname urlstyle\endcsname\relax
  \providecommand{\doi}[1]{doi: #1}\else
  \providecommand{\doi}{doi: \begingroup \urlstyle{rm}\Url}\fi

\bibitem[Agarwal et~al.(2026)Agarwal, Ali, Allen, Antolini, Aubame, Azzolini,
  Bai, Bala, Balaji, Bapst, et~al.]{agarwal2026cosmos}
Niket Agarwal, Arslan Ali, Jon Allen, Martin Antolini, Adeline Aubame, Alisson
  Azzolini, Junjie Bai, Maciej Bala, Yogesh Balaji, Josh Bapst, et~al.
\newblock Cosmos 3: Omnimodal world models for physical ai.
\newblock \emph{arXiv preprint arXiv:2606.02800}, 2026.

\bibitem[Aggarwal et~al.(2021)Aggarwal, Mandowara, Agrawal, Khandelwal, Singla,
  and Garg]{aggarwal2021ecqa}
Shourya Aggarwal, Divyanshu Mandowara, Vishwajeet Agrawal, Dinesh Khandelwal,
  Parag Singla, and Dinesh Garg.
\newblock Explanations for commonsenseqa: New dataset and models.
\newblock In \emph{Annu. Meet. Assoc. Comput. Linguist. Int. Joint Conf. Nat.
  Lang. Process.}, pages 3050--3065, 2021.

\bibitem[Allshire et~al.(2026)Allshire, Singh, Singh, Rashid, Choi, McAllister,
  Yu, Chen, Huang, Abbeel, et~al.]{allshire2026abc130k}
Arthur Allshire, Himanshu~Gaurav Singh, Ritvik Singh, Adam Rashid, Hongsuk
  Choi, David McAllister, Justin Yu, Yiyuan Chen, Huang Huang, Pieter Abbeel,
  et~al.
\newblock Scalable behavior cloning with open data, training, and evaluation.
\newblock \emph{arXiv preprint arXiv:2606.27375}, 2026.

\bibitem[Bai et~al.(2025)Bai, Cai, Chen, Chen, Chen, Cheng, Deng, Ding, Gao,
  Ge, et~al.]{bai2025qwen3}
Shuai Bai, Yuxuan Cai, Ruizhe Chen, Keqin Chen, Xionghui Chen, Zesen Cheng,
  Lianghao Deng, Wei Ding, Chang Gao, Chunjiang Ge, et~al.
\newblock Qwen3-vl technical report.
\newblock \emph{arXiv preprint arXiv:2511.21631}, 2025.

\bibitem[Bi et~al.(2026)Bi, Tan, Xie, Wang, Huang, Liu, Zhao, Feng, Xiang,
  Rong, et~al.]{bi2026motus}
Hongzhe Bi, Hengkai Tan, Shenghao Xie, Zeyuan Wang, Shuhe Huang, Haitian Liu,
  Ruowen Zhao, Yao Feng, Chendong Xiang, Yinze Rong, et~al.
\newblock Motus: A unified latent action world model.
\newblock In \emph{CVPR}, pages 35101--35113, 2026.

\bibitem[Bjorck et~al.(2025)Bjorck, Casta{\~n}eda, Cherniadev, Da, Ding, Fan,
  Fang, Fox, Hu, Huang, et~al.]{bjorck2025gr00t}
Johan Bjorck, Fernando Casta{\~n}eda, Nikita Cherniadev, Xingye Da, Runyu Ding,
  Linxi Fan, Yu Fang, Dieter Fox, Fengyuan Hu, Spencer Huang, et~al.
\newblock Gr00t n1: An open foundation model for generalist humanoid robots.
\newblock \emph{arXiv preprint arXiv:2503.14734}, 2025.

\bibitem[Black et~al.(2024)Black, Brown, Driess, Esmail, Equi, Finn, Fusai,
  Groom, Hausman, Ichter, et~al.]{black2024pi_0}
Kevin Black, Noah Brown, Danny Driess, Adnan Esmail, Michael Equi, Chelsea
  Finn, Niccolo Fusai, Lachy Groom, Karol Hausman, Brian Ichter, et~al.
\newblock $\pi_0$: A vision-language-action flow model for general robot
  control.
\newblock \emph{arXiv preprint arXiv:2410.24164}, 2024.

\bibitem[Bu et~al.(2025)Bu, Yang, Cai, Gao, Ren, Yao, Luo, and
  Li]{bu2025univla}
Qingwen Bu, Yanting Yang, Jisong Cai, Shenyuan Gao, Guanghui Ren, Maoqing Yao,
  Ping Luo, and Hongyang Li.
\newblock Univla: Learning to act anywhere with task-centric latent actions.
\newblock \emph{arXiv preprint arXiv:2505.06111}, 2025.

\bibitem[Cai et~al.(2026{\natexlab{a}})Cai, Cai, Cao, Chen, He, Jiang, Li, Li,
  Li, Liu, et~al.]{cai2026internvla}
Junhao Cai, Zetao Cai, Jiafei Cao, Yilun Chen, Zeyu He, Lei Jiang, Hang Li,
  Hengjie Li, Yang Li, Yufei Liu, et~al.
\newblock Internvla-a1: Unifying understanding, generation and action for
  robotic manipulation.
\newblock \emph{arXiv preprint arXiv:2601.02456}, 2026{\natexlab{a}}.

\bibitem[Cai et~al.(2026{\natexlab{b}})Cai, Guo, He, Jin, Li, Lin, Liu, Liu,
  Ma, Ma, et~al.]{cai2026xiaomi}
Rui Cai, Jun Guo, Xinze He, Piaopiao Jin, Jie Li, Bingxuan Lin, Futeng Liu, Wei
  Liu, Fei Ma, Kun Ma, et~al.
\newblock Xiaomi-robotics-0: An open-sourced vision-language-action model with
  real-time execution.
\newblock \emph{arXiv preprint arXiv:2602.12684}, 2026{\natexlab{b}}.

\bibitem[Cai et~al.(2026{\natexlab{c}})Cai, Wang, Gu, Pu, Xu, Wang, Yin, Yang,
  Wei, Zhou, et~al.]{cai2026sensenova}
Zhongang Cai, Ruisi Wang, Chenyang Gu, Fanyi Pu, Junxiang Xu, Yubo Wang, Wanqi
  Yin, Zhitao Yang, Chen Wei, Tongxi Zhou, et~al.
\newblock Scaling spatial intelligence with multimodal foundation models.
\newblock In \emph{CVPR}, pages 7879--7890, 2026{\natexlab{c}}.

\bibitem[Carreira et~al.(2018)Carreira, Noland, Banki-Horvath, Hillier, and
  Zisserman]{carreira2018short}
Joao Carreira, Eric Noland, Andras Banki-Horvath, Chloe Hillier, and Andrew
  Zisserman.
\newblock A short note about {Kinetics-600}.
\newblock \emph{arXiv preprint arXiv:1808.01340}, 2018.

\bibitem[Chen et~al.(2026)Chen, Wang, Chen, Chen, Gao, Tang, Li, Liu, Yao, Li,
  et~al.]{chen2026lawam}
Jialei Chen, Kai Wang, Kang Chen, Shuaihang Chen, Feng Gao, Wenhao Tang,
  Zhiyuan Li, Weilin Liu, Zhuyu Yao, Boxun Li, et~al.
\newblock Lawam: Latent world action models for efficient dynamics-aware robot
  policies.
\newblock \emph{arXiv preprint arXiv:2606.15768}, 2026.

\bibitem[Chen et~al.(2024)Chen, Li, Dong, Zhang, He, Wang, Zhao, and
  Lin]{chen2024sharegpt4v}
Lin Chen, Jinsong Li, Xiaoyi Dong, Pan Zhang, Conghui He, Jiaqi Wang, Feng
  Zhao, and Dahua Lin.
\newblock Sharegpt4v: Improving large multi-modal models with better captions.
\newblock In \emph{ECCV}, pages 370--387, 2024.

\bibitem[Chen et~al.(2025)Chen, Chen, Chen, Cai, Liu, Li, Liang, Lin, Ge, Gu,
  et~al.]{chen2025robotwin}
Tianxing Chen, Zanxin Chen, Baijun Chen, Zijian Cai, Yibin Liu, Zixuan Li,
  Qiwei Liang, Xianliang Lin, Yiheng Ge, Zhenyu Gu, et~al.
\newblock Robotwin 2.0: A scalable data generator and benchmark with strong
  domain randomization for robust bimanual robotic manipulation.
\newblock \emph{arXiv preprint arXiv:2506.18088}, 2025.

\bibitem[Chen et~al.(2015)Chen, Fang, Lin, Vedantam, Gupta, Doll{\'a}r, and
  Zitnick]{chen2015microsoftcoco}
Xinlei Chen, Hao Fang, Tsung-Yi Lin, Ramakrishna Vedantam, Saurabh Gupta, Piotr
  Doll{\'a}r, and C~Lawrence Zitnick.
\newblock Microsoft coco captions: Data collection and evaluation server.
\newblock \emph{arXiv preprint arXiv:1504.00325}, 2015.

\bibitem[Cobbe et~al.(2021)Cobbe, Kosaraju, Bavarian, Chen, Jun, Kaiser,
  Plappert, Tworek, Hilton, Nakano, et~al.]{cobbe2021training_gsm8k}
Karl Cobbe, Vineet Kosaraju, Mohammad Bavarian, Mark Chen, Heewoo Jun, Lukasz
  Kaiser, Matthias Plappert, Jerry Tworek, Jacob Hilton, Reiichiro Nakano,
  et~al.
\newblock Training verifiers to solve math word problems.
\newblock \emph{arXiv preprint arXiv:2110.14168}, 2021.

\bibitem[Collaboration et~al.(2023)Collaboration, O’Neill, Rehman, Gupta,
  Maddukuri, Gupta, Padalkar, Lee, Pooley, Gupta,
  et~al.]{collaboration2023open}
OX-Embodiment Collaboration, Abby O’Neill, Abdul Rehman, Abhinav Gupta,
  Abhiram Maddukuri, Abhishek Gupta, Abhishek Padalkar, Abraham Lee, Acorn
  Pooley, Agrim Gupta, et~al.
\newblock Open x-embodiment: Robotic learning datasets and rt-x models.
\newblock \emph{arXiv preprint arXiv:2310.08864}, 1\penalty0 (2), 2023.

\bibitem[Community(2026)]{community2026starvla}
StarVLA Community.
\newblock Starvla: A lego-like codebase for vision-language-action model
  developing.
\newblock \emph{arXiv preprint arXiv:2604.05014}, 2026.

\bibitem[Damen et~al.(2022)Damen, Doughty, Farinella, Furnari, Kazakos, Ma,
  Moltisanti, Munro, Perrett, Price, et~al.]{damen2022epic}
Dima Damen, Hazel Doughty, Giovanni~Maria Farinella, Antonino Furnari,
  Evangelos Kazakos, Jian Ma, Davide Moltisanti, Jonathan Munro, Toby Perrett,
  Will Price, et~al.
\newblock Rescaling egocentric vision: Collection, pipeline and challenges for
  epic-kitchens-100.
\newblock \emph{IJCV}, 130\penalty0 (1):\penalty0 33--55, 2022.

\bibitem[Deitke et~al.(2025)Deitke, Clark, Lee, Tripathi, Yang, Park, Salehi,
  Muennighoff, Lo, Soldaini, et~al.]{deitke2025molmo_pixmo}
Matt Deitke, Christopher Clark, Sangho Lee, Rohun Tripathi, Yue Yang, Jae~Sung
  Park, Mohammadreza Salehi, Niklas Muennighoff, Kyle Lo, Luca Soldaini, et~al.
\newblock Molmo and pixmo: Open weights and open data for state-of-the-art
  vision-language models.
\newblock In \emph{CVPR}, pages 91--104, 2025.

\bibitem[Driess et~al.(2026)Driess, Springenberg, Ichter, Yu, Li-Bell, Pertsch,
  Ren, Walke, Vuong, Shi, et~al.]{driess2026knowledge}
Danny Driess, Jost Springenberg, Brian Ichter, Lili Yu, Adrian Li-Bell, Karl
  Pertsch, Allen Ren, Homer Walke, Quan Vuong, Lucy~Xiaoyang Shi, et~al.
\newblock Knowledge insulating vision-language-action models: Train fast, run
  fast, generalize better.
\newblock \emph{NeurIPS}, 38:\penalty0 102867--102888, 2026.

\bibitem[Esser et~al.(2024)Esser, Kulal, Blattmann, Entezari, M{\"u}ller,
  Saini, Levi, Lorenz, Sauer, Boesel, et~al.]{esser2024scaling}
Patrick Esser, Sumith Kulal, Andreas Blattmann, Rahim Entezari, Jonas
  M{\"u}ller, Harry Saini, Yam Levi, Dominik Lorenz, Axel Sauer, Frederic
  Boesel, et~al.
\newblock Scaling rectified flow transformers for high-resolution image
  synthesis.
\newblock In \emph{Int. Conf. Mach. Learn.}, 2024.

\bibitem[Fang et~al.(2026)Fang, Duan, Clay, Wang, Liu, Huang, Fan, Tsai, Chen,
  Wang, et~al.]{fang2026molmoact2}
Haoquan Fang, Jiafei Duan, Donovan Clay, Sam Wang, Shuo Liu, Weikai Huang,
  Xiang Fan, Wei-Chuan Tsai, Shirui Chen, Yi~Ru Wang, et~al.
\newblock Molmoact2: Action reasoning models for real-world deployment.
\newblock \emph{arXiv preprint arXiv:2605.02881}, 2026.

\bibitem[Fei et~al.(2025)Fei, Wang, Shi, Dai, Cai, Qian, Ji, He, Zhang, Fei,
  et~al.]{fei2025libero}
Senyu Fei, Siyin Wang, Junhao Shi, Zihao Dai, Jikun Cai, Pengfang Qian, Li Ji,
  Xinzhe He, Shiduo Zhang, Zhaoye Fei, et~al.
\newblock Libero-plus: In-depth robustness analysis of vision-language-action
  models.
\newblock \emph{arXiv preprint arXiv:2510.13626}, 2025.

\bibitem[Fourier ActionNet~Team(2025)]{team2025actionnet}
Yao~Mu Fourier ActionNet~Team.
\newblock Actionnet: A dataset for dexterous bimanual manipulation.
\newblock \url{https://action-net.org/}, 2025.

\bibitem[Grauman et~al.(2022)Grauman, Westbury, Byrne, Chavis, Furnari,
  Girdhar, Hamburger, Jiang, Liu, Liu, et~al.]{grauman2022ego4d}
Kristen Grauman, Andrew Westbury, Eugene Byrne, Zachary Chavis, Antonino
  Furnari, Rohit Girdhar, Jackson Hamburger, Hao Jiang, Miao Liu, Xingyu Liu,
  et~al.
\newblock Ego4d: Around the world in 3,000 hours of egocentric video.
\newblock In \emph{CVPR}, pages 18995--19012, 2022.

\bibitem[Grauman et~al.(2024)Grauman, Westbury, Torresani, Kitani, Malik,
  Afouras, Ashutosh, Baiyya, Bansal, Boote, et~al.]{grauman2024ego}
Kristen Grauman, Andrew Westbury, Lorenzo Torresani, Kris Kitani, Jitendra
  Malik, Triantafyllos Afouras, Kumar Ashutosh, Vijay Baiyya, Siddhant Bansal,
  Bikram Boote, et~al.
\newblock Ego-exo4d: Understanding skilled human activity from first-and
  third-person perspectives.
\newblock In \emph{CVPR}, pages 19383--19400, 2024.

\bibitem[Guo et~al.(2026)Guo, Wu, and Fei]{guo2026v}
Minghui Guo, Shengqiong Wu, and Hao Fei.
\newblock V-rae: Rethinking video latent spaces for generation.
\newblock \emph{arXiv preprint arXiv:2608.13556}, 2026.

\bibitem[Guo et~al.(2024)Guo, Hu, Zhang, Wang, Chen, Lu, and
  Chen]{guo2024prediction}
Yanjiang Guo, Yucheng Hu, Jianke Zhang, Yen-Jen Wang, Xiaoyu Chen, Chaochao Lu,
  and Jianyu Chen.
\newblock Prediction with action: Visual policy learning via joint denoising
  process.
\newblock \emph{NeurIPS}, 37:\penalty0 112386--112410, 2024.

\bibitem[Hou et~al.(2025)Hou, Wu, Liu, Che, Wu, Liao, Li, He, Feng, Jin,
  et~al.]{hou2025robomind}
Chengkai Hou, Kun Wu, Jiaming Liu, Zhengping Che, Di Wu, Fei Liao, Guangrun Li,
  Jingyang He, Qiuxuan Feng, Zhao Jin, et~al.
\newblock Robomind 2.0: A multimodal, bimanual mobile manipulation dataset for
  generalizable embodied intelligence.
\newblock \emph{arXiv preprint arXiv:2512.24653}, 2025.

\bibitem[Huang et~al.(2026)Huang, Zeng, Tang, Cai, Lu, and Cai]{huang2026mimic}
Renming Huang, Chendong Zeng, Wenjing Tang, Jintian Cai, Cewu Lu, and Panpan
  Cai.
\newblock Mimic intent, not just trajectories.
\newblock \emph{arXiv preprint arXiv:2602.08602}, 2026.

\bibitem[Intelligence et~al.(2025)Intelligence, Black, Brown, Darpinian,
  Dhabalia, Driess, Esmail, Equi, Finn, Fusai, et~al.]{intelligence2025pi_}
Physical Intelligence, Kevin Black, Noah Brown, James Darpinian, Karan
  Dhabalia, Danny Driess, Adnan Esmail, Michael Equi, Chelsea Finn, Niccolo
  Fusai, et~al.
\newblock $\pi_{0.5}$: a vision-language-action model with open-world
  generalization.
\newblock \emph{arXiv preprint arXiv:2504.16054}, 2025.

\bibitem[Jha et~al.(2026)Jha, Zholus, Chandar, et~al.]{jha2026reconstruction}
Saurav Jha, Artem Zholus, Sarath Chandar, et~al.
\newblock Reconstruction or semantics? what makes a latent space useful for
  robotic world models.
\newblock \emph{arXiv preprint arXiv:2605.06388}, 2026.

\bibitem[Jia et~al.(2025)Jia, Zhang, Qian, Wu, Sun, Li, Liu, Lin, Zhai, and
  Min]{jia2025vqa2}
Ziheng Jia, Zicheng Zhang, Jiaying Qian, Haoning Wu, Wei Sun, Chunyi Li,
  Xiaohong Liu, Weisi Lin, Guangtao Zhai, and Xiongkuo Min.
\newblock Vqa2: visual question answering for video quality assessment.
\newblock In \emph{ACM MM}, pages 6751--6760, 2025.

\bibitem[Jiang et~al.(2026{\natexlab{a}})Jiang, Liu, Wang, Sun, Chen, Wang,
  Wang, Chen, Yao, Zhao, et~al.]{jiang2026rethinking}
Haoyi Jiang, Liu Liu, Xinjiang Wang, Zhihao Sun, Zequn Chen, Sen Wang, Xinjie
  Wang, Xia Chen, Jingfeng Yao, Weiheng Zhao, et~al.
\newblock Rethinking representations for world-action modeling.
\newblock \emph{arXiv preprint arXiv:2609.38163}, 2026{\natexlab{a}}.

\bibitem[Jiang et~al.(2026{\natexlab{b}})Jiang, Yuan, Liu, Lu, Cui, Liu, Cheng,
  Gao, Xu, and Zhao]{jiang2026galaxy}
Tao Jiang, Tianyuan Yuan, Yicheng Liu, Chenhao Lu, Jianning Cui, Xiao Liu,
  Shuiqi Cheng, Jiyang Gao, Huazhe Xu, and Hang Zhao.
\newblock Galaxy open-world dataset and g0 dual-system vla model.
\newblock In \emph{2026 IEEE International Conference on Robotics and
  Automation (ICRA)}, pages 20749--20756. IEEE, 2026{\natexlab{b}}.

\bibitem[Johnson et~al.(2017)Johnson, Hariharan, Van Der~Maaten, Fei-Fei,
  Lawrence~Zitnick, and Girshick]{johnson2017clevr}
Justin Johnson, Bharath Hariharan, Laurens Van Der~Maaten, Li Fei-Fei, C
  Lawrence~Zitnick, and Ross Girshick.
\newblock Clevr: A diagnostic dataset for compositional language and elementary
  visual reasoning.
\newblock In \emph{CVPR}, pages 2901--2910, 2017.

\bibitem[Kim et~al.(2026)Kim, Gao, Lin, Lin, Ge, Lam, Liang, Song, Liu, Finn,
  et~al.]{kim2026cosmos}
Moo~Jin Kim, Yihuai Gao, Tsung-Yi Lin, Yen-Chen Lin, Yunhao Ge, Grace Lam,
  Percy Liang, Shuran Song, Ming-Yu Liu, Chelsea Finn, et~al.
\newblock Cosmos policy: Fine-tuning video models for visuomotor control and
  planning.
\newblock \emph{arXiv preprint arXiv:2601.16163}, 2026.

\bibitem[Krishna et~al.(2017)Krishna, Hata, Ren, Fei-Fei, and
  Carlos~Niebles]{krishna2017activity}
Ranjay Krishna, Kenji Hata, Frederic Ren, Li Fei-Fei, and Juan Carlos~Niebles.
\newblock Dense-captioning events in videos.
\newblock In \emph{ICCV}, pages 706--715, 2017.

\bibitem[Lambert et~al.(2024)Lambert, Morrison, Pyatkin, Huang, Ivison,
  Brahman, Miranda, Liu, Dziri, Lyu, et~al.]{lambert2024tulu}
Nathan Lambert, Jacob Morrison, Valentina Pyatkin, Shengyi Huang, Hamish
  Ivison, Faeze Brahman, Lester James~V Miranda, Alisa Liu, Nouha Dziri, Shane
  Lyu, et~al.
\newblock Tulu 3: Pushing frontiers in open language model post-training.
\newblock \emph{arXiv preprint arXiv:2411.15124}, 2024.

\bibitem[Lauren{\c{c}}on et~al.(2023)Lauren{\c{c}}on, Saulnier, Tronchon,
  Bekman, Singh, Lozhkov, Wang, Karamcheti, Rush, Kiela,
  et~al.]{laurenccon2023obelics}
Hugo Lauren{\c{c}}on, Lucile Saulnier, L{\'e}o Tronchon, Stas Bekman, Amanpreet
  Singh, Anton Lozhkov, Thomas Wang, Siddharth Karamcheti, Alexander Rush,
  Douwe Kiela, et~al.
\newblock Obelics: An open web-scale filtered dataset of interleaved image-text
  documents.
\newblock \emph{NeurIPS}, 36:\penalty0 71683--71702, 2023.

\bibitem[Li et~al.(2023)Li, Zhang, Wong, Gokmen, Srivastava,
  Mart{\'\i}n-Mart{\'\i}n, Wang, Levine, Lingelbach, Sun,
  et~al.]{li2023behavior}
Chengshu Li, Ruohan Zhang, Josiah Wong, Cem Gokmen, Sanjana Srivastava, Roberto
  Mart{\'\i}n-Mart{\'\i}n, Chen Wang, Gabrael Levine, Michael Lingelbach,
  Jiankai Sun, et~al.
\newblock Behavior-1k: A benchmark for embodied ai with 1,000 everyday
  activities and realistic simulation.
\newblock In \emph{CoRL}, pages 80--93, 2023.

\bibitem[Li et~al.(2026)Li, Zhang, Luo, Yang, Wang, Han, Yu, Gao, Xue, Zhu,
  et~al.]{li2026causal}
Lin Li, Qihang Zhang, Yiming Luo, Shuai Yang, Ruilin Wang, Fei Han, Mingrui Yu,
  Zelin Gao, Nan Xue, Xing Zhu, et~al.
\newblock Causal world modeling for robot control.
\newblock \emph{arXiv preprint arXiv:2601.21998}, 2026.

\bibitem[Li et~al.(2024)Li, Tu, Hui, Wang, Zhao, Xiao, Ren, Mei, Liu, Zheng,
  et~al.]{li2024if}
Xianhang Li, Haoqin Tu, Mude Hui, Zeyu Wang, Bingchen Zhao, Junfei Xiao,
  Sucheng Ren, Jieru Mei, Qing Liu, Huangjie Zheng, et~al.
\newblock What if we recaption billions of web images with llama-3?
\newblock \emph{arXiv preprint arXiv:2406.08478}, 2024.

\bibitem[Liang et~al.(2024)Liang, Yu, Luo, Iyer, Dong, Zhou, Ghosh, Lewis, Yih,
  Zettlemoyer, et~al.]{liang2024mixture}
Weixin Liang, Lili Yu, Liang Luo, Srinivasan Iyer, Ning Dong, Chunting Zhou,
  Gargi Ghosh, Mike Lewis, Wen-tau Yih, Luke Zettlemoyer, et~al.
\newblock Mixture-of-transformers: A sparse and scalable architecture for
  multi-modal foundation models.
\newblock \emph{arXiv preprint arXiv:2411.04996}, 2024.

\bibitem[Liu et~al.(2023)Liu, Zhu, Gao, Feng, Liu, Zhu, and
  Stone]{liu2023libero}
Bo Liu, Yifeng Zhu, Chongkai Gao, Yihao Feng, Qiang Liu, Yuke Zhu, and Peter
  Stone.
\newblock Libero: Benchmarking knowledge transfer for lifelong robot learning.
\newblock \emph{NeurIPS}, 36:\penalty0 44776--44791, 2023.

\bibitem[Mees et~al.(2022)Mees, Hermann, Rosete-Beas, and
  Burgard]{mees2022calvin}
Oier Mees, Lukas Hermann, Erick Rosete-Beas, and Wolfram Burgard.
\newblock Calvin: A benchmark for language-conditioned policy learning for
  long-horizon robot manipulation tasks.
\newblock \emph{IEEE RA-L}, 7\penalty0 (3):\penalty0 7327--7334, 2022.

\bibitem[Mur-Labadia et~al.(2026)Mur-Labadia, Muckley, Bar, Assran, Sinha,
  Rabbat, LeCun, and Ballas]{mur2026v}
Lorenzo Mur-Labadia, Matthew Muckley, Amir Bar, Mido Assran, Koustuv Sinha,
  Mike Rabbat, Yann LeCun, and Nicolas Ballas.
\newblock V-jepa 2.1: Unlocking dense features in video self-supervised
  learning.
\newblock In \emph{ECCV}, pages 671--689, 2026.

\bibitem[Nasiriany et~al.(2026)Nasiriany, Nasiriany, Maddukuri, and
  Zhu]{nasiriany2026robocasa365}
Soroush Nasiriany, Sep Nasiriany, Abhiram Maddukuri, and Yuke Zhu.
\newblock Robocasa365: A large-scale simulation framework for training and
  benchmarking generalist robots.
\newblock In \emph{ICLR}, pages 98643--98667, 2026.

\bibitem[Ni et~al.(2026)Ni, Zhou, Zhou, Liu, Wang, Zhu, Wang, Deng, Ye, Li,
  et~al.]{ni2026gigaworld}
Chaojun Ni, Xinyu Zhou, Yukun Zhou, Jingyu Liu, Xiaofeng Wang, Zheng Zhu, Yang
  Wang, Qiuping Deng, Yun Ye, Hao Li, et~al.
\newblock Gigaworld-policy: An efficient action-centered world--action model.
\newblock In \emph{European Conference on Computer Vision}, pages 315--333.
  Springer, 2026.

\bibitem[Oquab et~al.(2023)Oquab, Darcet, Moutakanni, Vo, Szafraniec, Khalidov,
  Fernandez, Haziza, Massa, El-Nouby, et~al.]{oquab2023dinov2}
Maxime Oquab, Timoth{\'e}e Darcet, Th{\'e}o Moutakanni, Huy Vo, Marc
  Szafraniec, Vasil Khalidov, Pierre Fernandez, Daniel Haziza, Francisco Massa,
  Alaaeldin El-Nouby, et~al.
\newblock Dinov2: Learning robust visual features without supervision.
\newblock \emph{arXiv preprint arXiv:2304.07193}, 2023.

\bibitem[Penedo et~al.(2024)Penedo, Kydl{\'\i}{\v{c}}ek, Lozhkov, Mitchell,
  Raffel, Von~Werra, Wolf, et~al.]{penedo2024fineweb}
Guilherme Penedo, Hynek Kydl{\'\i}{\v{c}}ek, Anton Lozhkov, Margaret Mitchell,
  Colin Raffel, Leandro Von~Werra, Thomas Wolf, et~al.
\newblock The fineweb datasets: Decanting the web for the finest text data at
  scale.
\newblock \emph{NeurIPS}, 37:\penalty0 30811--30849, 2024.

\bibitem[Pertsch et~al.(2025)Pertsch, Stachowicz, Ichter, Driess, Nair, Vuong,
  Mees, Finn, and Levine]{pertsch2025fast}
Karl Pertsch, Kyle Stachowicz, Brian Ichter, Danny Driess, Suraj Nair, Quan
  Vuong, Oier Mees, Chelsea Finn, and Sergey Levine.
\newblock Fast: Efficient action tokenization for vision-language-action
  models.
\newblock \emph{arXiv preprint arXiv:2501.09747}, 2025.

\bibitem[Punamiya et~al.(2026)Punamiya, Kareer, Liu, Citron, Qiu, Cai,
  Gavryushin, Chen, Liconti, Zhu, et~al.]{punamiya2026egoverse}
Ryan Punamiya, Simar Kareer, Zeyi Liu, Josh Citron, Ri-Zhao Qiu, Xiongyi Cai,
  Alexey Gavryushin, Jiaqi Chen, Davide Liconti, Lawrence~Y Zhu, et~al.
\newblock Egoverse: An egocentric human dataset for robot learning from around
  the world.
\newblock \emph{arXiv preprint arXiv:2604.07607}, 2026.

\bibitem[Qiu et~al.(2026)Qiu, Li, Chen, Ge, Ge, and Liu]{qiu2026making}
Lu Qiu, Yizhuo Li, Yi Chen, Yuying Ge, Yixiao Ge, and Xihui Liu.
\newblock Making foresight actionable: Repurposing representation alignment in
  world action models.
\newblock \emph{arXiv preprint arXiv:2606.12217}, 2026.

\bibitem[Rombach(2022)]{rombach2022high}
Robin Rombach.
\newblock High-resolution image synthesis with latent diffusion models.
\newblock \emph{arXiv preprint arXiv:2112.10752}, 2022.

\bibitem[Ross et~al.(2011)Ross, Gordon, and Bagnell]{ross2011reduction}
St{\'e}phane Ross, Geoffrey Gordon, and Drew Bagnell.
\newblock A reduction of imitation learning and structured prediction to
  no-regret online learning.
\newblock In \emph{Int. Conf. Artif. Intell. Stat.}, pages 627--635, 2011.

\bibitem[Singh et~al.(2026)Singh, Zheng, Wu, Zhang, Shechtman, and
  Xie]{singh2026improved}
Jaskirat Singh, Boyang Zheng, Zongze Wu, Richard Zhang, Eli Shechtman, and
  Saining Xie.
\newblock Improved baselines with representation autoencoders.
\newblock \emph{arXiv preprint arXiv:2605.18324}, 2026.

\bibitem[Soomro et~al.(2012)Soomro, Zamir, and Shah]{soomro2012ucf101}
Khurram Soomro, Amir~Roshan Zamir, and Mubarak Shah.
\newblock {UCF101}: A dataset of 101 human actions classes from videos in the
  wild.
\newblock \emph{arXiv preprint arXiv:1212.0402}, 2012.

\bibitem[Sun et~al.(2026)Sun, Zhang, Qi, Ren, Liu, Zhu, Sun, Jin, and
  Chen]{sun2026vla}
Jingwen Sun, Wenyao Zhang, Zekun Qi, Shaojie Ren, Zezhi Liu, Hanxin Zhu,
  Guangzhong Sun, Xin Jin, and Zhibo Chen.
\newblock Vla-jepa: Enhancing vision-language-action model with latent world
  model.
\newblock In \emph{ECCV}, pages 478--497, 2026.

\bibitem[Team(2026)]{agibotworld2026}
AgiBot~World Team.
\newblock Agibot world 2026.
\newblock \url{https://huggingface.co/datasets/agibot-world/AgiBotWorld2026},
  2026.

\bibitem[Tong et~al.(2024)Tong, Brown, Wu, Woo, Middepogu, Akula, Yang, Yang,
  Iyer, Pan, et~al.]{tong2024cambrian}
Shengbang Tong, Ellis Brown, Penghao Wu, Sanghyun Woo, Manoj Middepogu, Sai~C
  Akula, Jihan Yang, Shusheng Yang, Adithya Iyer, Xichen Pan, et~al.
\newblock Cambrian-1: A fully open, vision-centric exploration of multimodal
  llms.
\newblock \emph{NeurIPS}, 37:\penalty0 87310--87356, 2024.

\bibitem[Tong et~al.(2026)Tong, Zheng, Wang, Tang, Ma, Brown, Yang, Fergus,
  LeCun, and Xie]{tong2026scaling}
Shengbang Tong, Boyang Zheng, Ziteng Wang, Bingda Tang, Nanye Ma, Ellis Brown,
  Jihan Yang, Rob Fergus, Yann LeCun, and Saining Xie.
\newblock Scaling text-to-image diffusion transformers with representation
  autoencoders.
\newblock \emph{arXiv preprint arXiv:2601.16208}, 2026.

\bibitem[Tschannen et~al.(2025)Tschannen, Gritsenko, Wang, Naeem,
  Alabdulmohsin, Parthasarathy, Evans, Beyer, Xia, Mustafa,
  et~al.]{tschannen2025siglip}
Michael Tschannen, Alexey Gritsenko, Xiao Wang, Muhammad~Ferjad Naeem, Ibrahim
  Alabdulmohsin, Nikhil Parthasarathy, Talfan Evans, Lucas Beyer, Ye Xia, Basil
  Mustafa, et~al.
\newblock Siglip 2: Multilingual vision-language encoders with improved
  semantic understanding, localization, and dense features.
\newblock \emph{arXiv preprint arXiv:2502.14786}, 2025.

\bibitem[Tseng et~al.(2021)Tseng, Jiang, Liu, Yang, and
  Yang]{tseng2021regularizing}
Hung-Yu Tseng, Lu Jiang, Ce Liu, Ming-Hsuan Yang, and Weilong Yang.
\newblock Regularizing generative adversarial networks under limited data.
\newblock In \emph{CVPR}, pages 7917--7927. IEEE, 2021.

\bibitem[Walke et~al.(2023)Walke, Black, Zhao, Vuong, Zheng, Hansen-Estruch,
  He, Myers, Kim, Du, et~al.]{walke2023bridgedata}
Homer~Rich Walke, Kevin Black, Tony~Z Zhao, Quan Vuong, Chongyi Zheng, Philippe
  Hansen-Estruch, Andre~Wang He, Vivek Myers, Moo~Jin Kim, Max Du, et~al.
\newblock Bridgedata v2: A dataset for robot learning at scale.
\newblock In \emph{CoRL}, pages 1723--1736, 2023.

\bibitem[Wan et~al.(2025)Wan, Wang, Ai, Wen, Mao, Xie, Chen, Yu, Zhao, Yang,
  et~al.]{wan2025wan}
Team Wan, Ang Wang, Baole Ai, Bin Wen, Chaojie Mao, Chen-Wei Xie, Di Chen,
  Feiwu Yu, Haiming Zhao, Jianxiao Yang, et~al.
\newblock Wan: Open and advanced large-scale video generative models.
\newblock \emph{arXiv preprint arXiv:2503.20314}, 2025.

\bibitem[Wang et~al.(2026)Wang, Li, Wang, Zhang, Li, Chen, Wang, and
  Zhang]{wang2026unified}
Yuqi Wang, Xinghang Li, Wenxuan Wang, Junbo Zhang, Yingyan Li, Yuntao Chen,
  Xinlong Wang, and Zhaoxiang Zhang.
\newblock Unified vision-language-action model.
\newblock In \emph{ICLR}, pages 80929--80944, 2026.

\bibitem[World et~al.(2025)World, Bu, Cai, Chen, Cui, Ding, Feng, Gao, He, Hu,
  et~al.]{world2025agibot}
AgiBot World, Qingwen Bu, Jisong Cai, Li Chen, Xiuqi Cui, Yan Ding, Siyuan
  Feng, Shenyuan Gao, Xindong He, Xuan Hu, et~al.
\newblock Agibot world colosseo: A large-scale manipulation platform for
  scalable and intelligent embodied systems.
\newblock \emph{arXiv preprint arXiv:2503.06669}, 2025.

\bibitem[Wu et~al.(2025)Wu, Liu, Xie, Wang, Li, Yang, Li, Zhu, Wu, Liu,
  et~al.]{wu2025robocoin}
Shihan Wu, Xuecheng Liu, Shaoxuan Xie, Pengwei Wang, Xinghang Li, Bowen Yang,
  Zhe Li, Kai Zhu, Hongyu Wu, Yiheng Liu, et~al.
\newblock Robocoin: An open-sourced bimanual robotic data collection for
  integrated manipulation.
\newblock \emph{arXiv preprint arXiv:2511.17441}, 2025.

\bibitem[Wu et~al.(2026)Wu, Lu, Wang, Yang, Liu, Wang, Zhu, Sun, Wang, Ma,
  et~al.]{wu2026pragmatic}
Wei Wu, Fan Lu, Yunnan Wang, Shuai Yang, Shi Liu, Fangjing Wang, Qian Zhu, He
  Sun, Yong Wang, Shuailei Ma, et~al.
\newblock A pragmatic vla foundation model.
\newblock \emph{arXiv preprint arXiv:2601.18692}, 2026.

\bibitem[Xie et~al.(2026)Xie, Wu, Hu, Huang, and Jiang]{xie2026videorae}
Zhihao Xie, Junfeng Wu, Xinting Hu, Junchao Huang, and Li Jiang.
\newblock Videorae: Taming video foundation models for generative modeling via
  representation autoencoders.
\newblock \emph{arXiv preprint arXiv:2607.14088}, 2026.

\bibitem[Yakefu et~al.(2025)Yakefu, Xie, Xu, Zhang, Zhou, Jia, Yang, Fan,
  Zhang, Peng, et~al.]{yakefu2025robochallenge}
Adina Yakefu, Bin Xie, Chongyang Xu, Enwen Zhang, Erjin Zhou, Fan Jia, Haitao
  Yang, Haoqiang Fan, Haowei Zhang, Hongyang Peng, et~al.
\newblock Robochallenge: Large-scale real-robot evaluation of embodied
  policies.
\newblock \emph{arXiv preprint arXiv:2510.17950}, 2025.

\bibitem[Yan et~al.(2026)Yan, Li, He, Zhong, Yu, Song, Zhu, Zheng, Du, You,
  et~al.]{yan2026robust}
Haodong Yan, Junfeng Li, Junjie He, Zhide Zhong, MingMing Yu, Wenxuan Song,
  Jiaguan Zhu, Yangyang Zheng, Yuqiao Du, Jiadi You, et~al.
\newblock Robust-wam: Bridging generative pretraining and semantic foresight in
  world-action models.
\newblock \emph{arXiv preprint arXiv:2608.05903}, 2026.

\bibitem[Yang et~al.(2026{\natexlab{a}})Yang, Song, Wang, Sheng, Fang, Zhou,
  He, Yan, Chen, Sun, et~al.]{yang20264d}
Lishan Yang, Wenxuan Song, Xi Wang, Pingyue Sheng, Zheng Fang, Ziyang Zhou,
  Junjie He, Haodong Yan, Jiayi Chen, Nan Sun, et~al.
\newblock 4d-wam: Infusing spatiotemporal awareness into world action models
  through trajectory fields.
\newblock \emph{arXiv preprint arXiv:2608.08023}, 2026{\natexlab{a}}.

\bibitem[Yang et~al.(2026{\natexlab{b}})Yang, Zhu, Li, Huang, Yan, Zhou, Liu,
  Li, Li, Wang, et~al.]{yang2026vstp}
Rui Yang, Ziyu Zhu, Yanwei Li, Jingjia Huang, Shen Yan, Siyuan Zhou, Zhe Liu,
  Xiangtai Li, Shuangye Li, Wenqian Wang, et~al.
\newblock Visual spatial tuning.
\newblock In \emph{ECCV}, pages 192--211, 2026{\natexlab{b}}.

\bibitem[Yang et~al.(2026{\natexlab{c}})Yang, Li, Chen, Song, Wang, Xiao, Su,
  Qiaoben, Liu, and Deng]{yang2026mantis}
Yi Yang, Xueqi Li, Yiyang Chen, Jin Song, Yihan Wang, Zipeng Xiao, Jiadi Su,
  You Qiaoben, Pengfei Liu, and Zhijie Deng.
\newblock Mantis: A versatile vision-language-action model with disentangled
  visual foresight.
\newblock In \emph{CVPR}, pages 42505--42515, 2026{\natexlab{c}}.

\bibitem[Yang et~al.(2026{\natexlab{d}})Yang, Zeng, Lin, Chang, Qi, Xiao, Liu,
  Chen, Chen, Huo, et~al.]{yang2026abot}
Yandan Yang, Shuang Zeng, Tong Lin, Xinyuan Chang, Dekang Qi, Junjin Xiao,
  Haoyun Liu, Ronghan Chen, Yuzhi Chen, Dongjie Huo, et~al.
\newblock Abot-m0: Vla foundation model for robotic manipulation with action
  manifold learning.
\newblock \emph{arXiv preprint arXiv:2602.11236}, 2026{\natexlab{d}}.

\bibitem[Ye et~al.(2026{\natexlab{a}})Ye, Gao, Yang, Zheng, Wang, Chen, Chen,
  Chen, Liu, and Jia]{ye2026starvla}
Jinhui Ye, Ning Gao, Senqiao Yang, Jinliang Zheng, Zixuan Wang, Yuxin Chen,
  Pengguang Chen, Yilun Chen, Shu Liu, and Jiaya Jia.
\newblock Starvla-$\alpha$: Reducing complexity in vision-language-action
  systems.
\newblock In \emph{ECCV}, pages 351--369, 2026{\natexlab{a}}.

\bibitem[Ye et~al.(2026{\natexlab{b}})Ye, Ge, Zheng, Gao, Yu, Kurian, Indupuru,
  Tan, Zhu, Xiang, et~al.]{ye2026world}
Seonghyeon Ye, Yunhao Ge, Kaiyuan Zheng, Shenyuan Gao, Sihyun Yu, George
  Kurian, Suneel Indupuru, You~Liang Tan, Chuning Zhu, Jiannan Xiang, et~al.
\newblock World action models are zero-shot policies.
\newblock \emph{arXiv preprint arXiv:2602.15922}, 2026{\natexlab{b}}.

\bibitem[Yu et~al.(2024{\natexlab{a}})Yu, Sun, Zhang, Cui, Zhang, Cao, Wang,
  and Liu]{yu2024capsfusion}
Qiying Yu, Quan Sun, Xiaosong Zhang, Yufeng Cui, Fan Zhang, Yue Cao, Xinlong
  Wang, and Jingjing Liu.
\newblock Capsfusion: Rethinking image-text data at scale.
\newblock In \emph{CVPR}, pages 14022--14032, 2024{\natexlab{a}}.

\bibitem[Yu et~al.(2024{\natexlab{b}})Yu, Kwak, Jang, Jeong, Huang, Shin, and
  Xie]{yu2024representation}
Sihyun Yu, Sangkyung Kwak, Huiwon Jang, Jongheon Jeong, Jonathan Huang, Jinwoo
  Shin, and Saining Xie.
\newblock Representation alignment for generation: Training diffusion
  transformers is easier than you think.
\newblock \emph{arXiv preprint arXiv:2410.06940}, 2024{\natexlab{b}}.

\bibitem[Yuan et~al.(2026)Yuan, Dong, Liu, and Zhao]{yuan2026fast}
Tianyuan Yuan, Zibin Dong, Yicheng Liu, and Hang Zhao.
\newblock Fast-wam: Do world action models need test-time future imagination?
\newblock \emph{arXiv preprint arXiv:2603.16666}, 2026.

\bibitem[Yuan et~al.(2024)Yuan, Duan, Blukis, Pumacay, Krishna, Murali,
  Mousavian, and Fox]{yuan2024robopoint}
Wentao Yuan, Jiafei Duan, Valts Blukis, Wilbert Pumacay, Ranjay Krishna,
  Adithyavairavan Murali, Arsalan Mousavian, and Dieter Fox.
\newblock Robopoint: A vision-language model for spatial affordance prediction
  for robotics.
\newblock \emph{arXiv preprint arXiv:2406.10721}, 2024.

\bibitem[Yue et~al.(2024)Yue, Qu, Zhang, Fu, Huang, Sun, Su, and
  Chen]{yue2024mathinstruct}
Xiang Yue, Xingwei Qu, Ge Zhang, Yao Fu, Wenhao Huang, Huan Sun, Yu Su, and
  Wenhu Chen.
\newblock Mammoth: Building math generalist models through hybrid instruction
  tuning.
\newblock In \emph{ICLR}, pages 40320--40341, 2024.

\bibitem[Zhang et~al.(2026{\natexlab{a}})Zhang, Liu, Qi, Wang, Yu, Zhang, Dong,
  He, Wang, Zhang, et~al.]{zhang2026dreamvla}
Wenyao Zhang, Hongsi Liu, Zekun Qi, Yunnan Wang, Xinqiang Yu, Jiazhao Zhang,
  Runpei Dong, Jiawei He, He Wang, Zhizheng Zhang, et~al.
\newblock Dreamvla: a vision-language-action model dreamed with comprehensive
  world knowledge.
\newblock \emph{Advances in Neural Information Processing Systems},
  38:\penalty0 24195--24228, 2026{\natexlab{a}}.

\bibitem[Zhang et~al.(2026{\natexlab{b}})Zhang, Xu, Tao, Wang, She, and
  Boularias]{zhang2026learning}
Xinyu Zhang, Zhengtong Xu, Yutian Tao, Yeping Wang, Yu She, and Abdeslam
  Boularias.
\newblock Learning visual feature-based world models via residual latent
  action.
\newblock \emph{arXiv preprint arXiv:2605.07079}, 2026{\natexlab{b}}.

\bibitem[Zhao et~al.(2023)Zhao, Bai, Rao, Zhou, and Lu]{zhao2023unipc}
Wenliang Zhao, Lujia Bai, Yongming Rao, Jie Zhou, and Jiwen Lu.
\newblock Unipc: A unified predictor-corrector framework for fast sampling of
  diffusion models.
\newblock \emph{NeurIPS}, 36:\penalty0 49842--49869, 2023.

\bibitem[Zheng et~al.(2026)Zheng, Ma, Tong, and Xie]{zheng2026diffusion}
Boyang Zheng, Nanye Ma, Shengbang Tong, and Saining Xie.
\newblock Diffusion transformers with representation autoencoders.
\newblock In \emph{ICLR}, pages 35791--35820, 2026.

\bibitem[Zhou et~al.(2026{\natexlab{a}})Zhou, An, Chi, Han, Rong, Zhang, Wang,
  Wang, Huang, Sheng, et~al.]{zhou2026refspatial}
Enshen Zhou, Jingkun An, Cheng Chi, Yi Han, Shanyu Rong, Chi Zhang, Pengwei
  Wang, Zhongyuan Wang, Tiejun Huang, Lu Sheng, et~al.
\newblock Roborefer: Towards spatial referring with reasoning in
  vision-language models for robotics.
\newblock \emph{NeurIPS}, 38:\penalty0 28404--28481, 2026{\natexlab{a}}.

\bibitem[Zhou et~al.(2026{\natexlab{b}})Zhou, Chen, Chen, Wang, Jin, Zhu, Pan,
  Gu, Wang, Nan, et~al.]{zhou2026tau_0}
Pengfei Zhou, Shengcong Chen, Di Chen, Jiaxu Wang, Rongjun Jin, Bingwen Zhu,
  Yike Pan, Songen Gu, Kuanning Wang, Shufeng Nan, et~al.
\newblock $\tau\_0$-wm: A unified video-action world model for robotic
  manipulation.
\newblock \emph{arXiv preprint arXiv:2606.01027}, 2026{\natexlab{b}}.

\bibitem[Zhu et~al.(2025)Zhu, Yu, Feng, Burchfiel, Shah, and
  Gupta]{zhu2025unified}
Chuning Zhu, Raymond Yu, Siyuan Feng, Benjamin Burchfiel, Paarth Shah, and
  Abhishek Gupta.
\newblock Unified world models: Coupling video and action diffusion for
  pretraining on large robotic datasets.
\newblock \emph{arXiv preprint arXiv:2504.02792}, 2025.

\end{thebibliography}
}

\clearpage
\setcounter{page}{1}
\maketitlesupplementary

\setcounter{section}{5}
\section{Architecture Details}
\label{app:arch_details}

\subsection{Task Definitation}
\label{app:task_def}

\begin{figure}[ht]
\centering
\resizebox{0.9\columnwidth}{!}{\ttfamily\scriptsize
\begin{tabular}{@{}l@{}}
\{\\
\ \ "task": "Robot action prediction task. Observe the\\
\ \ \ \ scene and predict the actions; follow the meta\\
\ \ \ \ information.",\\
\ \ "instruction": "Pick the soft square bread, set it\\
\ \ \ \ in the brown breadbasket ...",\\
\ \ "input": \{\\
\ \ \ \ "image": \{\\
\ \ \ \ \ \ "framing": "Three cameras in order: the\\
\ \ \ \ \ \ \ \ first image is the head camera, the\\
\ \ \ \ \ \ \ \ second the left wrist camera, the\\
\ \ \ \ \ \ \ \ third the right wrist camera.",\\
\ \ \ \ \ \ "resize\_scale": [\\
\ \ \ \ \ \ \ \ \{"H": 1.067, "W": 1.0\},\\
\ \ \ \ \ \ \ \ \{"H": 1.067, "W": 1.0\},\\
\ \ \ \ \ \ \ \ \{"H": 1.067, "W": 1.0\}\\
\ \ \ \ \ \ ]\\
\ \ \ \ \},\\
\ \ \ \ "state": \{\\
\ \ \ \ \ \ "state\_channel\_definition": "12-dim\\
\ \ \ \ \ \ \ \ vector; 0-5: left arm 6 joint\\
\ \ \ \ \ \ \ \ angles (rad) ...",\\
\ \ \ \ \ \ "values": [-0.35, ...]\\
\ \ \ \ \}\\
\ \ \},\\
\ \ "generate": \{\\
\ \ \ \ "actions": \{\\
\ \ \ \ \ \ "duration": "2s",\\
\ \ \ \ \ \ "fps": 15.0,\\
\ \ \ \ \ \ "action\_channel\_definition": "14-dim\\
\ \ \ \ \ \ \ \ vector; 0-5: left arm 6 joint\\
\ \ \ \ \ \ \ \ position targets ...",\\
\ \ \ \ \ \ "idle\_frame\_indices": [3, 7, 8]\\
\ \ \ \ \}\\
\ \ \},\\
\ \ "supplementary information":\\
\ \ \ \ "<robotwin\_sp1><robotwin\_sp2>"\\
\}\\
\end{tabular}}
\caption{Abridged action-prediction prompt for RoboTwin. State and action values are illustrative; channel definitions are abbreviated.}
\label{fig:prompt_example}
\end{figure}

Our training framework supports both action-related and
general-purpose tasks. Let $x_0$ denote the current observation,
$X$ a full video clip, $\ell$ the input text prompt,
$\hat{\ell}$ the output text, $A$ the action chunk, and
$Z$ the future visual latents. The action-related tasks use the generation tower with different
conditioning inputs and generation targets:
    \begin{itemize}
        \item \textbf{AP} (action prediction):
          $p_\theta(A \mid x_0, \ell)$.
          Generate the action chunk from the current observation and the
          text prompt. This is the task used for robot control.
        \item \textbf{FD} (forward dynamics):
          $p_\theta(Z \mid x_0, \ell, A)$.
          Predict the future visual latents given the current observation,
          the text prompt, and the action chunk. The action chunk is
          FAST-encoded and included in the prompt as a condition.
        \item \textbf{ID} (inverse dynamics):
          $p_\theta(A \mid X, \ell)$.
          Infer the action chunk from the complete video clip and the
          text prompt.
        \item \textbf{JP} (joint prediction):
          $p_\theta(A, Z \mid x_0, \ell)$.
          Generate the action chunk and the future visual latents jointly
          as a single sequence in the generation tower, conditioned on
          the current observation and the text prompt.
    \end{itemize}

\begin{table}[t]
    \centering
    \caption{Task $\times$ field matrix of the unified prompt and training-time field dropout rates. A field is rendered (\checkmark) or omitted (--) per task; Drop is the probability of dropping each field during training (0: never dropped).}
    \resizebox{\columnwidth}{!}{%
        \begin{tabular}{lccccc}
        \toprule
        Field & AP & FD & ID & JD & Drop \\
        \midrule
        \texttt{task} & \checkmark & \checkmark & \checkmark & \checkmark & 0 \\
        \texttt{instruction} & \checkmark & \checkmark & \checkmark & \checkmark & 0.05 \\
        \texttt{input.image.framing} & \checkmark & \checkmark & -- & \checkmark & 0.1 \\
        \texttt{input.image.resize\_scale} & \checkmark & -- & -- & -- & 0.2 \\
        \texttt{input.video.\{framing,duration,FPS\}} & -- & -- & \checkmark & -- & 0.1 \\
        \texttt{input.state.state\_channel\_def.} & \checkmark & \checkmark & \checkmark & \checkmark & 0.05 \\
        \texttt{input.state.values} & \checkmark & \checkmark & \checkmark & \checkmark & 0 \\
        \texttt{input.actions.\{dur.,FPS,def.,values\}} & -- & \checkmark & -- & -- & 0.05 \\
        \texttt{generate.video.\{framing,duration,FPS\}} & -- & \checkmark & -- & \checkmark & 0.1 \\
        \texttt{generate.video.\{resolution,aspect\_ratio\}} & -- & \checkmark & -- & \checkmark & 0.1 \\
        \texttt{generate.actions.\{duration,FPS,def.\}} & \checkmark & -- & \checkmark & \checkmark & 0.05 \\
        \texttt{generate.actions.idle\_frame\_indices} & \checkmark & -- & -- & \checkmark & 0.1 \\
        \texttt{supplementary information} & \checkmark & \checkmark & \checkmark & \checkmark & 0.1 \\
        \bottomrule
        \end{tabular}}
    \label{tab:prompt_fields}
\end{table}

The general-purpose tasks are:
    \begin{itemize}
        \item \textbf{I2V} (image-to-video generation):
          $p_\theta(Z \mid x_0)$.
          Generate future visual latents conditioned on a single frame
          using the generation tower, without requiring action annotations.
        \item \textbf{Vision-language modeling}:
          $p_\theta(\hat{\ell} \mid x_0, \ell)$.
          Generate text conditioned on visual and textual inputs
          using the understanding tower.
        \item \textbf{Language modeling}:
          $p_\theta(\hat{\ell} \mid \ell)$.
          Generate a text continuation conditioned on an input text prefix
          using the understanding tower.
    \end{itemize}

The assignment of tasks to data follows the availability of action annotations. The four action-related tasks defined above 
(AP, FD, ID, JP) are constructed exclusively from action-annotated data, namely the robot manipulation data and the 
action-annotated subset of the egocentric human data. For action-free video, I2V is conditioned on the current frame alone; the VLM and LM tasks use the instructions of their sources.

\newcommand{\StreamSamplingAlgBody}{%
        \caption{Per-worker batch production with cost-aware
    lookahead scheduling}
    \label{alg:stream_sampling}
    \begin{algorithmic}[1]
    \setlength{\itemsep}{0pt}
    \setlength{\parsep}{0pt}
    \Require ratios $\{r_k\}$; source weights $\{a^{(k)}_i\}$;
    rank $\rho$, ranks $d$, workers per rank $w$, worker $v$;
    pool size $b$; residency budget $\kappa$
    \Statex \hspace{\algorithmicindent}
    window $m$, seed $\xi$, EWMA rate $\alpha$
    \State $p_k \gets r_k / \sum_j r_j$
           \Comment{normalize once} \label{ln:setup}
    \State $g \gets d\,w$;\quad $h \gets \rho\,w + v$
    \State $\mathrm{rng}_z \gets$ rank-free generator
           \Comment{$\xi'{+}v$} \label{ln:rngk}
    \State $I_j \gets \bot$, $t_j \gets -\infty$ for all $j$
           \label{ln:lazy}
    \State $z_s \sim \mathrm{rng}(\xi{+}s,\ p)$ for all $s$
           \Comment{same plan on all ranks}
    \Loop
        \State $s \gets \Call{Claim}{}$;\quad $k \gets z_s$
        \State \textbf{if} $I_k = \bot$ \textbf{then}
               $I_k \gets \Call{StreamGen}{k}$ \label{ln:wake}
        \State $\beta \gets \Call{Next}{I_k}$;\quad
               $t_k \gets \mathrm{now}()$ \label{ln:next}
        \State \Call{LruSweep}{k} \label{ln:sweep}
        \State $\widehat c_k \gets
               (1{-}\alpha)\,\widehat c_k + \alpha\,\delta$
               \Comment{EWMA; $\delta$ = prep time}
        \State buffer $\beta$ as slot $s$,
               deliver slot $u$ in order
    \EndLoop
    \Procedure{StreamGen}{$k$}
        \State $i \gets \bot$;\quad $\beta \gets [\,]$
        \Loop
            \If{$i = \bot$}
                \State $i \sim \mathrm{rng}_z(a^{(k)})$
                       \Comment{source draw} \label{ln:pool}
                \State $\mathit{passes} \gets b$;\quad
                       restore $e, \ell$ of $i$ \label{ln:cursor}
            \EndIf
            \State $x \gets \Pi_{i,e}[\,h + \ell\,g\,]$;\quad
                   $\ell \gets \ell + 1$ \label{ln:shard}
            \If{shard exhausted}
                \State $e \gets e + 1$;\quad $\ell \gets 0$
                       \Comment{next epoch} \label{ln:rollover}
            \EndIf
            \State prepare $x$
                   \Comment{pull-based} \label{ln:prepare}
            \State append $x$ to $\beta$;\quad
                   $\mathit{passes} \gets \mathit{passes} - 1$
            \If{$|\beta| = b$}
                \State \textbf{yield} $\beta$;\quad $\beta \gets [\,]$
                       \label{ln:emit}
            \EndIf
            \If{$\mathit{passes} = 0$}
                \State close $i$; clear caches; $i \gets \bot$
                       \label{ln:closepool}
            \EndIf
        \EndLoop
    \EndProcedure

    \Procedure{Claim}{}
        \State $\mathbf{A}_u \gets$ unclaimed slots in
               $\{\,u, \ldots, u+m-1\,\}$
               \Comment{$u$ = next slot to deliver}
        \State $s^\star \gets \arg\min_{s \in \mathbf{A}_u}
               \bigl[\, (s-u)\,\bar c\,/\,w
               - \widehat c_{z_s} \,\bigr]$
        \State \Return $s^\star$
    \EndProcedure

    \Procedure{LruSweep}{$k$}
        \State $\mathcal{R} \gets \{\, j : I_j \neq \bot \,\}$
               \label{ln:resident}
        \For{$j \in \mathcal{R} \setminus \{k\}$, ascending $t_j$}
            \Comment{LRU order}
            \State \textbf{if} $|\mathcal{R}| \le \kappa$
                   \textbf{then return}
            \State \textbf{if} $c_j > 0$
                   \textbf{then continue} \label{ln:guard}
            \State evict $j$: close $I_j$, drop caches
                   \label{ln:evict}
            \State $I_j \gets \bot$;\quad
                   $\mathcal{R} \gets \mathcal{R} \setminus \{j\}$
        \EndFor
    \EndProcedure
    \end{algorithmic}
}
\ifpdftexbuild
\ScaledAlgorithm{0.85}{%
        \caption{Per-worker batch production with cost-aware
    lookahead scheduling}
    \label{alg:stream_sampling}
    \begin{algorithmic}[1]
    \setlength{\itemsep}{0pt}
    \setlength{\parsep}{0pt}
    \Require ratios $\{r_k\}$; source weights $\{a^{(k)}_i\}$;
    rank $\rho$, ranks $d$, workers per rank $w$, worker $v$;
    pool size $b$; residency budget $\kappa$
    \Statex \hspace{\algorithmicindent}
    window $m$, seed $\xi$, EWMA rate $\alpha$
    \State $p_k \gets r_k / \sum_j r_j$
           \Comment{normalize once} \label{ln:setup}
    \State $g \gets d\,w$;\quad $h \gets \rho\,w + v$
    \State $\mathrm{rng}_z \gets$ rank-free generator
           \Comment{$\xi'{+}v$} \label{ln:rngk}
    \State $I_j \gets \bot$, $t_j \gets -\infty$ for all $j$
           \label{ln:lazy}
    \State $z_s \sim \mathrm{rng}(\xi{+}s,\ p)$ for all $s$
           \Comment{same plan on all ranks}
    \Loop
        \State $s \gets \Call{Claim}{}$;\quad $k \gets z_s$
        \State \textbf{if} $I_k = \bot$ \textbf{then}
               $I_k \gets \Call{StreamGen}{k}$ \label{ln:wake}
        \State $\beta \gets \Call{Next}{I_k}$;\quad
               $t_k \gets \mathrm{now}()$ \label{ln:next}
        \State \Call{LruSweep}{k} \label{ln:sweep}
        \State $\widehat c_k \gets
               (1{-}\alpha)\,\widehat c_k + \alpha\,\delta$
               \Comment{EWMA; $\delta$ = prep time}
        \State buffer $\beta$ as slot $s$,
               deliver slot $u$ in order
    \EndLoop
    \Procedure{StreamGen}{$k$}
        \State $i \gets \bot$;\quad $\beta \gets [\,]$
        \Loop
            \If{$i = \bot$}
                \State $i \sim \mathrm{rng}_z(a^{(k)})$
                       \Comment{source draw} \label{ln:pool}
                \State $\mathit{passes} \gets b$;\quad
                       restore $e, \ell$ of $i$ \label{ln:cursor}
            \EndIf
            \State $x \gets \Pi_{i,e}[\,h + \ell\,g\,]$;\quad
                   $\ell \gets \ell + 1$ \label{ln:shard}
            \If{shard exhausted}
                \State $e \gets e + 1$;\quad $\ell \gets 0$
                       \Comment{next epoch} \label{ln:rollover}
            \EndIf
            \State prepare $x$
                   \Comment{pull-based} \label{ln:prepare}
            \State append $x$ to $\beta$;\quad
                   $\mathit{passes} \gets \mathit{passes} - 1$
            \If{$|\beta| = b$}
                \State \textbf{yield} $\beta$;\quad $\beta \gets [\,]$
                       \label{ln:emit}
            \EndIf
            \If{$\mathit{passes} = 0$}
                \State close $i$; clear caches; $i \gets \bot$
                       \label{ln:closepool}
            \EndIf
        \EndLoop
    \EndProcedure

    \Procedure{Claim}{}
        \State $\mathbf{A}_u \gets$ unclaimed slots in
               $\{\,u, \ldots, u+m-1\,\}$
               \Comment{$u$ = next slot to deliver}
        \State $s^\star \gets \arg\min_{s \in \mathbf{A}_u}
               \bigl[\, (s-u)\,\bar c\,/\,w
               - \widehat c_{z_s} \,\bigr]$
        \State \Return $s^\star$
    \EndProcedure

    \Procedure{LruSweep}{$k$}
        \State $\mathcal{R} \gets \{\, j : I_j \neq \bot \,\}$
               \label{ln:resident}
        \For{$j \in \mathcal{R} \setminus \{k\}$, ascending $t_j$}
            \Comment{LRU order}
            \State \textbf{if} $|\mathcal{R}| \le \kappa$
                   \textbf{then return}
            \State \textbf{if} $c_j > 0$
                   \textbf{then continue} \label{ln:guard}
            \State evict $j$: close $I_j$, drop caches
                   \label{ln:evict}
            \State $I_j \gets \bot$;\quad
                   $\mathcal{R} \gets \mathcal{R} \setminus \{j\}$
        \EndFor
    \EndProcedure
    \end{algorithmic}
}
\else
\begin{center}
\includegraphics[width=0.85\textwidth]{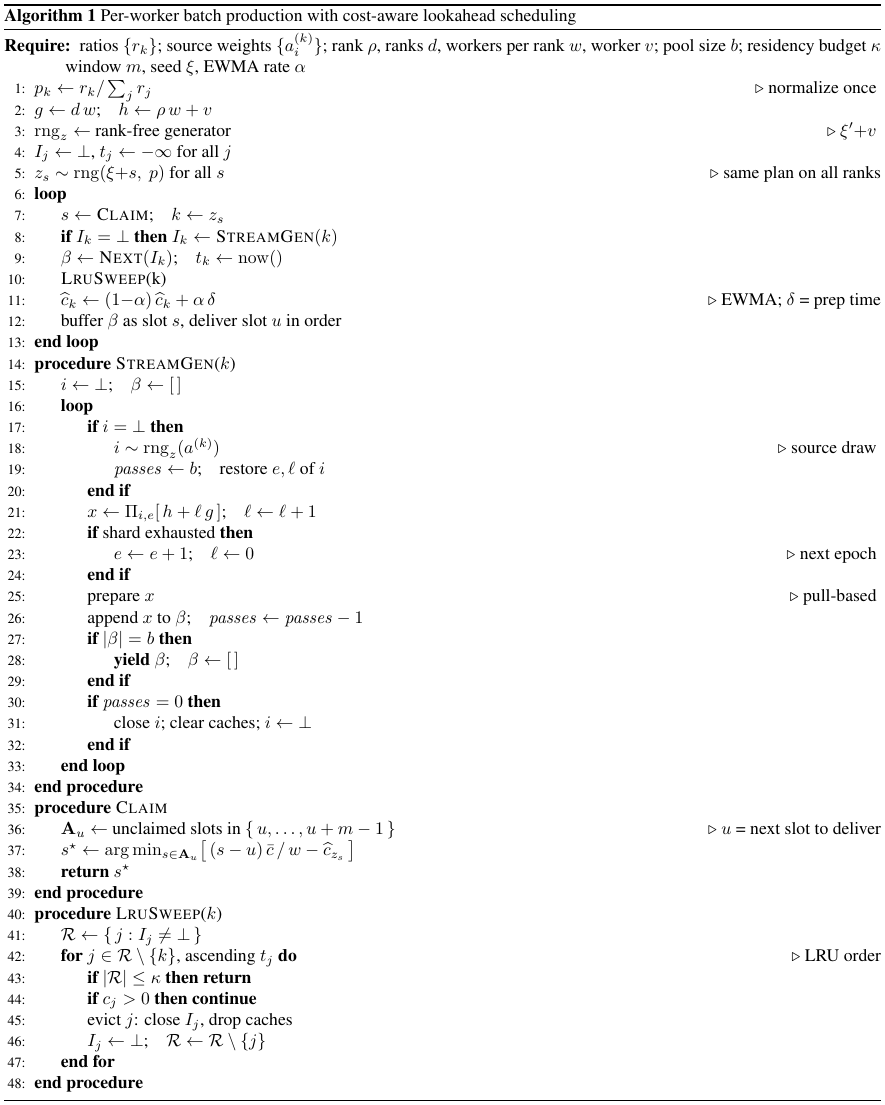}
\end{center}
\fi

\subsection{Structured Text Prompts}
\label{app:text_prompts}

This section specifies the structured text prompts of the main paper (an abridged concrete example is shown in ~\cref{fig:prompt_example}). The prompt is
the single interface through which the understanding tower $U$ receives task type, the language instruction, embodiment-specific proprioceptive and
action semantics, timing, and the declaration of generation targets. Three
goals shape the design: (i) all datasets share one conditioning format; (ii)
embodiment-specific facts are stated explicitly in the prompt;
(iii) the conditioning is robust to missing and noisy metadata: field dropout during training (Sec.~\ref{sec:prompt_noise}) and learnable supplementary tokens absorbing residual dataset differences.

\paragraph{Template and per-task routing.}\label{sec:prompt_routing}
The prompt is a JSON document with five top-level fields: \texttt{task},
\texttt{instruction}, \texttt{input}, \texttt{generate}, and
\texttt{supplementary information}, rendered in the user turn.
The \texttt{task} field states the task as a natural-language
description sampled from a per-task variant pool:
one of 20 hand-written
variants is drawn uniformly per training sample, restating the same
task contract in different words. The other fields follow from what
the sample provides and what the task produces: \texttt{input}
describes the given conditions (observation, instruction, state, and
for forward dynamics the FAST-encoded action, and
\texttt{generate} declares the output format, with the per-task field
selection listed in ~\cref{tab:prompt_fields}. One renderer thus
serves every action-related task with no task-specific formatting.

\paragraph{Idle-frame conditioning.}
For AP and JP, \texttt{generate.actions.idle frame indices}
specifies the idle steps within the action chunk.
During training, these indices are extracted from demonstration
trajectories, allowing the model to distinguish demonstration
pauses from task-required motion rather than treating them as
unexplained variability in action targets.
At deployment, we specify an empty list to request execution
without additional idle steps; no future trajectory is required.

\paragraph{Embodiment conditioning.}\label{sec:prompt_catalog}
Embodiment differences are stated explicitly rather than left for
the model to infer. Every dimension of the action and state vectors
is described by a channel definition: its index, quantity,
unit, and representation (e.g.\ position delta in meters, joint
angles in radians, or binary versus continuous gripper). A
framing description states the camera layout of the
observation. Channel definitions state what each dimension means, but not
everything can be written in text. Some datasets' action dimensions
cannot be fully verified: their definitions, representations, or
units are missing or inconsistent. And the framing text describes
only the camera layout, not the calibration, so the 3D-to-pixel
geometry is left implicit. To absorb this unverifiable residue,
the prompt carries two learnable special tokens per embodiment,
\texttt{<domain\_sp1>} and \texttt{<domain\_sp2>}, concatenated
verbatim as the \texttt{supplementary information} field. They are
registered in the vocabulary as single special tokens (never split by
the byte-pair encoder), with capacity for 128 embodiments; their
embedding rows are initialized from $\mathcal{N}(0, 0.02^2)$ and
trained jointly with the rest of the model, a per-embodiment soft
prompt tuning that lets the model learn what the text cannot state.

\paragraph{Field dropout.}\label{sec:prompt_noise}
During training, prompt fields are randomly dropped per sample, with
per-field rates listed in ~\cref{tab:prompt_fields}; the
\texttt{task} field never drops. Dropout prevents
over-reliance on any single field.

\section{Engineering Optimization}

\subsection{Recipe-Weighted Multi-Stream Sampling}
\label{app:weighted_stream_sampling}

Joint training integrates heterogeneous data streams spanning video
generation, action-policy learning, image-conditioned generation, and
vision-language tasks. These streams differ in their input formats,
supervision targets, and data preparation costs. A training recipe
specifies the relative contributions of individual streams and their
constituent datasets. We implement this recipe through a two-level
weighted sampling hierarchy over streams and dataset sources, coupled
with deterministic sample sharding. Both stochastic levels use
rank-independent seeds, allowing corresponding workers across
data-parallel ranks to follow identical sampling plans without
inter-rank communication. \ifpdftexbuild\Cref{alg:stream_sampling}\else Algorithm~1\fi\space summarizes the
per-worker sampling and batch production procedure.

\paragraph{Stream weights.}
Let $\mathbf{S}_k$ denote the set of dataset sources associated with
stream $k$, where each source corresponds to an episode root.
The sampling weight of source $i$ is defined
in~\cref{eq:source_weight}:
    \begin{equation}
        a_i = f(n_i)\,\lambda_i,
        \label{eq:source_weight}
    \end{equation}
where $n_i$ is the total episode-frame count obtained from dataset
metadata, independent of the sampling stride, and $\lambda_i$ is
the recipe multiplier for the dataset containing source $i$.
We use either $f(n)=n$ or $f(n)=\sqrt{n}$.
Linear scaling preserves proportionality to dataset volume, whereas
square-root scaling reduces the dominance of larger sources and
increases the relative contribution of smaller ones.

The unnormalized stream weight $r_k$ and its sampling probability
$p_k$ are defined in~\cref{eq:stream_ratio}:
\begin{equation}
    r_k = \tau_k \sum_{i \in \mathbf{S}_k} a_i,
    \qquad
    p_k = \frac{r_k}{\sum_j r_j},
    \label{eq:stream_ratio}
\end{equation}
where $\tau_k$ is a task-level scaling factor that also incorporates
modality-family-specific multipliers for non-robot data.
These probabilities are computed once when the loader is initialized
and remain fixed throughout training. The source weights determine
both the aggregate stream weights and the relative probabilities
of selecting sources within each stream. Consequently, a dataset
multiplier controls both the within-stream source mixture and
the overall sampling probability of the corresponding stream.

\paragraph{Stream selection.}
Stream selection is performed at batch granularity and fixed
offline. Each logical batch slot $s$ is assigned a stream
according to~\cref{eq:stream_draw}:
\begin{equation}
    z_s \sim \mathrm{Categorical}(p_1, p_2, \ldots),
    \text{seeded by } \xi + s,
    \label{eq:stream_draw}
\end{equation}
where $\xi$ is a base seed that excludes the rank index.
Identical seeds, stream ordering, and probabilities yield the same
slot-to-stream plan on every data-parallel rank, without
communication: the $t$-th delivered batch carries the same stream
on every rank by construction, while worker assignments and
production order may differ. A stream iterator is initialized only
when a claimed slot first requires that stream, and a claimed
batch is produced without preemption. The source-pool and
deterministic sharding mechanisms below operate within the claimed
stream as usual; the scheduler of \cref{app:cost_aware_prefetching}
reorders \emph{when} slots are produced, never \emph{which} stream
each slot carries.

The prescribed probabilities specify expected sampling frequencies
rather than finite-window quotas. Empirical stream frequencies
therefore converge to $p_k$ over repeated draws, while retaining
stochastic variation over shorter intervals. Aligning stream
selection across ranks ensures that corresponding training steps
use the same task modality, while deterministic sharding
distributes the underlying samples across consumers.

\paragraph{Source selection.}
Within a selected stream, source selection is performed at pool
granularity, with each pool containing $b$ samples from a single
source. At initialization and after each pool is exhausted, the
next source is sampled according to~\cref{eq:source_draw}:
\begin{equation}
    i \sim \mathrm{Categorical}\!\left(\mathbf{q}^{(k)}\right),
    \qquad
    q_i^{(k)}
    = \frac{a_i}{\sum_{i' \in \mathbf{S}_k} a_{i'}}.
    \label{eq:source_draw}
\end{equation}

Source selection uses a separate pseudo-random generator initialized
with seed $\xi' + v$, again independent of rank. Each source retains
its epoch counter and sample cursor, so selecting a previously
visited source resumes its traversal rather than restarting it.

Because every pool contributes the same number of samples, the
expected sample fraction assigned to source $i$ within stream $k$
is $q_i^{(k)}$. We set the pool size equal to the batch size, so
each batch contains samples from a single dataset source. This
source-homogeneous construction allows decoding, frame-geometry
processing, and collation to follow a consistent path within each
batch. Source-specific runtime caches are released at pool
boundaries, while sampling progress is retained.

\paragraph{Sample sharding.}
Sample selection within a source is deterministic rather than a
third stochastic sampling stage. Let $N_i$ denote the number of
usable sample indices in source $i$, distinct from the episode-frame
count $n_i$ used for weighting. The permutation for source epoch $e$
is defined in~\cref{eq:perm}:
\begin{equation}
    \Pi_{i,e}
    = \mathrm{randperm}(N_i,\ \xi'' + e),
    \label{eq:perm}
\end{equation}
where $\xi''$ is a base seed shared by all consumers.

With $d$ data-parallel ranks and $w$ workers per rank, there are
$g=dw$ consumers. The worker with rank index $\rho$ and local worker
index $v$ has global consumer index $h=\rho w+v$ and traverses the
permutation according to~\cref{eq:shard}, where $\ell=0,1,\dots$ indexes the samples assigned to the consumer:
\begin{equation}
    x_\ell = \Pi_{i,e}\bigl[h+\ell g\bigr],
    \qquad
    g=dw.
    \label{eq:shard}
\end{equation}

Once its strided subsequence is exhausted, the consumer increments
the source epoch counter and continues with the corresponding
permutation. Samples are decoded and transformed on demand during
batch construction rather than prepared independently of a batch
request.

For a given source epoch, strided traversal assigns disjoint
permutation positions to different consumers. When $N_i<g$, the
permutation is repeated to avoid empty shards; sample duplication
is therefore permitted in this small-source case. The resulting
hierarchy combines batch-level stream sampling, pool-level source
sampling, and deterministic within-source traversal:
    \begin{equation*}
        \underbrace{
            p_k = \frac{r_k}{\sum_j r_j}
        }_{\text{stream selection}}
        \,\to\,
        \underbrace{
            q_i^{(k)}
            = \frac{a_i}{\sum_{i' \in \mathbf{S}_k} a_{i'}}
        }_{\text{source selection}}
        \,\to\,
        \underbrace{
            x_\ell = \Pi_{i,e}[h+\ell g]
        }_{\text{sample traversal}}.
    \end{equation*}
    
Random-generator states, pool schedules, epoch counters, and sample
cursors are included in checkpoints to preserve the sampling
sequence on resumption under the same data-loading configuration.

\begin{table*}[t]
    \centering
    \caption{Robot manipulation data sources and source statistics.}
    \resizebox{0.7\textwidth}{!}{%
        \begin{tabular}{cccc}
        \toprule
        Source & Robot platform & Entries & Duration (h) \\
        \midrule
        \multicolumn{4}{l}{\textbf{Real}} \\
        ABC-130K~\cite{allshire2026abc130k} & YAM & 129,225 & 3,541.4 \\
        RoboCOIN~\cite{wu2025robocoin} & Cobot Magic, R1 Lite, MMK2, RealMan, etc. & 183,766 & 1,310.0 \\
        MolmoAct2~\cite{fang2026molmoact2} & Franka, YAM, SO100/101, etc. & 154,243 & 1,272.3 \\
        AgiBot World~\cite{world2025agibot} & AGIBOT G1 & 342,121 & 1,017.2 \\
        Open X-Embodiment~\cite{collaboration2023open} & Google Robot, xArm, WidowX, Franka & 591,242 & 683.1 \\
        Galaxea Open-World~\cite{jiang2026galaxy} & R1 Lite, R1 Pro & 20,888 & 508.4 \\
        RoboChallenge~\cite{yakefu2025robochallenge} & ALOHA, ARX5, DOS-W1, UR5 & 32,698 & 420.9 \\
        AgiBot World 2026~\cite{agibotworld2026} & AGIBOT G2 & 15,635 & 335.5 \\
        RoboMIND~\cite{hou2025robomind} & AgileX, Franka, TienKung, UR & 72,073 & 218.4 \\
        Fourier ActionNet~\cite{team2025actionnet} & GR-1 & 31,123 & 151.8 \\
        BridgeData~\cite{walke2023bridgedata} & WidowX & 50,415 & 100.1 \\
        \midrule[0.3pt]
        \multicolumn{4}{l}{\textbf{Simulation}} \\
        BEHAVIOR-1K~\cite{li2023behavior} & R1 Pro & 20,000 & 1,952.9 \\
        RoboCasa365~\cite{nasiriany2026robocasa365} & Franka + Omron & 57,453 & 613.0 \\
        CALVIN~\cite{mees2022calvin} & Franka & 18,957 & 31.6 \\
        RoboTwin 2.0~\cite{chen2025robotwin} & ALOHA & 2,500 & 5.1 \\
        LIBERO~\cite{liu2023libero} & Franka & 1,693 & 3.8 \\
        \midrule[0.3pt]
        \textbf{Subtotal} & --- & \textbf{1,724,032} & \textbf{12,165.5} \\
        \bottomrule
        \end{tabular}}
    \label{tab:data_robot}
\end{table*}

\subsection{LRU Stream Residency Control}
\label{app:lru_residency}

Each active stream maintains worker-local state, including index
buffers, decoders, source-specific caches, and potentially partially
assembled batches. For training recipes comprising many streams
and thousands of sources, retaining this state for every stream
can substantially increase worker memory consumption. Since weighted
sampling accesses streams nonuniformly, much of this state may remain
unused between successive selections. We therefore apply a
least-recently-used (LRU) residency policy that releases inactive
stream state while preserving sampling progress.

\paragraph{Residency policy.}
Stream iterators are initialized lazily. After producing a batch
from stream $k$, the worker compares the resident set
$\mathbf{R}=\{j:I_j\neq\bot\}$ with a residency budget $\kappa$.
If the budget is exceeded, the next eviction candidate is selected
according to~\cref{eq:lru_evict}:
\begin{equation}
    j^\star
    = \arg\min_{\substack{
        j\in\mathbf{R}\setminus\{k\}\\
        c_j=0
    }} t_j,
    \label{eq:lru_evict}
\end{equation}
where $t_j$ is the most recent access time of stream $j$, and $c_j$
counts samples that have been read but not yet emitted in a
completed batch. The current stream is excluded, and eviction
continues until the budget is satisfied or no eligible candidate
remains.

The condition $c_j=0$ prevents eviction from discarding partially
assembled batches. Eviction closes the stream iterator and releases
its caches, but retains the random-generator states, pool
schedule, epoch counter, and sample cursor in the persistent dataset
state. A subsequently selected stream can therefore resume from
its previous position.

The residency budget is a soft constraint: if all remaining
candidates contain uncommitted samples, the resident set may
temporarily exceed $\kappa$. In the fixed-size, source-homogeneous
batching configuration described above, eviction occurs at completed
batch boundaries, where $c_j=0$. Residency decisions are local to
each worker and require no cross-rank synchronization. The parameter
$\kappa$ controls the trade-off between retained memory and stream
reinitialization overhead, particularly for streams with infrequent
access.

\subsection{CPU-Cost-Aware Lookahead Prefetching}
\label{app:cost_aware_prefetching}

Data preparation costs vary substantially across training streams.
Video tasks require multi-frame decoding and augmentation, whereas
other tasks may process only a small number of images. Although
multiple workers provide preparation parallelism, ordered batch
delivery can still incur head-of-line blocking: a costly batch may
delay consumption even when later batches are ready. The
consumption plan of \cref{app:weighted_stream_sampling} fixes
\emph{which} stream each slot carries; the scheduler introduced
here decides only \emph{when} each slot is produced, prioritizing
costly batches within a bounded lookahead window while preserving
the planned stream sequence and its alignment across data-parallel
ranks. \ifpdftexbuild\Cref{alg:stream_sampling}\else Algorithm~1\fi\space summarizes the resulting
per-worker procedure.

\paragraph{Consumption plan.}
Planning, batch production, and ordered delivery are summarized by
the plan-mode branch of \ifpdftexbuild\cref{alg:stream_sampling}\else algorithm~1\fi: the per-slot
assignment $z_s$ and the \textsc{Claim} procedure replace the
per-batch stream draw, while \textsc{StreamGen}, pooling, and
sharding are reused unchanged. Each logical batch slot $s$ is
assigned a stream $z_s$ using the probabilities
in~\cref{eq:stream_ratio} and seed $\xi+s$. Identical seeds,
stream ordering, and probabilities yield the same slot-to-stream
assignment on every rank, while allowing worker assignments and
production order to differ.

In this mode, the slot-level plan replaces worker-local stream
selection. The source-pool and deterministic sharding mechanisms
remain as described in~\cref{app:weighted_stream_sampling}.
Once a worker claims a slot, it produces the corresponding batch
without preemption. The preserved invariant is the stream assigned
to each delivery slot; the scheduler does not require identical
worker execution order across ranks.

\paragraph{Preparation-cost estimation.}
Workers on each rank share per-stream estimates of batch
preparation time. After observing a preparation duration $\delta$
for stream $k$, the estimate is updated
according to~\cref{eq:ewma}:
\begin{equation}
    \widehat c_k \leftarrow
    (1-\alpha)\widehat c_k+\alpha\delta,
    \qquad
    \alpha=0.3.
    \label{eq:ewma}
\end{equation}
The first observation initializes the estimate directly. Let
$\bar c$ denote the mean estimate over observed streams; this value
is also used for streams that have not yet been observed. Before
any cost observations are available, slots are processed in their
original order.

\paragraph{Lookahead scheduling.}
Let $u$ denote the next slot to be delivered, $w$ the number of
workers per rank, and $\mathbf{A}_u$ the set of unclaimed slots in
the lookahead window $\{\,u,\ldots,u+m-1\,\}$. We use $m=16$. An
available worker selects and claims a slot atomically according
to~\cref{eq:least_slack}:
\begin{equation}
    s^\star
    = \arg\min_{s\in\mathbf{A}_u}
    \left[
        \frac{(s-u)\bar c}{w}
        - \widehat c_{z_s}
    \right].
    \label{eq:least_slack}
\end{equation}
The first term approximates the preparation-time allowance implied
by a slot's distance from the delivery cursor, while the second
accounts for its estimated preparation cost. Minimizing their
difference prioritizes slots that are either close to consumption
or expensive to prepare. This is a CPU-side scheduling heuristic,
not an estimate of GPU execution deadlines.

Completed batches are buffered by slot identifier and delivered
strictly in consumption-plan order. The window advances only when
the next required batch is consumed. Consequently, at most $m-1$
later batches can wait behind an unfinished delivery slot. The
scheduler thus permits bounded production reordering without
altering the planned stream sequence presented to the trainer.

\section{Data Recipe}
\label{app:data_recipe}

\begin{table*}[t]
    \centering
    \caption{Human data sources and source statistics.}
    \resizebox{0.7\textwidth}{!}{%
        \begin{tabular}{cccc}
        \toprule
        Source & Capture setup & Entries & Duration (h) \\
        \midrule
        SkillForge & Head-mounted camera, bimanual action annotations & 1,663,406 & 2,105.4 \\
        Ego4D & Egocentric camera & 9,645 & 3,670.0 \\
        Ego-Exo4D & Aria, external cameras & 5,035 & 1,286.3 \\
        EPIC-KITCHENS-100 & Head-mounted camera, kitchen activities & 222 & 34.5 \\
        \midrule[0.3pt]
        \textbf{Subtotal} & --- & --- & \textbf{7,096.2} \\
        \bottomrule
        \end{tabular}}
    \label{tab:data_human}
\end{table*}

Genius-Holo is jointly pretrained on robot manipulation trajectories, human
videos, general videos, and vision-language and text data. Robot trajectories
and action-annotated human videos provide supervision for action generation
and dynamics modeling. Human videos without action annotations and general
videos provide visual prediction supervision, while image-text and text-only
instructions provide continued supervision for understanding. 
T-RAE is trained independently for video reconstruction using robot
manipulation, egocentric human activity, and general action videos.

\subsection{Robot Manipulation Data}
\label{app:data_robot}

The robot manipulation data cover single-arm, bimanual, and mobile
manipulation platforms, combining teleoperated demonstrations in real-world
environments with simulated trajectories. The real-world data span diverse
objects, scenes, camera configurations, and robot embodiments, while the
simulation data expand task combinations and environmental variation.
\cref{tab:data_robot} summarizes the platforms and source statistics.

\textbf{MolmoAct2~\cite{fang2026molmoact2}} aggregates manipulation demonstrations from multiple robot
platforms, including Franka single-arm data from DROID, YAM bimanual data,
and data from low-cost arms such as SO100/101. DROID records manipulation in
residential and workplace environments through distributed teleoperation,
YAM data cover bimanual coordination and everyday object interactions, and
SO100/101 data include community-collected demonstrations across scenes and
tasks. These subsets include visual observations, robot states, actions, and
language annotations. We use the quality-filtered, language-annotated version
of MolmoAct2.

\textbf{ABC-130K~\cite{allshire2026abc130k}} contains real-world teleoperated demonstrations collected
with bimanual YAM workstations, covering object organization, fine contact
interactions, and multi-stage manipulation. The data include multi-view
visual observations and action records for tasks requiring bimanual
coordination. We use the v3 training release.

\textbf{RoboChallenge~\cite{yakefu2025robochallenge}} provides tabletop manipulation tasks and corresponding
real-world demonstrations across multiple platforms. Demonstrations under
comparable task settings capture differences in robot kinematics, control
interfaces, and visual appearance. We use its Table30 v2 subset, with data
from ALOHA, ARX5, DOS-W1, and UR5.

\textbf{Galaxea Open-World~\cite{jiang2026galaxy}} records robot manipulation in real homes and
workplaces, with language descriptions for multi-stage tasks and
fine-grained subtasks. The data pair manipulation with synchronized scene
observations, covering tabletop manipulation and broader scene variation. We
use the R1 Lite and R1 Pro subsets.

\textbf{AgiBot World~\cite{world2025agibot}} contains real-world bimanual demonstrations collected
with the AGIBOT G1 platform, covering everyday object interactions and
multi-stage tasks. Trajectories include multi-view visual observations, robot
states, actions, and language descriptions across objects, scene layouts, and
task combinations. We use 1,017.2 hours of demonstrations.

\textbf{AgiBot World 2026~\cite{agibotworld2026}} contains real-world robot manipulation collected
with the AGIBOT G2 platform, including data associated with imitation
learning, interaction, and physical reasoning. Visual observations, robot
states, and actions are organized by task, with manipulation records for
different end-effector configurations. We use 335.5 hours of demonstrations.

\textbf{RoboCOIN~\cite{wu2025robocoin}} integrates bimanual demonstrations from multiple robot
platforms, covering different arms, grippers, camera configurations, and
action spaces. The data include collaborative manipulation tasks across robot
embodiments and action interfaces. We use the subsets from Cobot Magic,
R1 Lite, MMK2, RealMan, and other platforms.

\textbf{RoboMIND~\cite{hou2025robomind}} contains multi-robot manipulation data collected through a
unified teleoperation system and standardized acquisition protocol, with
multi-view visual observations, robot states, and language task descriptions.
Its single-arm and bimanual subsets cover object interactions across hardware
platforms. We use data from AgileX, Franka, TienKung, and UR platforms. We use the RoboMIND V2.

\textbf{Fourier ActionNet~\cite{team2025actionnet}} records humanoid manipulation with dexterous hands
and bimanual arms through teleoperation, capturing interactions with tabletop
objects. Unlike parallel-gripper demonstrations, these data include grasping
and coordinated manipulation with multi-fingered hands. We use the GR-1
subset.

\textbf{Open X-Embodiment~\cite{collaboration2023open}} aggregates manipulation trajectories from multiple
institutions and robot embodiments, organizing visual observations, states,
actions, and task information in a unified format. We use four subsets:
Fractal (RT-1) collected with the Google Robot, Language Table with xArm,
Bridge with WidowX, and FMB with Franka. They cover
language-conditioned tabletop manipulation, object pushing, grasping,
reorientation, and assembly.

\textbf{BridgeData~\cite{walke2023bridgedata}} contains WidowX manipulation demonstrations across
environments and tasks, covering diverse objects, scene layouts, and
manipulation skills. Trajectories include visual observations, states,
actions, and language descriptions. We use the BridgeData V2.

\textbf{CALVIN~\cite{mees2022calvin}} provides robot play trajectories and language annotations in
multiple simulated environments. The data contain long-horizon,
language-conditioned manipulation sequences with consecutive instructions and
varied environment layouts. We use the ABC-D split.

\textbf{BEHAVIOR-1K~\cite{li2023behavior}} defines everyday activity tasks in physically simulated
environments, covering long-horizon execution, complex object state changes,
and contact interactions. The tasks span household activities beyond short
tabletop pick-and-place operations. We use the 2026 challenge demonstrations
collected with the R1 Pro platform.

\textbf{RoboCasa365~\cite{nasiriany2026robocasa365}} expands the tasks, scenes, and object assets of the
RoboCasa kitchen simulation environments, covering object manipulation, scene
semantics, and multi-stage execution. Demonstrations use a
Franka arm and an Omron mobile base across kitchen layouts and manipulation
combinations.

\textbf{LIBERO~\cite{liu2023libero}} organizes single-arm manipulation by spatial relationships,
objects, goals, and long-horizon tasks, providing language-conditioned
multi-task demonstrations. Its four task suites vary different aspects of
tasks and environments.

\textbf{RoboTwin 2.0~\cite{chen2025robotwin}} provides bimanual manipulation demonstrations under
clean and randomized conditions, covering environmental, object, and language
variation. The data include grasping, placement, and compositional
manipulation requiring bimanual coordination.

\subsection{Human Data}
\label{app:data_ego}

The human data consist of egocentric videos of everyday activities and
hand-object interactions, recorded with head-mounted or wearable cameras.
The data include our internally collected SkillForge dataset, which pairs
videos with bimanual action annotations, and public datasets covering
household, workplace, and skilled activities. \Cref{tab:data_human}
summarizes the capture setups and source statistics.

\textbf{SkillForge} is our internally collected human manipulation dataset,
recorded with head-mounted cameras and paired with bimanual action
representations in world coordinates. Synchronized videos and motion
trajectories capture hand movements, object interactions, and continuous
manipulation in everyday activities. We use v1.0, totaling 2,105.4 hours, and
plan to release the dataset publicly.

\textbf{EPIC-KITCHENS-100~\cite{damen2022epic}} records activities in 45 kitchens with
head-mounted cameras, capturing hand-object interactions during cooking,
food preparation, and utensil use. It provides semantic labels and temporal
intervals for fine-grained actions. We use 222 videos, totaling 34.5 hours.

\textbf{Ego4D~\cite{grauman2022ego4d}} records everyday activities around the world using wearable
cameras, covering domestic, workplace, outdoor, and leisure settings. Its
long videos capture naturally occurring hand-object interactions and activity
transitions, with language and activity annotations. We use selected
egocentric videos.

\textbf{Ego-Exo4D~\cite{grauman2024ego}} synchronously records egocentric and third-person videos
of skilled activities, including sports, music, dance, and repair. The data
include language descriptions and multimodal recordings of skill execution
and continuous activities. We use the egocentric videos recorded with
Aria cameras in the v2 release.

\subsection{General Video Data}
\label{app:data_video}

\begin{table}[ht]
    \centering
    \caption{General video data sources and source statistics.}
    \resizebox{0.75\columnwidth}{!}{%
        \begin{tabular}{ccc}
        \toprule
        Source & Entries & Duration (h) \\
        \midrule
        Kinetics-600~\cite{carreira2018short} & 411,303 & 1,142.5 \\
        UCF101~\cite{soomro2012ucf101} & 9,537 & 26.9 \\
        ActivityNet Captions~\cite{krishna2017activity} & 19,994 & 849.0 \\
        \midrule[0.3pt]
        \textbf{Subtotal} & \textbf{440,834} & \textbf{2,018.4} \\
        \bottomrule
        \end{tabular}}
    \label{tab:data_video}
\end{table}

The general video data consist of web videos of human activities, covering
sports, everyday behaviors, and interactions between people and objects.
Compared with robot and egocentric recordings, these videos span a wider
range of scenes, viewpoints, and camera motion. \Cref{tab:data_video}
summarizes the source statistics.

\textbf{Kinetics-600~\cite{carreira2018short}} collects 600 human activity categories from web
videos, covering sports, everyday behaviors, and human-object interactions.
Each clip lasts around 10 seconds and is annotated with a single activity
class. The clips span varied backgrounds, recording conditions, and subject
motion, covering diverse actions in real-world scenes. We use the training
split.

\textbf{UCF101~\cite{soomro2012ucf101}} contains 101 categories of human actions in real-world
scenes, including sports, body movements, object manipulation, and other
everyday behaviors. Its videos vary in camera motion, background, and action
speed. The full release contains 13,320 videos totaling 26.9 hours. We use
the split-1 training partition.

\textbf{ActivityNet Captions~\cite{krishna2017activity}} provides event-level temporal intervals and
natural language descriptions for ActivityNet YouTube videos. The long videos
record diverse human activities, scene changes, and interactions between
people and objects, with annotations describing the content and temporal
extent of each event.

\subsection{Vision-Language and Text Data}
\label{app:data_vlm}
\begin{table}[ht]
    \centering
    \caption{Vision-language and text data sources and sample counts.
    Entries correspond to valid instruction samples.}
    \resizebox{0.65\columnwidth}{!}{%
        \begin{tabular}{cc}
        \toprule
        Source & Entries \\
        \midrule
        ShareGPT4V-COCO~\cite{chen2024sharegpt4v} & 50,017 \\
        VQAv2~\cite{jia2025vqa2} & 443,757 \\
        COCO captions~\cite{chen2015microsoftcoco} & 591,748 \\
        Cambrian-10M~\cite{tong2024cambrian} & 5,236,874 \\
        CapsFusion~\cite{yu2024capsfusion} & 3,257,745 \\
        Molmo2-ER VST-P~\cite{fang2026molmoact2} & 563,019 \\
        Molmo2-ER SenseNova-SI-8M~\cite{fang2026molmoact2} & 787,149 \\
        Molmo2-ER RoboPoint~\cite{fang2026molmoact2} & 1,335,217 \\
        Molmo2-ER CLEVR~\cite{fang2026molmoact2} & 849,980 \\
        RefSpatial-2D~\cite{zhou2026refspatial} & 460,650 \\
        RefSpatial-3D~\cite{zhou2026refspatial} & 83,363 \\
        RefSpatial-3D-Visual~\cite{zhou2026refspatial} & 539,976 \\
        RefSpatial-3D-Multiview~\cite{zhou2026refspatial} & 77,650 \\
        PixMo-Cap~\cite{deitke2025molmo_pixmo} & 354,840 \\
        PixMo-Cap-QA~\cite{deitke2025molmo_pixmo} & 206,497 \\
        PixMo-AskModelAnything~\cite{deitke2025molmo_pixmo} & 130,019 \\
        PixMo-Points~\cite{deitke2025molmo_pixmo} & 610,653 \\
        PixMo-Count~\cite{deitke2025molmo_pixmo} & 32,088 \\
        PixMo-Point-Explanations~\cite{deitke2025molmo_pixmo} & 61,671 \\
        PixMo-Docs~\cite{deitke2025molmo_pixmo} & 251,163 \\
        GSM8K~\cite{cobbe2021training_gsm8k} & 7,472 \\
        MathInstruct-CoT~\cite{yue2024mathinstruct} & 152,417 \\
        MathInstruct-PoT~\cite{yue2024mathinstruct} & 73,549 \\
        ECQA~\cite{aggarwal2021ecqa} & 8,688 \\
        T\"ulu 3~\cite{lambert2024tulu} & 832,619 \\
        Recap-DataComp-1B~\cite{li2024if} & 940,890,257 \\
        OBELICS~\cite{laurenccon2023obelics} & 134,648,855 \\
        FineWeb~\cite{penedo2024fineweb} & 518,458,467 \\
        \midrule[0.3pt]
        \textbf{Total} & \textbf{1,610,996,400} \\
        \bottomrule
        \end{tabular}}
    \label{tab:data_vlm}
\end{table}
The vision-language and text data combine image-text and text-only
instruction samples. The image-text sources cover image captioning, visual
question answering, spatial understanding, pointing, and document
understanding, while the text-only sources cover mathematical reasoning,
commonsense question answering, and general instruction following.
\Cref{tab:data_vlm} summarizes the sources and sample counts, where the
prefix Molmo2-ER denotes the version released with Molmo2-ER.

\textbf{ShareGPT4V~\cite{chen2024sharegpt4v}} provides detailed image descriptions generated by
GPT4-Vision, covering object attributes, spatial relationships, and world
knowledge. These descriptions convey richer scene semantics than short
captions. We use the subset built on COCO images.

\textbf{VQAv2~\cite{jia2025vqa2}} contains real images with human-authored questions and answers
about object identity, counts, attributes, and scene relationships. Its
complementary-image design pairs similar questions with different answers
across images, reducing bias from relying solely on language priors.

\textbf{COCO captions~\cite{chen2015microsoftcoco}} provides human-authored descriptions of objects,
activities, and relationships in real-world images. Each image has multiple
descriptions that express the same visual content in different wording. We
use samples associated with COCO 2017.

\textbf{Cambrian-10M~\cite{tong2024cambrian}} aggregates vision-language instruction sources covering
general question answering, knowledge, text, charts, and vision-centric
tasks. The data span varied scenes and question types.

\textbf{CapsFusion~\cite{yu2024capsfusion}} uses a language model to fuse original web captions with
synthetic image descriptions, combining real-world knowledge from the former
with visual details from the latter to produce more complete image
descriptions. We use selected image-text samples.

\textbf{VST-P~\cite{yang2026vstp}} provides spatially grounded questions and answers about
position, distance, orientation, and geometric relationships between objects
in single and multiple views. Its questions and answers correspond to
specific spatial information. We use the version released with Molmo2-ER~\cite{fang2026molmoact2}.

\textbf{SenseNova-SI-8M~\cite{cai2026sensenova}} aggregates spatial understanding and reasoning tasks
covering object relationships, geometric judgments, and scene understanding.
The data use varied visual question formats to describe spatial relationships
across scenes. We use the version released with Molmo2-ER~\cite{fang2026molmoact2}.

\textbf{RoboPoint~\cite{yuan2024robopoint}} annotates the locations of objects or actionable regions
specified by language instructions, linking textual references to visual
coordinates. The data include object localization and free-space position
prediction, covering visual pointing and spatial affordances in robot
manipulation. We use the version released with Molmo2-ER~\cite{fang2026molmoact2}.

\textbf{CLEVR~\cite{johnson2017clevr}} generates structured visual questions from procedurally
constructed three-dimensional scenes, covering attributes, relationships,
counting, and comparison. Controlled scene and question generation produces
samples with varied reasoning steps and combinations of relationships. We use
the version released with Molmo2-ER~\cite{fang2026molmoact2}.

\textbf{RefSpatial~\cite{zhou2026refspatial}} constructs spatial referring data from two-dimensional
images and three-dimensional videos, linking language descriptions to object
positions and scene relationships. We use RefSpatial-2D, RefSpatial-3D,
RefSpatial-3D-Visual, and RefSpatial-3D-Multiview, covering two- and
three-dimensional spatial information.

\textbf{PixMo~\cite{deitke2025molmo_pixmo}} provides image captioning, question answering, pointing,
counting, and document understanding data. Cap and Cap-QA contain detailed
image descriptions and corresponding questions and answers, while
AskModelAnything contains open-ended image queries. Points, Count, and
Point-Explanations link locations, quantities, and textual explanations to
visual instances. Docs uses code to generate charts, documents, tables, and
related questions. We use these seven subsets.

\textbf{GSM8K~\cite{cobbe2021training_gsm8k}} contains human-authored mathematical word problems and natural
language solutions. The problems typically require multi-step arithmetic, and
the solutions explain the conditions, calculations, and conclusions step by
step. We use its consolidated version.

\textbf{MathInstruct~\cite{yue2024mathinstruct}} aggregates mathematical problems with natural language
and programmatic solutions. Chain-of-thought (CoT) data describe reasoning in
text, while program-of-thought (PoT) data express computational steps as
programs. We use both types.

\textbf{ECQA~\cite{aggarwal2021ecqa}} provides human-authored explanations for commonsense question
answering, including evidence supporting the correct answer and ruling out
alternatives. Its samples pair answers with explanatory text covering
everyday knowledge and commonsense relationships.

\textbf{T\"ulu 3~\cite{lambert2024tulu}} provides a supervised fine-tuning mixture combining
general conversation, mathematics, code, instruction following, and
safety-related tasks, covering varied question formats and response
requirements.

\textbf{Recap-DataComp-1B~\cite{li2024if}} pairs web images with original captions and
model-generated detailed descriptions. The recaptioned descriptions
capture objects, attributes, and scene relationships, providing richer
visual details than short web captions.
 
\textbf{OBELICS~\cite{laurenccon2023obelics}} contains web documents with interleaved images and text
paragraphs, preserving their order within each document. Its sequences
combine multiple images with surrounding textual context, supporting
multimodal understanding beyond individual image-caption pairs.
 
\textbf{FineWeb~\cite{penedo2024fineweb}} contains English web documents collected from Common Crawl
and processed through text extraction, quality filtering, and deduplication.
The data cover diverse topics and writing styles, providing general
knowledge and natural language context for language modeling.

\subsection{Real-Robot Task Specifications}
\label{app:real_robot_tasks}

We evaluate four real-world manipulation tasks: Stack \& Nest Cups,
Unscrew \& Pour, Ball Relay, and Fold Clothes. Initial object positions
vary within the safe operating region rather than following a single
fixed arrangement. Success requires both the prescribed manipulation
sequence and the final task outcome; reaching the final configuration
while bypassing a required interaction does not count as success.

\paragraph{Stack \& Nest Cups.}
Each episode uses three mutually nestable cups drawn from the available
colored cups, initially placed separately within reach of the robot.
The robot first builds a two-level pyramid with two cups at the bottom
and one on top. It must release the cups, leaving the pyramid standing
unsupported, before beginning the nesting stage.
During nesting, one arm presses downward while the other lifts another
cup upward to nest the first pair; the third cup is then incorporated
into the same stack. This stage requires actual bimanual coordination,
but not strictly simultaneous motion.
Success requires an unsupported intermediate pyramid, the prescribed
press-and-lift coordination, and a final stack containing all three
nested cups. No particular final location or nesting depth is required.
Skipping the pyramid, failing to release it, omitting the coordinated
nesting interaction, or leaving a separate cup constitutes failure.

\paragraph{Unscrew \& Pour.}
A capped bottle and an initially empty handled cup are placed at varying
positions within the safe operating region. The bottle contains enough
water to fill at least half of the cup. The cap may be pre-loosened,
but it must still require at least one full turn ($360^\circ$) of
effective unscrewing by the robot before removal.
One arm holds the bottle or stabilizes it against the table while the
other unscrews and removes the cap. After setting the cap down, the
cap-removing arm grasps the cup by its handle and lifts it. The two arms
then coordinate pouring while separately holding the bottle and cup.
Success requires filling the cup to at least half its capacity without
spilling water at any point, followed by placing both the bottle and
cup on the table. Replacing the cap is not required.
Ineffective twisting, insufficient cap rotation, failure to remove the
cap, grasping the cup outside its handle, pouring into a cup resting on
the table, insufficient filling, or any spill constitutes failure.

\paragraph{Ball Relay.}
Episodes use balls of different colors with moderately randomized,
graspable initial positions. The target basket remains within a safe
throwing region, at a robot-base-to-basket distance of at least
60\,cm and no more than 80\,cm. This distance is measured from the
robot base rather than from the release point.
One arm picks up the ball and physically transfers it to the other arm.
The receiving arm must hold the ball independently before throwing it
toward the basket. Both relay directions are included: left-to-right
and right-to-left.
Success requires a genuine handover, a throw by the receiving arm,
and the ball ultimately remaining inside the basket. Contact with the
rim or a bounce into the basket is allowed if the ball stays inside;
bouncing out is a failure. Reaching toward the basket and directly
placing the ball inside does not count as a throw.
Each episode permits exactly one throw. A missed throw terminates the
episode as a failure; any further attempt requires a reset and a new
episode.

\paragraph{Fold Clothes.}
Garments of different colors are placed with moderate variation in
initial position and orientation. The folding sequence and target
configuration follow the existing accepted demonstrations, maintaining
a consistent task definition across previously collected and newly
collected data.
Success requires completing every step of the prescribed folding
sequence and leaving the garment in the target folded configuration
after release. Merely lifting or repositioning the garment, leaving
the folding sequence incomplete, or requiring human intervention to
produce the final configuration constitutes failure.

\subsection{Genius-Holo Pretraining Data Recipe}
\label{app:data_pretraining}

Pretraining uses the robot manipulation, human, general video, and
vision-language and text data listed in
\cref{tab:data_robot,tab:data_human,tab:data_video,tab:data_vlm}. The recipe
specifies how often each task is sampled, how the sources are weighted, and
how training segments are constructed.

\subsubsection{Task Mixture}

\begin{table}[ht]
    \centering
    \caption{Sampling proportions of the Genius-Holo pretraining tasks.}
    \resizebox{0.65\columnwidth}{!}{%
        \begin{tabular}{cc}
        \toprule
        Task & Proportion \\
        \midrule
        Action prediction (AP) & 24.2\% \\
        Forward dynamics (FD) & 24.2\% \\
        Inverse dynamics (ID) & 24.2\% \\
        Joint prediction (JP) & 12.1\% \\
        Image-to-video (I2V) & 5.3\% \\
        Understanding (VLM/LM tasks) & 10.0\% \\
        \bottomrule
        \end{tabular}}
    \label{tab:pretraining_tasks}
\end{table}

Pretraining comprises six task categories: action prediction (AP), forward dynamics
(FD), inverse dynamics (ID), joint prediction (JP), image-to-video (I2V), and
understanding (VLM/LM tasks). The first four tasks are constructed from
action-annotated data, with AP, FD, and ID sampled equally often and JP half
as often. Human videos without action annotations and general videos are used
for I2V, while image-text and text-only samples are used for understanding.
~\cref{tab:pretraining_tasks} reports the proportion of each task among all
pretraining samples.

\subsubsection{Segment Construction}

Action prediction uses action segments of up to 16 steps. Consecutive segments are anchored 8 steps apart along each trajectory. Forward dynamics,
inverse dynamics, and joint prediction use segments of up to 32 action steps
and the corresponding video frames, with segment lengths determined by the
source frame rate. All I2V samples contain 32 video frames, and the
subsequent frames are predicted from the first one. In forward dynamics, the
given actions are supplied as FAST tokens. Continuous action outputs are
supervised with flow matching, while cross-entropy supervision for discrete
action outputs is introduced during post-training on target robot data.

\subsection{T-RAE Reconstruction Data Recipe}
\label{app:data_trae}

Both T-RAE training stages use the same video sources, combining robot
manipulation, egocentric human activities, and general action videos to cover
embodied interactions and broader visual variation.

Robot videos are drawn from AgiBot World 2026~\cite{agibotworld2026}, MolmoAct2~\cite{fang2026molmoact2},
Open X-Embodiment~\cite{collaboration2023open}, ABC-130K~\cite{allshire2026abc130k}, Galaxea Open-World~\cite{jiang2026galaxy}, BridgeData~\cite{walke2023bridgedata}, RoboCasa365~\cite{nasiriany2026robocasa365}. Egocentric human videos are drawn from Ego4D~\cite{grauman2022ego4d}, Ego-Exo4D~\cite{grauman2024ego}, and EPIC-KITCHENS-100~\cite{damen2022epic}. General action videos are drawn from
Kinetics-600~\cite{carreira2018short} and UCF101~\cite{soomro2012ucf101} training set.

For each training sample, a starting point is randomly selected within an available video interval, and 16 frames are sampled at a regular temporal interval to form a reconstruction clip.

\section{Experimental Details}
\label{app:ex_d}

\subsection{Robot Evaluation Metrics}
\label{app:robot_eval_metrics}

We evaluate closed-loop task execution with the success rate and
inverse-dynamics action inference with the mean absolute error.

\paragraph{Success Rate (SR).} For a benchmark with $N_{\mathrm{ep}}$
evaluation episodes, let $s_i\in\{0,1\}$ indicate whether episode $i$
satisfies the benchmark's task-specific success criterion. The success rate,
reported as a percentage, is defined in~\cref{eq:ex_success_rate}:
\begin{equation}
    \mathrm{SR}=\frac{100}{N_{\mathrm{ep}}}
    \sum_{i=1}^{N_{\mathrm{ep}}}s_i.
    \label{eq:ex_success_rate}
\end{equation}

\paragraph{Inverse Dynamics Mean Absolute Error (MAE).} We evaluate inverse
dynamics with the MAE between predicted and reference actions. For sample $i$, let $K_i$ denote the number of aligned action
steps and $d_i$ the number of valid action dimensions.
The matrices $\hat{\mathbf A}_i$ and $\mathbf A_i$ contain only
these valid entries. We first average the absolute errors within
each sample and then average equally across the
$N_{\mathrm{act}}$ evaluation samples:
\begin{equation}
    \mathrm{MAE}=\frac{1}{N_{\mathrm{act}}}
    \sum_{i=1}^{N_{\mathrm{act}}}
    \frac{\|\hat{\mathbf{A}}_i-\mathbf{A}_i\|_1}{K_i d_i},
    \label{eq:ex_inverse_mae}
\end{equation}
Here, $\|\cdot\|_1$ denotes the sum of absolute errors over all
action entries. Lower MAE indicates more accurate action
inference.
\subsection{Video Generation and Reconstruction Metrics}
\label{app:generation_eval_metrics}

Video generation and T-RAE reconstruction are evaluated in terms of spatial
fidelity, video feature distributions, and temporal errors. PSNR, SSIM,
LPIPS, and Fr\'echet video distance share the definitions below, while their
preprocessing and aggregation are specified for each evaluation setting.
Let $\mathbf{Y}_i$ and $\hat{\mathbf{Y}}_i$ denote the reference and output
clips of sample $i$, $M_i$ the number of compared frames, and
$N_{\mathrm{vid}}$ the number of evaluated videos. For generation, the
output is the predicted video; for reconstruction, it is the decoded input
video. Temporal reconstruction error difference (TRED) and frame-difference
error (FDE) are reported only for the reconstruction comparison.

\paragraph{Peak Signal-to-Noise Ratio (PSNR).} PSNR measures pixel-level
fidelity. For paired RGB arrays $u$ and $v$, let
$e(u,v)=\|u-v\|_2^2/|u|$ denote the pixel MSE, where $|u|$ is the number of
elements, and let $R$ denote the peak pixel value. PSNR is defined
in~\cref{eq:ex_psnr}:
\begin{equation}
    \mathrm{PSNR}(u,v)=10\log_{10}\frac{R^2}{e(u,v)}.
    \label{eq:ex_psnr}
\end{equation}

Higher PSNR indicates higher pixel-level fidelity.

\paragraph{Structural Similarity Index Measure (SSIM).} SSIM compares local
luminance, contrast, and structure. For paired image regions $u$ and $v$, it
is defined in~\cref{eq:ex_ssim}:
\begin{equation}
    \mathrm{SSIM}(u,v)=
    \frac{(2\mu_u\mu_v+C_1)(2\sigma_{uv}+C_2)}
    {(\mu_u^2+\mu_v^2+C_1)(\sigma_u^2+\sigma_v^2+C_2)}.
    \label{eq:ex_ssim}
\end{equation}

Here, $\mu_u$ and $\mu_v$ are the local means, $\sigma_u^2$ and $\sigma_v^2$
the local variances, $\sigma_{uv}$ the covariance, and $C_1$ and $C_2$
stabilizing constants. In both settings, SSIM is computed on each RGB frame,
averaged within each video, and then averaged across videos. For
reconstruction, we use the TorchMetrics implementation with an $11\times11$
Gaussian window, $\sigma=1.5$, reflect padding, a data range of 1,
$k_1=0.01$, and $k_2=0.03$. Higher SSIM indicates higher structural
similarity.

\paragraph{Learned Perceptual Image Patch Similarity (LPIPS).} LPIPS measures
perceptual differences using normalized VGG features and learned
channel-wise calibration weights. Denoting the frame-level distance by
$D_{\mathrm{VGG}}$, we aggregate it as shown in~\cref{eq:ex_lpips}:
\begin{equation}
    \mathrm{LPIPS}=\frac{1}{N_{\mathrm{vid}}}
    \sum_{i=1}^{N_{\mathrm{vid}}}\frac{1}{M_i}
    \sum_{t=1}^{M_i}
    D_{\mathrm{VGG}}(\hat{\mathbf{y}}_{i,t},\mathbf{y}_{i,t}).
    \label{eq:ex_lpips}
\end{equation}

RGB inputs are mapped to $[-1,1]$ before feature extraction. We use the
VGG-based LPIPS implementation with the version 0.1 calibration weights.
Lower LPIPS indicates higher perceptual similarity.
\begin{table*}[ht]
    \centering
    \caption{Genius-Holo pretraining and post-training configurations.}
    \resizebox{0.55\textwidth}{!}{%
        \begin{tabular}{cccc}
        \toprule
        Setting & Pretraining & LIBERO & RoboTwin 2.0 \\
        \midrule
        Training epochs & 2 & 10 & 10 \\
        Number of GPUs & 320 & 16 & 64 \\
        Batch size per GPU & 4 & 8 & 4 \\
        Optimizer & FusedAdam & FusedAdam & FusedAdam \\
        Base learning rate & $2\times10^{-5}$ & $2\times10^{-5}$ & $2\times10^{-5}$ \\
        Visual encoder learning rate & $2\times10^{-6}$ & $2\times10^{-6}$ & $2\times10^{-6}$ \\
        Action module learning rate & $1\times10^{-4}$ & $1\times10^{-4}$ & $1\times10^{-4}$ \\
        Adam $(\beta_1,\beta_2)$ & $(0.9,0.99)$ & $(0.9,0.99)$ & $(0.9,0.99)$ \\
        Adam $\epsilon$ & $10^{-8}$ & $10^{-8}$ & $10^{-8}$ \\
        Weight decay & 0.05 & 0.05 & 0.05 \\
        Gradient clipping & 1.0 & 1.0 & 1.0 \\
        Warmup steps & 2,000 & 2,000 & 2,000 \\
        Learning rate schedule & Linear & Linear & Linear \\
        Decay steps & 500,000 & 100,000 & 1,000,000 \\
        Final learning rate ratio & 0.1 & 0.1 & 0.1 \\
        Training precision & bfloat16 & bfloat16 & bfloat16 \\
        EMA & Enabled & Enabled & Enabled \\
        FD / ID / JP video frames & $\le 32$ & 32 & 32 \\
        AP action horizon & $\le 16$ & 8 & 32 \\
        FAST action supervision & Disabled & Enabled & Enabled \\
        \bottomrule
        \end{tabular}}
    \label{tab:ex_wam_training}
\end{table*}

\begin{table}[t]
    \centering
    \caption{Genius-Holo real-robot training configurations.}
    \resizebox{0.75\columnwidth}{!}{%
        \begin{tabular}{cc}
        \toprule
        Setting & Configuration \\
        \midrule
        Number of tasks & 4 \\
        Training data per task (hours) & 25 \\
        Post-training procedure & DAgger \\
        Optimizer & FusedAdam \\
        Base learning rate & $2\times10^{-5}$ \\
        Visual encoder learning rate & $2\times10^{-6}$ \\
        Action module learning rate & $10^{-4}$ \\
        Adam $(\beta_1,\beta_2)$ & $(0.9,0.99)$ \\
        Adam $\epsilon$ & $10^{-8}$ \\
        Weight decay & 0.05 \\
        Gradient clipping & 1.0 \\
        Warmup steps & 2,000 \\
        Learning rate schedule & Linear \\
        Final learning rate ratio & 0.1 \\
        Training precision & bfloat16 \\
        EMA & Enabled \\
        \bottomrule
        \end{tabular}}
    \label{tab:ex_real_robot_config}
\end{table}

\paragraph{Fr\'echet Video Distance (FVD).}
FVD compares the feature distributions of reference and output videos.
Let $(\boldsymbol{\mu},\boldsymbol{\Sigma})$ and
$(\hat{\boldsymbol{\mu}},\hat{\boldsymbol{\Sigma}})$ denote the empirical
means and sample covariances of the two feature sets. The distance is
defined in~\cref{eq:ex_frechet}:
\begin{equation}
    \begin{aligned}
        \mathrm{FVD}={}&
        \|\boldsymbol{\mu}-\hat{\boldsymbol{\mu}}\|_2^2\\
        &+\operatorname{Tr}\!\left(
        \boldsymbol{\Sigma}+\hat{\boldsymbol{\Sigma}}
        -2\big(\boldsymbol{\Sigma}^{1/2}
        \hat{\boldsymbol{\Sigma}}
        \boldsymbol{\Sigma}^{1/2}\big)^{1/2}\right).
    \end{aligned}
    \label{eq:ex_frechet}
\end{equation}

For generated videos, we report gFVD using S3D to extract
1024-dimensional features from the first 17 future frames. Frames
are resized to $224\times224$, and shorter sequences are padded by
repeating the last frame. For direct reconstructions, we report rFVD
using a frozen I3D extractor that returns 400-dimensional, temporally
averaged pre-softmax logits. RGB values $x\in[0,1]$ are converted to
\texttt{uint8} by truncating $255x$; the extractor then maps the values
to $[-1,1]$ and bilinearly resizes the frames to $224\times224$.

Following V-RAE~\cite{guo2026v}, we report temporal Fr\'echet video
distance (tFVD) to assess latent-space interpolation. We encode 24
frames sampled at stride 3 into six latent chunks
$(\mathbf{z}_0,\ldots,\mathbf{z}_5)$ and interpolate the four interior
chunks using their original neighbors:
\begin{equation}
    \widetilde{\mathbf{Z}}
    = \left(\frac{\mathbf{z}_{t-1}+\mathbf{z}_{t+1}}{2}\right)_{t=1}^{4}.
\end{equation}
The decoder $\mathcal{D}$ decodes these four chunks from temporal
position zero to produce a 16-frame clip. Let $\phi$ denote the same
I3D feature extractor and preprocessing used for rFVD. We compute
\begin{equation}
    \mathrm{tFVD}
    = \mathrm{FVD}\!\left(
        \{\phi(\mathbf{X}_{4:20})\},
        \{\phi(\mathcal{D}(\widetilde{\mathbf{Z}}))\}
      \right),
\end{equation}
where $\mathbf{X}_{4:20}$ denotes the central 16 sampled frames
(zero-based, end-exclusive), and the braces collect features across
the evaluation set.

Each distance is computed once over the evaluation set for the
corresponding metric and dataset, rather than averaged over subsets.
Models within each comparison share the same reference features.
Lower values indicate closer feature distributions. Absolute gFVD
values are not directly comparable with rFVD or tFVD because their
feature extractors and preprocessing differ. Pilot tFVD values should
not be compared directly with full-set tFVD values.

\paragraph{Temporal Reconstruction Error Difference (TRED).} Following
V-RAE, TRED measures the temporal variation of the reconstruction error. For
reference and reconstructed RGB frames
$\mathbf{x}_{i,t},\hat{\mathbf{x}}_{i,t}\in[0,1]^{3\times H\times W}$, we
define the channel-averaged absolute error map
in~\cref{eq:ex_tred_error_map}:
\begin{equation}
    e_{i,t}(h,w)=\frac{1}{3}\sum_{c=1}^{3}
    |x_{i,t,c,h,w}-\hat{x}_{i,t,c,h,w}|.
    \label{eq:ex_tred_error_map}
\end{equation}

For a clip with $T$ frames, TRED is defined in~\cref{eq:ex_tred}:
\begin{equation}
    \mathrm{TRED}_i=\frac{1}{(T-1)HW}
    \sum_{t=0}^{T-2}\|e_{i,t+1}-e_{i,t}\|_1.
    \label{eq:ex_tred}
\end{equation}

Here, the norm sums over spatial positions. Lower TRED indicates a more
temporally stable reconstruction error, but does not by itself imply
accurate reconstruction. The reported metric is computed over all pixels and
all 15 adjacent-frame transitions of each 16-frame clip, including the
transitions across four-frame chunk boundaries. For qualitative visualization, we average
$|e_{i,t+1}-e_{i,t}|$ over transitions to obtain a spatial
TRED map, or over the full frame or a selected region of
interest to obtain a per-transition curve. These visualizations are illustrative; the
reconstruction table reports the full-frame metric.

\paragraph{Frame-Difference Error (FDE).} FDE measures the discrepancy
between the frame-to-frame RGB changes of the reconstruction and those of
the reference. Let
$\Delta\mathbf{x}_{i,t}=\mathbf{x}_{i,t+1}-\mathbf{x}_{i,t}$ and
$\Delta\hat{\mathbf{x}}_{i,t}=\hat{\mathbf{x}}_{i,t+1}-\hat{\mathbf{x}}_{i,t}$.
FDE is defined in~\cref{eq:ex_fde}:
\begin{equation}
    \mathrm{FDE}_i=\frac{1}{3(T-1)HW}
    \sum_{t=0}^{T-2}
    \|\Delta\hat{\mathbf{x}}_{i,t}-\Delta\mathbf{x}_{i,t}\|_1.
    \label{eq:ex_fde}
\end{equation}

Here, the norm sums over RGB channels and spatial positions. FDE is not
normalized by motion magnitude and is not an optical-flow error. Lower FDE
indicates closer agreement with the frame-to-frame changes of the reference.

\subsection{Genius-Holo Training Configurations}
\label{app:training_config}

\subsubsection{Pretraining}

Genius-Holo is pretrained for two epochs on the data described
in~\cref{app:data_recipe}. Both the understanding tower $\mathit{U}$ and the
generation tower $\mathit{G}$ are initialized from Qwen3-VL-2B, whereas the
action and visual input projections and the output heads are randomly
initialized. T-RAE remains frozen throughout WAM training. We use FusedAdam
in AdamW mode with module-specific learning rates: the VLM visual encoder
uses $0.1\times$ the base learning rate, and the action modules, comprising
the action input and output projections and the action-modality embeddings,
use $5\times$. Each learning rate is warmed up over 2,000 steps from 10\% of
its peak value and then decays linearly toward 10\% of the peak. Training
uses bfloat16 precision, FSDP, and an exponential moving average (EMA) of
the model weights. \cref{tab:ex_wam_training} summarizes the training
configurations.

Pretraining uses 320 PRO5000 GPUs with a batch size of 4 per GPU,
corresponding to a global batch size of 1,280. Token embeddings, the language
output head, the action projections, and positional embeddings are exempt
from weight decay. FD, ID, and JP video sequences contain at most 32 frames,
while AP uses an action horizon of at most 16 steps. VLM images are resized with their aspect ratio preserved and then rounded to multiples of 32. For the video/T-RAE stream, samples are resized aspect-preservingly to fit within the closest of five 256-tier buckets and reflection-padded to the exact bucket size. The continuous action and video losses
both have weight 10, and the image loss has weight 1. Discrete FAST action
outputs are not supervised during pretraining.

\subsubsection{Post-Training}

For the main benchmark results, we post-train on LIBERO for 10 epochs
using 16 GPUs and on RoboTwin 2.0 for 10 epochs using 64 GPUs.
The global batch sizes are 128 for LIBERO and 256 for RoboTwin 2.0,
corresponding to 8 and 4 samples per GPU, respectively. RoboTwin 2.0 post-training uses both clean
and randomized demonstrations. On both benchmarks, FD, ID, and JP video sequences contain 32 frames.
The AP action horizon is 8 steps for LIBERO and 32 steps for RoboTwin 2.0. The remaining settings are
listed in~\cref{tab:ex_wam_training}.

Post-training initializes the model from pretrained weights, 
and restarts the optimizer and the learning-rate schedule.
Post-training additionally supervises discrete FAST action
outputs with cross-entropy, alongside the continuous action
and video objectives. FAST outputs supervise the understanding 
tower but are masked from generation attention, whereas FAST 
inputs condition forward dynamics.

\subsubsection{Ablation Training and Evaluation}
\label{app:ablation_protocol}

All ablation models are trained directly on LIBERO, without the Genius-Holo
pretraining stage. For each LIBERO task, we hold out 10\% of the complete
demonstration trajectories to evaluate gFVD and inverse-dynamics MAE; these
trajectories are excluded from training. SR is evaluated separately in AP
mode under the standard LIBERO closed-loop protocol, rather than on the
held-out demonstrations. The task ablations compare AP, FD, ID, JP, and
multi-task training, and the remaining groups compare conditioning
strategies and visual representations. These directly trained variants
differ from the post-trained model used for the main LIBERO results.

\subsubsection{Real-Robot Training}

We train on four real-world manipulation tasks: Stack \& Nest Cups,
Unscrew \& Pour, Ball Relay, and Fold Clothes. The initial conditions,
required manipulation sequences, and success criteria for these tasks
are detailed in ~\cref{app:real_robot_tasks}. We collect 25 hours of robot data for each
task. Genius-Holo and $\pi_{0.5}$~\cite{intelligence2025pi_} are trained on the same 
task-specific data with the same one-round DAgger post-training procedure. During policy 
rollouts, human operators take over to correct execution errors. Only the human-controlled 
correction segments are aggregated with the original demonstrations for continued 
supervised training. \cref{tab:ex_real_robot_config} summarizes the real-robot training 
configurations.

\subsection{T-RAE Training Configurations}
\label{app:trae_training_config}

The T-RAE tokenizer used by Genius-Holo is trained in two stages on
16-frame RGB clips. The SigLIP2 So400m/16 NaFlex encoder remains frozen,
while STA Pool and the TCA Decoder are optimized in both stages. Stage 1
limits the decoder context to one latent chunk, corresponding to four video
frames. Stage 2 extends the context to at most four latent chunks and
initializes STA Pool and the TCA Decoder from the Stage 1 EMA weights, with
a restarted optimizer. Both stages enable the adversarial objective during
their final two epochs. This training recipe is distinct from that of the
standalone reconstruction comparison described
in~\cref{app:aux_recon_training}.

STA Pool and the TCA Decoder share one generator optimizer and learning
rate. The reconstruction objective combines L1, VGG-based LPIPS, and VGG
Gram losses with weights 1, 1, and 100, respectively. When adversarial
training is enabled, the non-saturating generator loss has weight 0.3.
Gaussian noise is added to the latents during training; its scale is sampled
independently from $\mathcal{U}(0,0.8)$ for each sample and latent time step
and is shared across spatial positions and channels. The noise is disabled
during evaluation.

The discriminator consists of a frozen VideoMAE-B backbone and trainable
prediction heads. It is optimized with AdamW using a learning rate of
$2\times10^{-5}$, $\beta_1=0.9$, $\beta_2=0.95$, $\epsilon=10^{-8}$, and a
weight decay of $10^{-4}$, without learning-rate warmup, and is updated once
every two generator steps. Its objective combines a label-smoothed binary
cross-entropy loss with weight 0.3 and LeCam regularization~\cite{tseng2021regularizing} with weight
0.001. When adversarial training starts in Stage 2, the discriminator is
initialized from the Stage 1 discriminator weights with a new optimizer.

\subsubsection{Aspect-Ratio Bucketing and Crop Balancing}

Both stages use the five resolution buckets listed
in~\cref{tab:ex_trae_buckets}. Inputs are resized with their aspect ratios
preserved and then randomly cropped to the assigned canvas; horizontal
flipping is applied with probability 0.5. Buckets are assigned according to
the actual canvas dimensions, and the bucket names denote nominal source
aspect ratios rather than exact output aspect ratios.

\begin{table}[ht]
    \centering
    \caption{T-RAE resolution buckets and target sampling proportions.
    Canvas sizes are reported as width $\times$ height, and bucket names
    denote nominal source aspect ratios.}
    \resizebox{0.9\columnwidth}{!}{%
        \begin{tabular}{ccc}
        \toprule
        Nominal bucket & Canvas size ($W\times H$) & Target proportion \\
        \midrule
        $9{:}16$ & $192\times320$ & 30\% \\
        $4{:}3$ & $320\times256$ & 25\% \\
        $1{:}1$ & $256\times256$ & 20\% \\
        $16{:}9$ & $320\times192$ & 24\% \\
        $3{:}4$ & $256\times320$ & 1\% \\
        \bottomrule
        \end{tabular}}
    \label{tab:ex_trae_buckets}
\end{table}

Reconstruction data is landscape-heavy, whereas robot observations are often portrait. At the start of each epoch, we rebalance the bucket mixture toward the target proportions without changing the total sample count: under-represented buckets are filled by repeating native clips (at most twice) or by cropping clips from over-represented buckets when at least 45\% of the view remains. We prefer crops that keep most of the view and repeat only when cropping would lose too much; each bucket's cross-bucket inflow is capped at 50\% per dataset domain. Transfer counts are fixed, while the specific clips are redrawn each epoch.

\subsubsection{Standalone Reconstruction Comparison}
\label{app:aux_recon_training}

The UCF101 and Kinetics-600 reconstruction results are obtained from
independently trained standalone V-RAE and T-RAE tokenizers, each with its
own pooler and reconstruction decoder. The two models share the same
training data, the same frozen SigLIP2 So400m/16 encoder, and
identical decoder architectures, optimization schedules, and training
budgets. Both are trained on the UCF101 and Kinetics-600 training videos for
50 epochs with a global batch size of 128, and adversarial training starts
at epoch 30. The inputs are 16-frame clips sampled at a frame interval of 3
with a fixed spatial resolution of $256\times256$. The decoder has a hidden
size of 1152 and 28 blocks, reconstructs four frames per latent time step,
and uses chunk-causal attention with an unbounded history window.

The V-RAE results are measured with our reproduced baseline rather than
taken from the original paper. Each tokenizer is evaluated at its final
checkpoint with its own pooler and decoder, under the protocol described
in~\cref{app:trae_recon_eval}. This auxiliary experiment follows the V-RAE training recipe.

\subsection{Inference and Evaluation Protocols}
\label{app:inference_eval}

This section describes the inference and evaluation protocols for WAM
action and video prediction and for standalone video reconstruction.

\subsubsection{WAM Inference and Evaluation}
\label{app:wam_video_inference_eval}

Action prediction (AP) is the primary task of Genius-Holo, and the other
tasks provide auxiliary training objectives for it. In AP mode, the model
generates an action sequence from the conditioning inputs, with an action
horizon of 8 steps on LIBERO and 32 steps on RoboTwin 2.0. Closed-loop
evaluation is conducted in the official environment released by each
benchmark, with SR as the primary metric. Joint prediction (JP) generates
the action sequence and future video together in a single inference call,
while forward dynamics (FD) predicts the future video conditioned on
the observations, text prompt, and given action sequence.

To analyze the auxiliary tasks, we report gFVD separately for FD and JP, and
the action MAE for inverse dynamics (ID). Video evaluation compares the
predicted future frames with the reference frames, after excluding the
conditioning frame and removing spatial padding.

\subsubsection{T-RAE Reconstruction Inference and Evaluation}
\label{app:trae_recon_eval}

The reconstruction comparison uses the standalone V-RAE and T-RAE tokenizers
trained under the shared settings in~\cref{app:aux_recon_training}. The
evaluation sets, restricted to the videos valid for both models, contain
3,776 UCF101 test videos and 27,874 Kinetics-600 validation videos. Each
video contributes one 16-frame clip sampled from its beginning at a frame
interval of 3. Frames are resized with their aspect ratios preserved so that
the shorter side is 256 pixels, and are then center-cropped to
$256\times256$. Videos that are too short to provide such a clip are
excluded rather than temporally padded; this removes seven UCF101 test
videos.

For an input clip $\mathbf{X}$, each tokenizer produces the reconstruction
$\hat{\mathbf{X}}=F_d(F_e(\mathbf{X}))$ with its own pooler and decoder.
Both models use the EMA weights of their final checkpoints, with latent
noise disabled. Reconstructed RGB values are clamped to $[0,1]$ before
evaluation, and all 16 reconstructed frames are included in the paired
metrics.

Both models are evaluated on the same videos and sampled frames, with
identical preprocessing and metric implementations. We report PSNR, SSIM,
LPIPS, rFVD, TRED, and FDE separately on the UCF101 test set and the
Kinetics-600 validation set, without averaging across datasets.

\section{Ablation and Analysis}
\label{app:additional_ablations}

\subsection{Convergence Analysis}
\label{app:convergence}

    \begin{figure}[ht]
        \centering
        \includegraphics[width=0.8\linewidth]{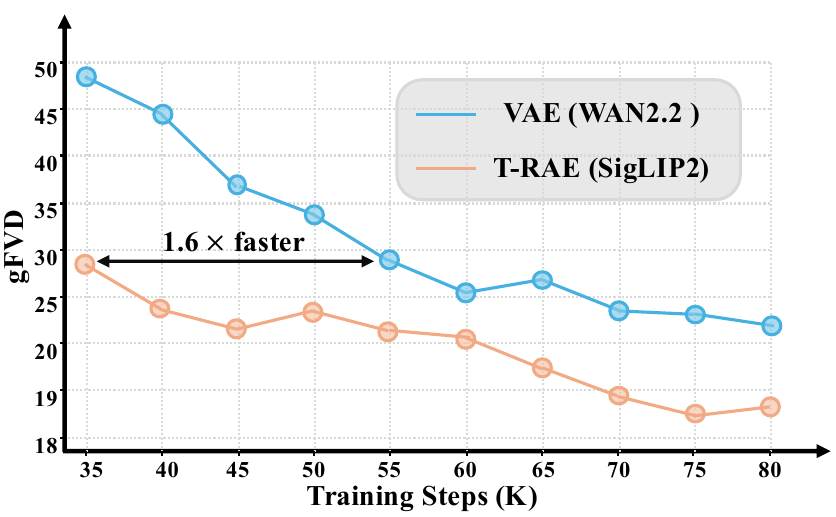}
        \caption{Convergence comparison between T-RAE and VAE latents.}
        \label{fig:latent_convergence}
    \end{figure}

\cref{fig:latent_convergence} shows that T-RAE latents accelerate
convergence compared with VAE latents. T-RAE requires only
35K training steps to reach a comparable gFVD, whereas the
VAE requires 55K steps, yielding an approximately $1.6\times$
convergence speedup measured in training steps.

\subsection{Effect of Auxiliary Action-Related Tasks}
\label{sec:ablation_action_tasks}

\begin{table}[ht]
    \centering
    \caption{Ablation of auxiliary action-related tasks on
    LIBERO. Each auxiliary task is added
    independently to the AP-only baseline.
    The best average result is highlighted in \textbf{bold}, 
    and the second-best is \underline{underlined}.}
    \resizebox{0.8\columnwidth}{!}{%
        \begin{tabular}{cccccc}
        \toprule
        Methods & Spatial & Object & Goal & Long & Average \\
        \midrule
        AP
        & 98.20 & 98.40 & 97.80 & 93.60 & 97.00 \\
        AP + JP
        & \underline{98.80} & \textbf{98.80} & \underline{98.20} & \textbf{94.00} & \underline{97.45} \\
        AP + FD
        & \textbf{99.00} & 98.60 & \textbf{98.40} & \textbf{94.00} & \textbf{97.50} \\
        AP + ID
        & \underline{98.80} & \textbf{98.80} & 98.00 & 93.60 & 97.30 \\
        \bottomrule
        \end{tabular}}
    \label{tab:ablation_action_tasks}
\end{table}

We independently add JP, FD, and ID to the AP-only baseline to evaluate
the contribution of each auxiliary task to action prediction.
As shown in \cref{tab:ablation_action_tasks}, all three auxiliary tasks
improve the average success rate on LIBERO, with gains of 0.50, 0.45,
and 0.30 percentage points for FD, JP, and ID, respectively.
FD and JP achieve similar results, supporting the effectiveness of
future visual prediction as auxiliary supervision for action learning.
FD complements AP by supervising the visual consequences of
given actions through the shared understanding tower.
The observed SR improvement is consistent with the benefit
of linking task semantics to action-induced state changes
for action prediction.

\subsection{Zero-Shot Generalization}
\label{app:libero_plus_generalization}

\begin{table*}[t]
    \centering
    \caption{Zero-shot success rates (\%) on LIBERO-Plus~\cite{fei2025libero}, following
    the official evaluation and aggregation protocol.
    None of the compared models uses LIBERO-Plus training data.
    The best result in each column is highlighted in \textbf{bold},
    and the second-best is \underline{underlined}.}
    \resizebox{0.8\textwidth}{!}{%
        \begin{tabular}{lcccccccc}
        \toprule
        Model & Camera & Robot & Language & Light & Background & Noise & Layout & Total \\
        \midrule
        Genius-Holo (TRAE) & \textbf{86.5} & 58.5 & \underline{90.0} & 89.0 & \textbf{98.0} & 87.0 & \textbf{91.0} & \textbf{85.0} \\
        Genius-Holo (VAE~\cite{wan2025wan}) & \underline{79.0} & 61.5 & 84.5 & \textbf{99.5} & \textbf{98.0} & 74.5 & \underline{90.5} & 82.5 \\
        \midrule
        $\pi_{0.5}$~\cite{intelligence2025pi_} & 71.2 & \textbf{76.1} & 85.8 & \underline{97.7} & 96.2 & 87.3 & 86.2 & \underline{84.8} \\
        Cosmos-Policy~\cite{kim2026cosmos} & 75.8 & 63.3 & 81.7 & 96.5 & 88.9 & \textbf{92.7} & 82.2 & 82.2 \\
        Abot-M0~\cite{yang2026abot} & 60.4 & \underline{67.9} & 86.4 & 96.2 & 91.6 & 86.4 & 82.6 & 80.5 \\
        MINT-4B~\cite{huang2026mimic} & 72.2 & 42.4 & 85.8 & 96.6 & 88.9 & \underline{90.1} & 84.6 & 79.0 \\
        starVLA~\cite{ye2026starvla} & 64.0 & 57.2 & 85.8 & 93.8 & 96.0 & 81.0 & 77.2 & 77.8 \\
        4D-WAM~\cite{yang20264d} & 45.1 & 64.3 & \textbf{90.6} & 94.3 & 57.7 & 69.1 & 79.2 & 71.0 \\
        $\pi_0$~\cite{black2024pi_0} & 13.8 & 6.0 & 58.8 & 85.0 & 81.4 & 79.0 & 68.9 & 53.6 \\
        FastWAM~\cite{yuan2026fast} & 16.0 & 46.3 & 72.9 & 82.0 & 55.5 & 39.4 & 66.5 & 52.6 \\
        \bottomrule
        \end{tabular}}
    \label{tab:libero_plus_zero_shot}
\end{table*}

We evaluate zero-shot generalization on the full LIBERO-Plus~\cite{fei2025libero} benchmark, without training any model on LIBERO-Plus data.
The benchmark introduces perturbations in camera viewpoints, robot initial states, language instructions, lighting, backgrounds, sensor noise, and object layouts.
As shown in \cref{tab:libero_plus_zero_shot}, Genius-Holo achieves an overall success rate of 85.0\%, outperforming the other WAM baselines by at least 2.8 percentage points, which demonstrates its zero-shot generalization to unseen observations and task conditions.
Replacing the Wan2.2 VAE latents with T-RAE latents as the world prediction target improves the overall success rate from 82.5\% to 85.0\%, further validating that a world prediction target which preserves action-relevant semantics provides more effective supervision for action learning and improves the zero-shot generalization of the policy.

\subsection{T-RAE Analysis}
\label{app:trae_analysis}

We evaluate T-RAE independently of Genius-Holo to assess its
reconstruction quality, use of temporal context, and suitability for
action classification with frozen representations.

\subsubsection{Out-of-Domain Reconstruction}
\label{app:egoverse}

We test whether T-RAE's reconstruction gains transfer from the
UCF101+K600 training mixture to two manipulation domains: egocentric
human manipulation in EgoVerse~\cite{punamiya2026egoverse} and robot
manipulation in RoboMIND~\cite{hou2025robomind}. The fixed EgoVerse
manifest contains 20,000 Mecka Freeform clips of bimanual manipulation,
one per source video;
the RoboMIND~\cite{hou2025robomind} manifest contains 16,040 clips from 2,371 source videos.
Both sets are held out from autoencoder training.

We evaluate the same final EMA checkpoints of V-RAE and T-RAE, following \cref{app:trae_recon_eval}.
Both models process every clip using the same 16 manifest-specified
frames sampled at an interval of three, with resizing followed by a
$256\times256$ center crop and no padding. Seam TRED averages the three
transitions between four-frame chunks, whereas nonseam TRED averages
the twelve within-chunk transitions. See
\cref{app:generation_eval_metrics} for the TRED definition.

\begin{table*}[!t]
    \centering
    \caption{Zero-shot reconstruction on two held-out datasets.
    Metrics marked with $\dagger$ are multiplied by $10^3$.
    The best value for each metric within each dataset is highlighted in \textbf{bold}.}
    \label{tab:egoverse}
    {\footnotesize
    \setlength{\tabcolsep}{3pt}
    \begin{tabular}{@{}*{10}{c}@{}}
        \toprule
        Dataset & Method & LPIPS$\downarrow$ & PSNR$\uparrow$ & SSIM$\uparrow$
        & rFVD$\downarrow$ & TRED$^{\dagger}\downarrow$ & FDE$^{\dagger}\downarrow$
        & Seam TRED$^{\dagger}\downarrow$ & Nonseam TRED$^{\dagger}\downarrow$ \\
        \midrule
        \multirow{2}{*}{\shortstack{EgoVerse~\cite{punamiya2026egoverse} \\ (Mecka Freeform, $N=20{,}000$)}}
        & V-RAE~\cite{guo2026v} & 0.140 & 26.02 & 0.798 & 9.31 & 17.04 & 25.51 & 18.31 & 16.73 \\
        & T-RAE (ours) & \textbf{0.132} & \textbf{26.55} & \textbf{0.810} & \textbf{9.02}
        & \textbf{16.20} & \textbf{24.61} & \textbf{17.36} & \textbf{15.91} \\
        \midrule
        \multirow{2}{*}{\shortstack{RoboMIND~\cite{hou2025robomind} \\ ($N=16{,}040$)}}
        & V-RAE & 0.121 & 28.99 & 0.893 & 9.80 & 8.85 & 13.40 & 9.76 & 8.62 \\
        & T-RAE (ours) & \textbf{0.115} & \textbf{29.61} & \textbf{0.899} & \textbf{8.44}
        & \textbf{8.31} & \textbf{12.84} & \textbf{9.11} & \textbf{8.11} \\
        \bottomrule
    \end{tabular}
    }
\end{table*}

Across the two held-out sets, T-RAE improves all eight metric point
estimates relative to V-RAE (\cref{tab:egoverse}), with PSNR gains of
0.53\,dB on EgoVerse and 0.62\,dB on RoboMIND. TRED decreases both at
chunk boundaries and within chunks on both sets. On EgoVerse, the
aggregate reconstructed-to-reference frame-change ratio moves from
0.977 to 0.990, closer to the target of 1. These results are based on
one checkpoint pair and do not establish hand--object interaction fidelity.

\begin{table*}[t]
    \centering
    \caption{T-RAE prefix responses to future-content replacement.}
    \label{tab:cma-supp-1}
    {\small
    \setlength{\tabcolsep}{3pt}
    \begin{tabular}{@{}*{9}{c}@{}}
        \toprule
        \multirow{2}{*}[-0.5ex]{Replacement}
        & \multicolumn{4}{c}{UCF101~\cite{soomro2012ucf101} test}
        & \multicolumn{4}{c}{K600~\cite{carreira2018short} val} \\
        \cmidrule(lr){2-5} \cmidrule(lr){6-9}
        & $N$ & $10^2r$ & $10^2\Delta P\downarrow$ & $10^3\Delta L\downarrow$
        & $N$ & $10^2r$ & $10^2\Delta P\downarrow$ & $10^3\Delta L\downarrow$ \\
        \midrule
        Repeat frame & 256 & 8.750 & 2.297 & 0.363
                     & 256 & 8.447 & 1.360 & 0.258 \\
        Unrelated video & 256 & 10.759 & 5.670 & 0.877
                        & 256 & 9.911 & 3.358 & 0.621 \\
        Same-video later & 246 & 7.479 & 0.576 & 0.090
                         & 256 & 7.404 & 0.517 & 0.062 \\
        \bottomrule
    \end{tabular}
    }
\end{table*}

\begin{figure*}[!t]
    \centering
    \includegraphics[width=0.48\textwidth]{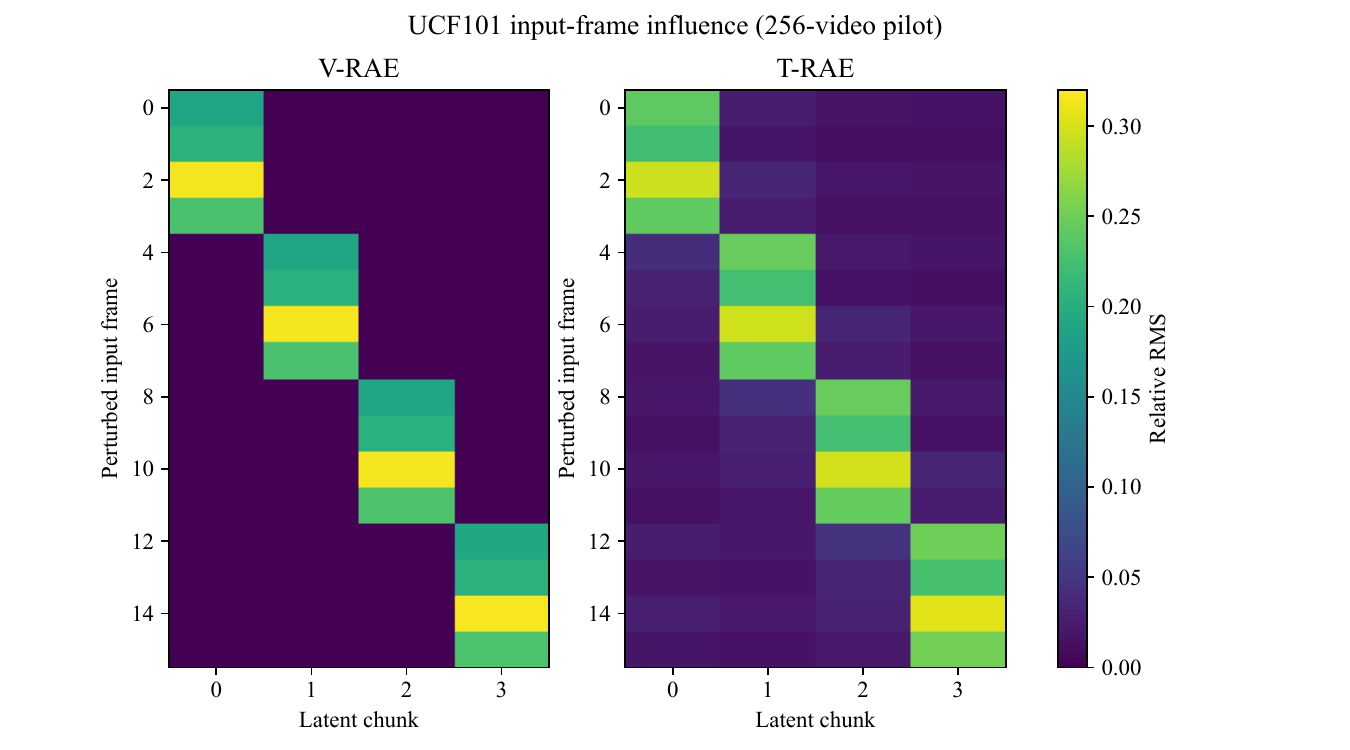}\hfill
    \includegraphics[width=0.48\textwidth]{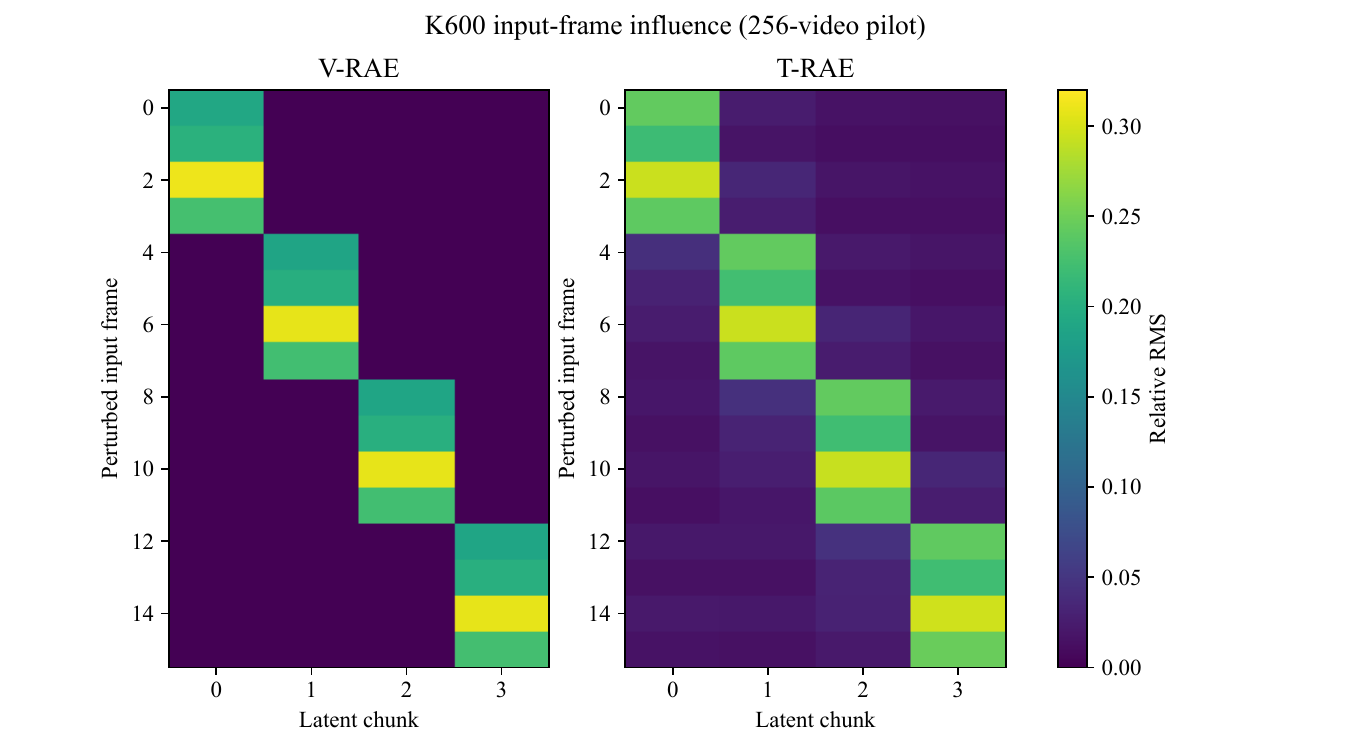}
    \caption{Latent response to single-frame RGB perturbations on UCF101 and K600.}
    \label{fig:cma-supp-influence}
\end{figure*}

\begin{table*}[!t]
    \centering
    \caption{Inference-time attention masks for T-RAE, with V-RAE as a reference.
    Seam TRED$^{\dagger}$ is multiplied by $10^3$.
    \textbf{Bold} marks the best reported value per metric within each dataset.
    $^*$V-RAE refers to temporal pooling over four frames at each spatial location, not to an STA mask.}
    \label{tab:cma-supp-mask}
    {\small
    \setlength{\tabcolsep}{4pt}
    \begin{tabular}{@{}cccccccc@{}}
        \toprule
        Dataset & Method & Temporal context & Decoder & PSNR$\uparrow$
        & LPIPS$\downarrow$ & Seam TRED$^{\dagger}\downarrow$
        & tFVD$\downarrow$ \\
        \midrule
        \multirow{6}{*}{UCF101~\cite{soomro2012ucf101}}
        & V-RAE~\cite{guo2026v} & Intra-chunk$^*$ & Causal & 26.474 & 0.14316 & 18.532 & -- \\
        \cmidrule(l){2-8}
        & \multirow{5}{*}{T-RAE} & Bidirectional & Causal & \textbf{27.040} & \textbf{0.13446} & \textbf{17.348} & \textbf{408.53} \\
        & & Causal & Causal & 27.025 & 0.13484 & 17.449 & 409.56 \\
        & & Intra-chunk & Causal & 26.997 & 0.13520 & 17.420 & 410.26 \\
        & & Bidirectional & Intra-chunk & 26.802 & 0.13783 & 19.938 & 417.97 \\
        & & Bidirectional & Bidirectional & 22.407 & 0.23097 & 36.966 & 969.67 \\
        \midrule
        \multirow{6}{*}{K600~\cite{carreira2018short}}
        & V-RAE & Intra-chunk$^*$ & Causal & 27.139 & 0.13050 & 19.693 & -- \\
        \cmidrule(l){2-8}
        & \multirow{5}{*}{T-RAE} & Bidirectional & Causal & \textbf{27.798} & \textbf{0.12115} & \textbf{18.216} & 413.45 \\
        & & Causal & Causal & 27.784 & 0.12150 & 18.305 & \textbf{413.13} \\
        & & Intra-chunk & Causal & 27.754 & 0.12176 & 18.305 & 414.20 \\
        & & Bidirectional & Intra-chunk & 27.569 & 0.12505 & 20.389 & 419.75 \\
        & & Bidirectional & Bidirectional & 21.367 & 0.27529 & 53.347 & 832.56 \\
        \bottomrule
    \end{tabular}
    }
\end{table*}

\subsubsection{Reconstruction Diagnostics}
\label{app:rae_diagnostics}

We analyze temporal context dependence, latent-noise sensitivity, and
RGB temporal reconstruction using the standalone RAE checkpoints,
independently of Genius-Holo. Context and noise tests use fixed,
outcome-independent subsets of 256 videos per dataset (seed 3407);
temporal analyses use all 3,776 UCF101 and 27,874 K600 valid videos.
Both models remain frozen and receive matched inputs under the protocol
in \cref{app:trae_recon_eval}.

\paragraph{Temporal context dependence.}
We retain the first eight frames and replace the last eight with
repetitions of the eighth frame, an unrelated video, or a later segment
of the same video. We measure the first two latent grids and first eight
reconstructed frames against the original prefix.
For latent grid $k$, the relative latent RMS is $r_k=\operatorname{RMS}(Z'_k-Z_k)/\max(\operatorname{RMS}(Z_k),10^{-8})$. We report $r$, the average of $r_k$ over the two prefix grids and all evaluated videos. PSNR loss and LPIPS increase are computed on the reconstructed prefix against the original prefix frames, relative to the unperturbed run.
In \cref{tab:cma-supp-1}, $N$ counts eligible videos, $r$ is the
relative latent RMS, $\Delta P$ is the PSNR loss in dB, and $\Delta L$
is the LPIPS increase. V-RAE's prefix latents and reconstructions are
unchanged under all three replacements.

T-RAE depends on future content, but average prefix PSNR degradation
remains below $0.06$\,dB (\cref{tab:cma-supp-1}).
\paragraph{Single-frame perturbations.}
For each 16-frame clip, we encode the clean clip once, then re-encode it
16 times, adding Gaussian RGB noise (standard deviation 0.01 before
clipping to $[0,1]$) to just one frame at a time. We reuse the same
noise sample across frame positions within each clip. In the $16\times4$
heatmap in \cref{fig:cma-supp-influence}, row $i$ is the perturbed
input frame and column $k$ is the measured latent time slot. Each entry
shows the relative RMS change $r_k$ from the clean latent, averaged over
256 videos per dataset. Brighter colors indicate larger latent changes,
not larger attention weights. T-RAE responds across chunks, while V-RAE
responds only within the perturbed frame's chunk.

\begin{table*}[!ht]
    \centering
    \caption{Latent-noise degradation AUC on 256 videos per dataset.
    LPIPS AUC$^{\dagger}$ is multiplied by $10^3$; PSNR-loss AUC is
    unscaled. \textbf{Bold} marks the lower value for each noise mode.}
    \label{tab:cma-supp-2}
    {\small
    \setlength{\tabcolsep}{3pt}
    \begin{tabular}{@{}*{6}{c}@{}}
        \toprule
        \multirow{2}{*}[-0.5ex]{Method}
        & \multirow{2}{*}[-0.5ex]{Noise}
        & \multicolumn{2}{c}{UCF101~\cite{soomro2012ucf101} test}
        & \multicolumn{2}{c}{K600~\cite{carreira2018short} val} \\
        \cmidrule(lr){3-4} \cmidrule(lr){5-6}
        & & LPIPS AUC$^{\dagger}\downarrow$ & PSNR AUC$\downarrow$
          & LPIPS AUC$^{\dagger}\downarrow$ & PSNR AUC$\downarrow$ \\
        \midrule
        V-RAE~\cite{guo2026v} & Independent & 0.871 & 0.087 & 0.961 & 0.099 \\
        T-RAE (ours) & Independent & \textbf{0.284} & \textbf{0.022}
                                  & \textbf{0.302} & \textbf{0.024} \\
        \midrule
        V-RAE & Shared-time & 1.027 & 0.105 & 1.080 & 0.114 \\
        T-RAE (ours) & Shared-time & \textbf{0.319} & \textbf{0.024}
                                  & \textbf{0.336} & \textbf{0.026} \\
        \bottomrule
    \end{tabular}
    }
\end{table*}

\begin{figure*}[!t]
    \centering
    \includegraphics[width=0.48\textwidth]{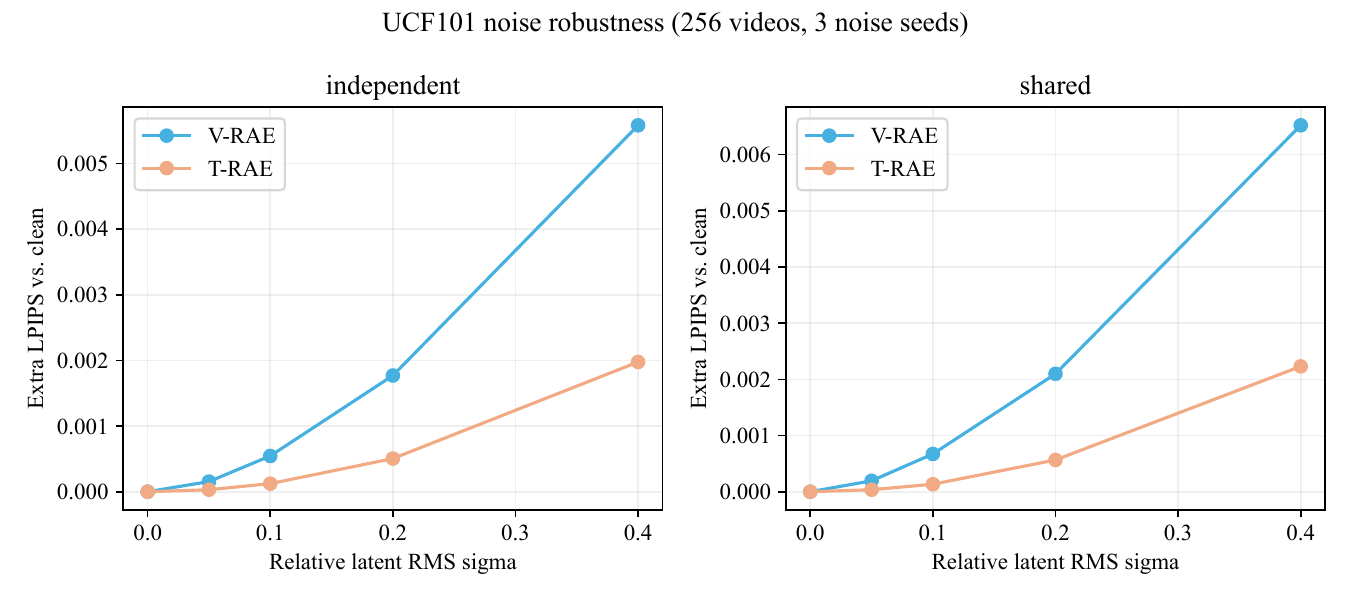}\hfill
    \includegraphics[width=0.48\textwidth]{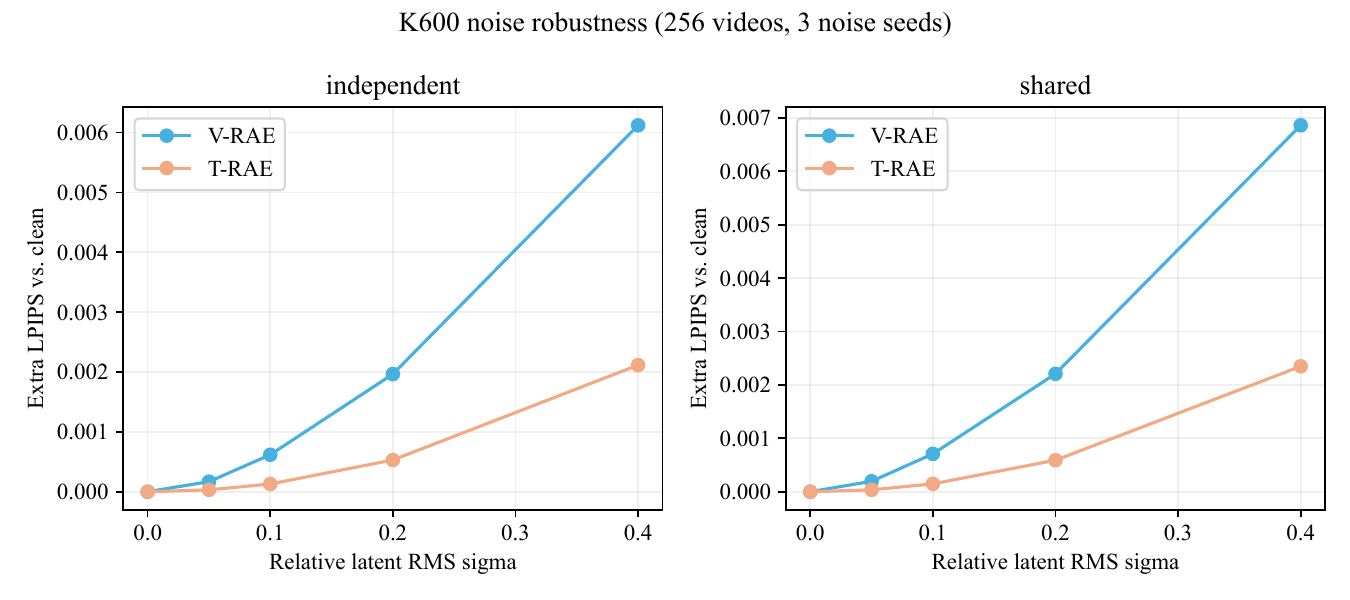}
    \caption{Change in LPIPS against the original RGB frames under
    independent and shared-time latent noise, relative to the clean-run
    score. Curves average three noise realizations per video, then 256
    videos per dataset.}
    \label{fig:cma-supp-noise}
\end{figure*}

Comparing corresponding latents from overlapping windows $X_{0:16}$
and $X_{4:20}$ gives relative RMS 0.06357 on UCF101 ($N=251$) and
0.06084 on K600 ($N=256$) for T-RAE, versus zero for V-RAE.
Window shifts alter both context and position. These tests establish
dependence, not its causal contribution to reconstruction quality.
With bidirectional STA attention, the chunk-causal decoder alone does not make
T-RAE end-to-end causal; we examine a chunk-causal inference variant below.

\begin{figure*}[!t]
    \centering
    \includegraphics[width=0.9\textwidth]{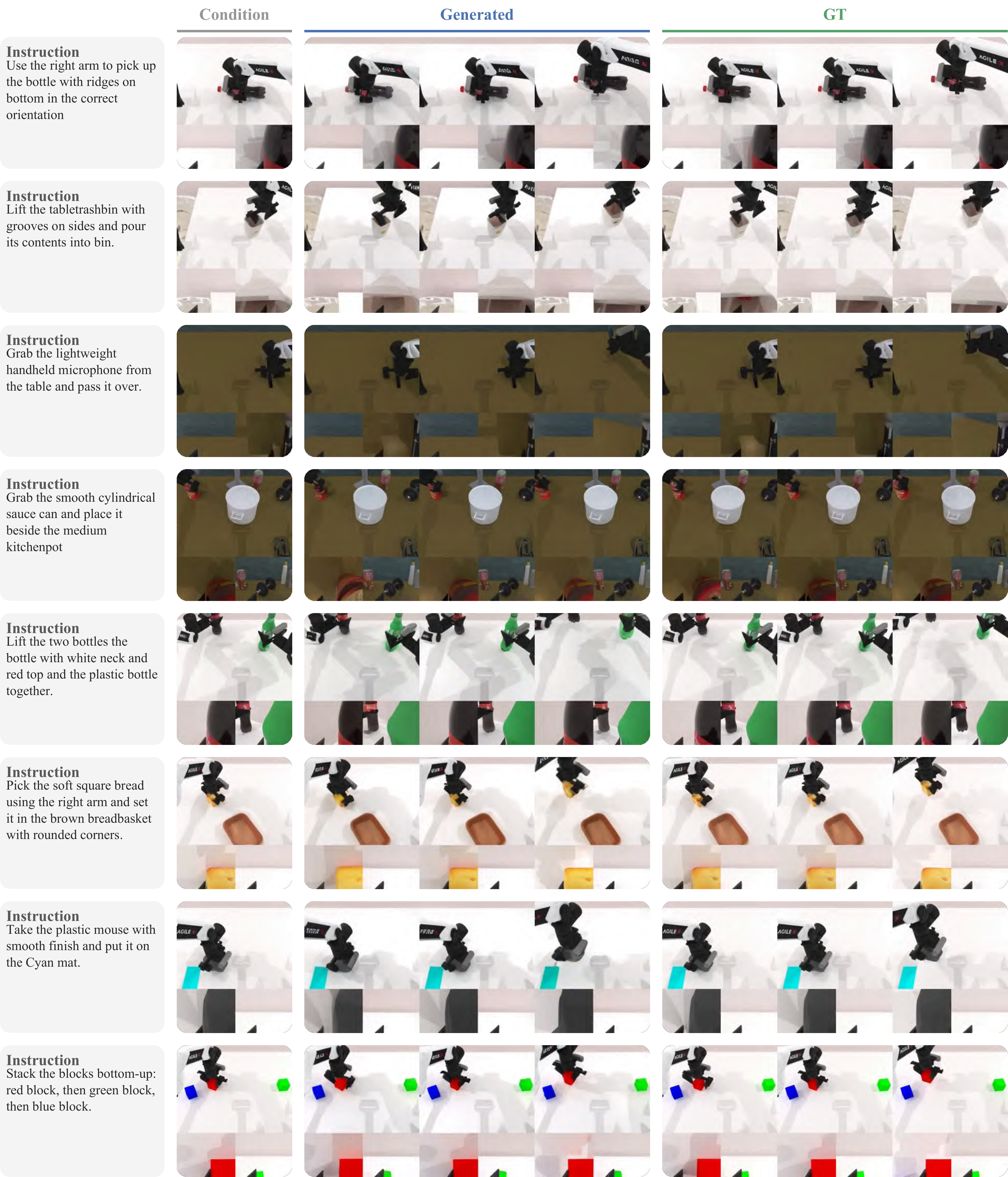}
    \caption{Qualitative results of Genius-Holo on RoboTwin 2.0.}
    \label{fig:robotwin_qualitative}
\end{figure*}

\paragraph{Inference-time attention masks.}
To measure how the trained T-RAE relies on past and future chunks, we
restrict cross-chunk attention at inference time, either in STA Pool with the decoder kept in its trained Causal
setting, or in the TCA decoder with STA Pool kept in its trained Bidirectional
setting.
Since STA Pool merges steps $2t$ and $2t{+}1$ into
$\mathbf{z}_t$, merged step $j$ belongs to latent chunk
$c(j)=\lfloor j/2\rfloor$. In STA Pool, token $\mathbf{g}_{j,p}$ attends to
$\mathbf{g}_{j',p'}$ for all $j'$ (Bidirectional), only if
$c(j')\le c(j)$ (Causal), or only if $c(j')=c(j)$ (Intra-chunk);
decoder masks are defined
in the same way over latent chunks. Attention within a chunk remains
bidirectional, and no weights are changed or retrained. With the Causal
STA mask, the whole tokenizer is chunk-causal: its prefix latents and
reconstructions are exactly unchanged when future frames are replaced.
Reconstruction uses the 256-video subsets above. For interpolation, we
encode 24 frames into six latents, replace the four inner latents with
the averages of their neighbors, and compute tFVD between the decoded
clips and the corresponding 16 reference frames on 246 UCF101 and 256
K600 videos. Pilot tFVD values should not be compared with those from
full-population evaluations.

In \cref{tab:cma-supp-mask}, Bidirectional STA Pool with a Causal decoder is
the unmodified T-RAE setting. V-RAE is evaluated on the same videos.

\begin{table*}[!t]
    \centering
    \caption{Reconstruction diagnostics stratified by ground-truth frame change.
    Each pair $a\to b$ reports the value for V-RAE~\cite{guo2026v} on the
    left and T-RAE on the right.
    $N/N_r$: total/ratio-eligible videos. TRED$^{\dagger}$ is multiplied
    by $10^3$; $q/m$ is unscaled. Amplitude ratio $\rho$ has target 1.}
    \label{tab:cma-supp-4}
    {\small
    \setlength{\tabcolsep}{3pt}
    \resizebox{\textwidth}{!}{%
    \begin{tabular}{@{}*{9}{c}@{}}
        \toprule
        \multirow{2}{*}[-0.5ex]{Stratum}
        & \multicolumn{4}{c}{UCF101~\cite{soomro2012ucf101} test}
        & \multicolumn{4}{c}{K600~\cite{carreira2018short} val} \\
        \cmidrule(lr){2-5} \cmidrule(lr){6-9}
        & $N/N_r$ & TRED$^{\dagger}\downarrow$ & $q/m\downarrow$ & $\rho$
        & $N/N_r$ & TRED$^{\dagger}\downarrow$ & $q/m\downarrow$ & $\rho$ \\
        \midrule
        All & 3776/3776 & $17.01\to16.03$ & $0.762\to0.735$ & $0.985\to0.987$
            & 27874/27800 & $17.85\to16.68$ & $0.709\to0.679$ & $1.000\to1.000$ \\
        Low & 1259/1259 & $8.20\to7.88$ & $0.983\to0.966$ & $0.997\to1.010$
            & 9292/9218 & $8.62\to8.17$ & $1.009\to0.982$ & $1.044\to1.046$ \\
        Medium & 1258/1258 & $15.90\to14.98$ & $0.718\to0.687$ & $0.981\to0.981$
               & 9291/9291 & $16.88\to15.74$ & $0.622\to0.589$ & $0.999\to0.998$ \\
        High & 1259/1259 & $26.91\to25.21$ & $0.584\to0.554$ & $0.985\to0.985$
             & 9291/9291 & $28.06\to26.12$ & $0.497\to0.468$ & $0.994\to0.993$ \\
        \bottomrule
    \end{tabular}%
    }
    }
\end{table*}

Cross-chunk context in STA Pool contributes little to reconstruction
(\cref{tab:cma-supp-mask}). Removing future context (Causal STA)
lowers PSNR by only 0.015 and 0.014\,dB on UCF101 and K600, retaining
about 97\% of the gain over V-RAE; removing all cross-chunk context
(Intra-chunk STA) lowers it by 0.043 and 0.044\,dB. The decoder is more
sensitive: restricting it to the current chunk lowers PSNR by 0.24 and
0.23\,dB and raises seam TRED by 15\% and 12\%, so continuity across
chunk boundaries relies mainly on the decoder's access to preceding
latents. Exposing future latents to the Causal-trained decoder is
strongly out of distribution and lowers PSNR by 4.63 and 6.43\,dB.
No mask improves interpolation: the paired 95\% intervals for tFVD
differences among STA masks include zero, and neither decoder mask
reduces tFVD. These are inference-time interventions on trained
weights, not models trained with the masks; causality is chunk-level,
and the interpolation still uses future neighbors.

\begin{figure*}[!t]
    \centering
    \includegraphics[width=0.48\textwidth]{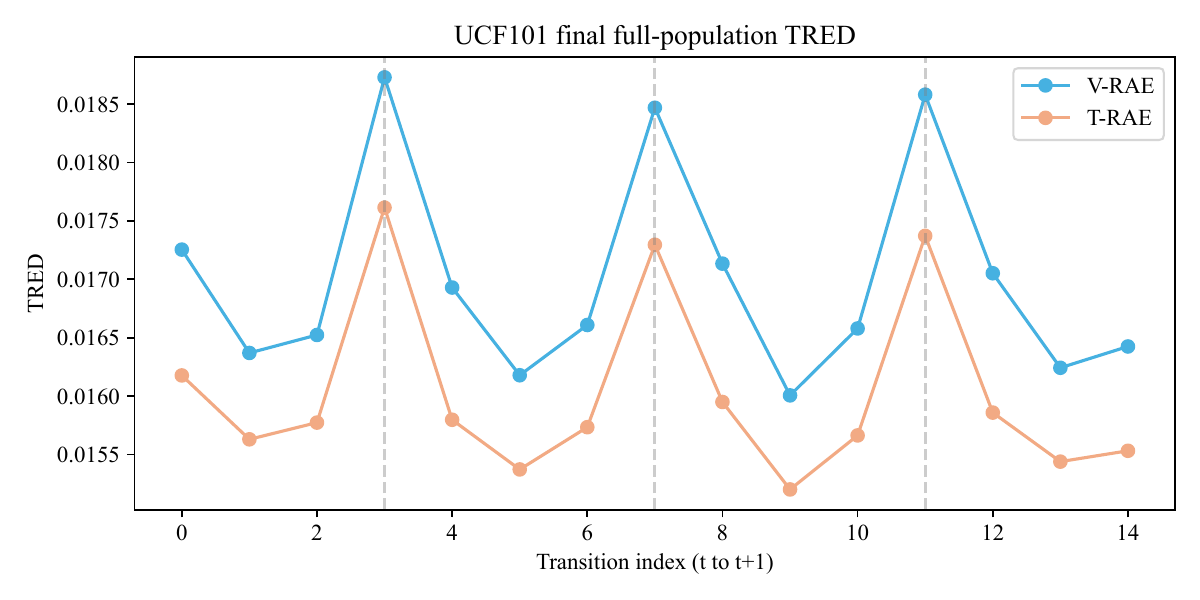}\hfill
    \includegraphics[width=0.48\textwidth]{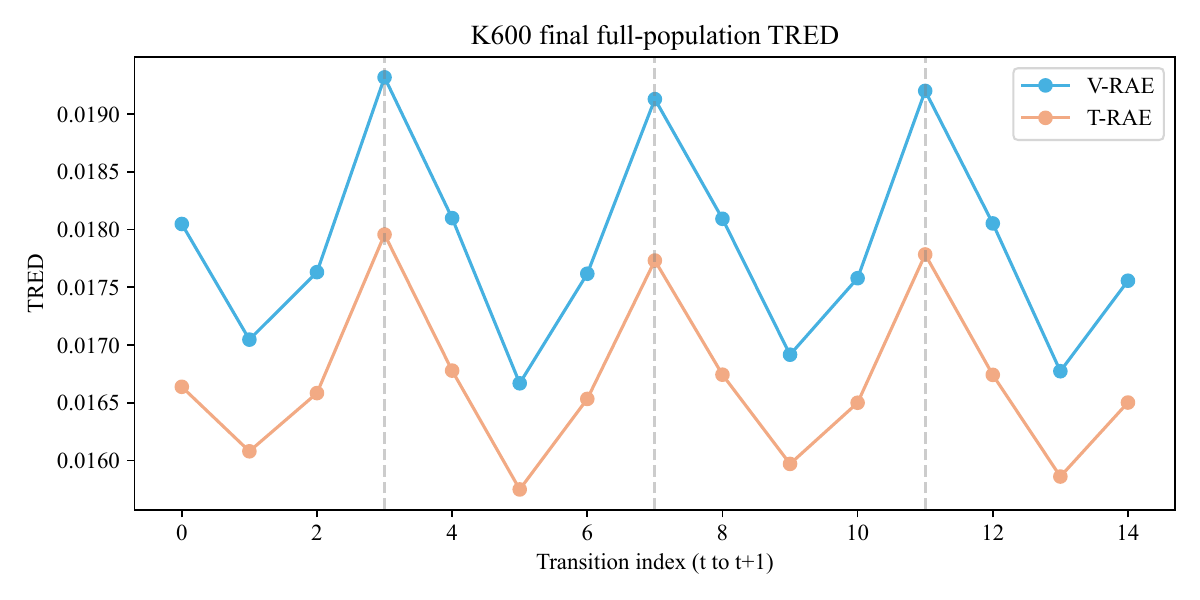}
    \caption{Mean TRED over the 15 frame transitions on the full valid
    populations. Dashed lines mark four-frame chunk boundaries.
    Curves describe reconstruction-error variation, not object trajectories.}
    \label{fig:cma-supp-transitions}
\end{figure*}

\paragraph{Latent-noise robustness.}
We decode $\tilde Z=Z+\sigma\operatorname{RMS}(Z)\epsilon$ with
$\sigma\in\{0,0.05,0.1,0.2,0.4\}$ and standard Gaussian noise,
using either independent temporal samples or the same noise tensor
at every temporal slot. Three matched seed streams are scaled by each
model's own latent RMS, without post-noise normalization.
PSNR loss and LPIPS increase are changes in the scores against the
original RGB frames, relative to each model's clean scores.
For each video, we average the three noise realizations at each level,
then compute the area under the degradation curve (AUC) as a function
of $\sigma$ using the trapezoidal rule over $[0,0.4]$. We average the
resulting AUCs across videos without normalizing by the interval length.

On both datasets, T-RAE lowers LPIPS degradation AUC by 67--69\% and
also lowers PSNR-loss AUC (\cref{tab:cma-supp-2};
\cref{fig:cma-supp-noise}). This shows lower sensitivity to the
tested random latent noise, not to semantic perturbations.

\paragraph{Temporal reconstruction across RGB-change levels.}
\Cref{fig:cma-supp-transitions} shows lower TRED for T-RAE both
at chunk boundaries and within chunks on the full UCF101 and K600
populations.

For stratified analysis, define $m=\operatorname{mean}|\Delta x|$,
$\hat m=\operatorname{mean}|\Delta\hat x|$, and $q=\mathrm{FDE}$.
Low/medium/high groups are fixed GT-$m$ tertiles.
Mean per-video $q/m$ excludes $m<10^{-4}$ (74 K600 videos);
$\rho=\sum_v\hat m_v/\sum_v m_v$ uses the full stratum and measures
aggregate amplitude matching, not the mean of per-video ratios.

T-RAE reduces TRED and normalized FDE in all strata, including high-change
videos, while aggregate frame-change amplitudes remain close to the
reference (\cref{tab:cma-supp-4}). This argues against motion
suppression alone as an explanation, but per-video amplitude matching
worsens on low-change K600 clips. RGB frame differences do not establish
motion or trajectory fidelity.

Unless otherwise noted, paired intervals use 1,000 video-bootstrap
resamples (seed 3407). Comparisons use a single checkpoint pair, so they
neither capture training-seed variability nor isolate individual
architectural changes.

\subsubsection{Action Classification with Frozen Representations}
\label{app:ssv2_probe}

We assess supervised transfer on Something-Something V2 (SSv2),
which was not used for autoencoder training.
Probes are trained on 168,913 videos and evaluated on the labeled
validation split of 24,777 videos across 174 action categories.
We compare V-RAE and T-RAE, both built on the same frozen SigLIP2 So400m/16 encoder and evaluated with their final EMA weights.

\paragraph{Protocol.}
Inputs contain 16 uniformly sampled frames at $256\times256$ resolution.
Cached features retain four temporal slots and a $4\times4$ spatial grid.
We train three readouts: a linear classifier on globally averaged,
train-standardized features; a single-query attentive classifier with
fixed spatiotemporal positions; and a two-layer, four-head temporal
Transformer of width 256 on spatially averaged features.
All heads use AdamW for 60 epochs with learning rate $10^{-3}$,
weight decay $10^{-4}$, batch size 256, and cosine decay.
Label smoothing is 0.1 for the attentive and temporal heads and zero
for the linear head.
We use two fixed training views without flipping and one evaluation view.
We use the final-epoch checkpoints without tuning on the validation
split. We retain all validation videos, using last-frame padding for
104 short videos.

\begin{table}[!t]
    \centering
    \caption{SSv2 classification accuracy (\%), averaged over three
    probe seeds. \textbf{Bold} marks the higher score for each readout and metric.}
    \label{tab:ssv2_probe}
    \small
    \setlength{\tabcolsep}{4pt}
    \begin{tabular}{cccc}
        \toprule
        Readout & Representation & Top-1 & Top-5 \\
        \midrule
        \multirow{2}{*}{Linear}
        & V-RAE~\cite{guo2026v}  & 22.31 & 47.90 \\
        & T-RAE  & \textbf{22.92} & \textbf{48.83} \\
        \midrule
        \multirow{2}{*}{Attentive}
        & V-RAE  & \textbf{34.35} & 59.31 \\
        & T-RAE  & 33.81 & \textbf{59.63} \\
        \midrule
        \multirow{2}{*}{Temporal}
        & V-RAE  & 28.44 & 50.31 \\
        & T-RAE  & \textbf{29.04} & \textbf{51.36} \\
        \bottomrule
    \end{tabular}
\end{table}

\paragraph{Discussion.}
As shown in \cref{tab:ssv2_probe}, T-RAE improves Top-1 accuracy over
V-RAE by 0.61 and 0.60 percentage points with the linear and temporal
readouts, respectively, and improves Top-5 accuracy for all three
readouts. The only exception is attentive Top-1, where T-RAE trails
V-RAE by 0.54 points.
These results indicate that T-RAE learns more semantically informative
latent representations than V-RAE. The gains are most consistent under
the linear and temporal readouts.
Since SSv2 is not used for autoencoder training, the improvement also
suggests that the semantic benefit of T-RAE transfers beyond its
training distribution.

\section{Qualitative Results}
\label{app:qualitative}

\cref{fig:robotwin_qualitative} shows qualitative results of 
action-conditioned forward dynamics prediction by Genius-Holo on 
RoboTwin 2.0. 
The predicted videos depict robot arms moving consistently
with the given action trajectories and objects responding
to gripper interactions.
In the illustrated examples, objects are grasped and lifted
along with the grippers, closely matching the ground-truth
motion and interaction outcomes.

\end{document}